%% file: main.tex
\pdfoutput=1
\documentclass[]{OpenEnvision}

\usepackage[toc,page,header]{appendix}

\input{resources/packages}

\input{resources/math_macro}
\usepackage{mathrsfs}
\usepackage{adjustbox}
\usepackage{multicol}
\usepackage{float}
\usepackage{changepage}
\usepackage{graphicx}
\usepackage{amssymb}
\usepackage{cuted}
\usepackage{capt-of}
\usepackage{array}
\usepackage{bm}
\usepackage{hyperref}
\usepackage{booktabs}
\usepackage{tabularx}
\usepackage{makecell}
\usepackage{longtable}
\usepackage{tikz}
\ifPDFTeX
  \usepackage{fontawesome5}
\else
  \newcommand{\faIcon}[1]{%
    \ifstrequal{#1}{eye}{\ensuremath{\odot}}{%
    \ifstrequal{#1}{cubes}{\ensuremath{\Box}}{%
    \ifstrequal{#1}{magic}{\ensuremath{\star}}{%
    \ifstrequal{#1}{wave-square}{\ensuremath{\sim}}{%
    \ifstrequal{#1}{gamepad}{\ensuremath{\leftrightarrow}}{\ensuremath{\bullet}}}}}}%
  }
\fi
\usepackage[most]{tcolorbox}
\newtcolorbox{definitionbox}{
  enhanced,
  colback=oered!3,
  colframe=oeredark,
  boxrule=0.7pt,
  arc=2mm,
  left=8pt,
  right=8pt,
  top=7pt,
  bottom=7pt,
  fonttitle=\bfseries,
  coltitle=black,
  title=Definition: Generative World Model,
  attach boxed title to top left={xshift=8pt,yshift=-2mm},
  boxed title style={
    colback=oered!10,
    colframe=oeredark,
    boxrule=0.6pt,
    arc=1.5mm
  }
}

\newcolumntype{Y}{>{\raggedright\arraybackslash}X}
\definecolor{tabhead}{HTML}{FCEAE8}
\definecolor{tabalt}{HTML}{F7F7F4}
\definecolor{seedred}{HTML}{E53A32}
\input{tables/leaderboard_new/style}

\title{\textcolor{oered}{WorldAtlas}: A Unified Large-Scale Benchmark for World Generation toward World Intelligence}

\renewcommand{\authorfont}{%
  \fontsize{10}{12}\sffamily\ifPDFTeX\else\bfseries\fi\selectfont
}
\author{OpenEnvision}
\author[\dagger,\ast]{Juanxi~Tian}
\author[\ast]{Jiadong~Hou}
\author{Xin~Lin}
\author{Baiang~Li}
\author{Boxue~Yang}
\author{Hanqing~Wang}
\author{Zhenhao~Zhang}
\author{Haitian~Zheng}
\author{Zhifei~Zhang}
\author{Truong~Nguyen}
\author{Jianfei~Yang}
\author{Yeying~Jin}
\author{Ming{-}Hsuan~Yang}
\author[\ddagger]{Felix~Heide}
\author[\ddagger]{Wei~Xiong}
\author[\ddagger]{Enze~Xie}
\author[\ddagger]{Wanhua~Li}

\contribution[\dagger]{Project Leader}
\contribution[\ast]{Core Contributor}
\contribution[\ddagger]{Project Supervisors}
\gappto\contributionlist{%
  \par{\contributionfont\itshape See
  \hyperref[app:author-contributions]{Appendix~\ref*{sec:appendix}}
  for author contributions.\par}%
}

\renewcommand{\affiliationlist}{%
  \vbox{%
    \offinterlineskip
    \hbox to \linewidth{\hfil%
      \includegraphics[height=11.5mm]{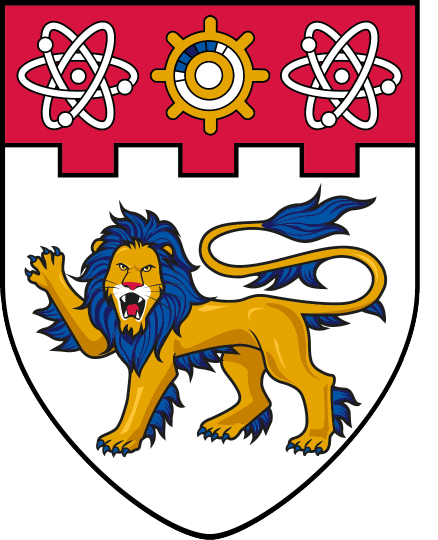}\hspace{13mm}%
      \includegraphics[height=11.5mm]{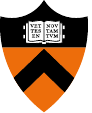}\hspace{13mm}%
      \includegraphics[height=11.5mm]{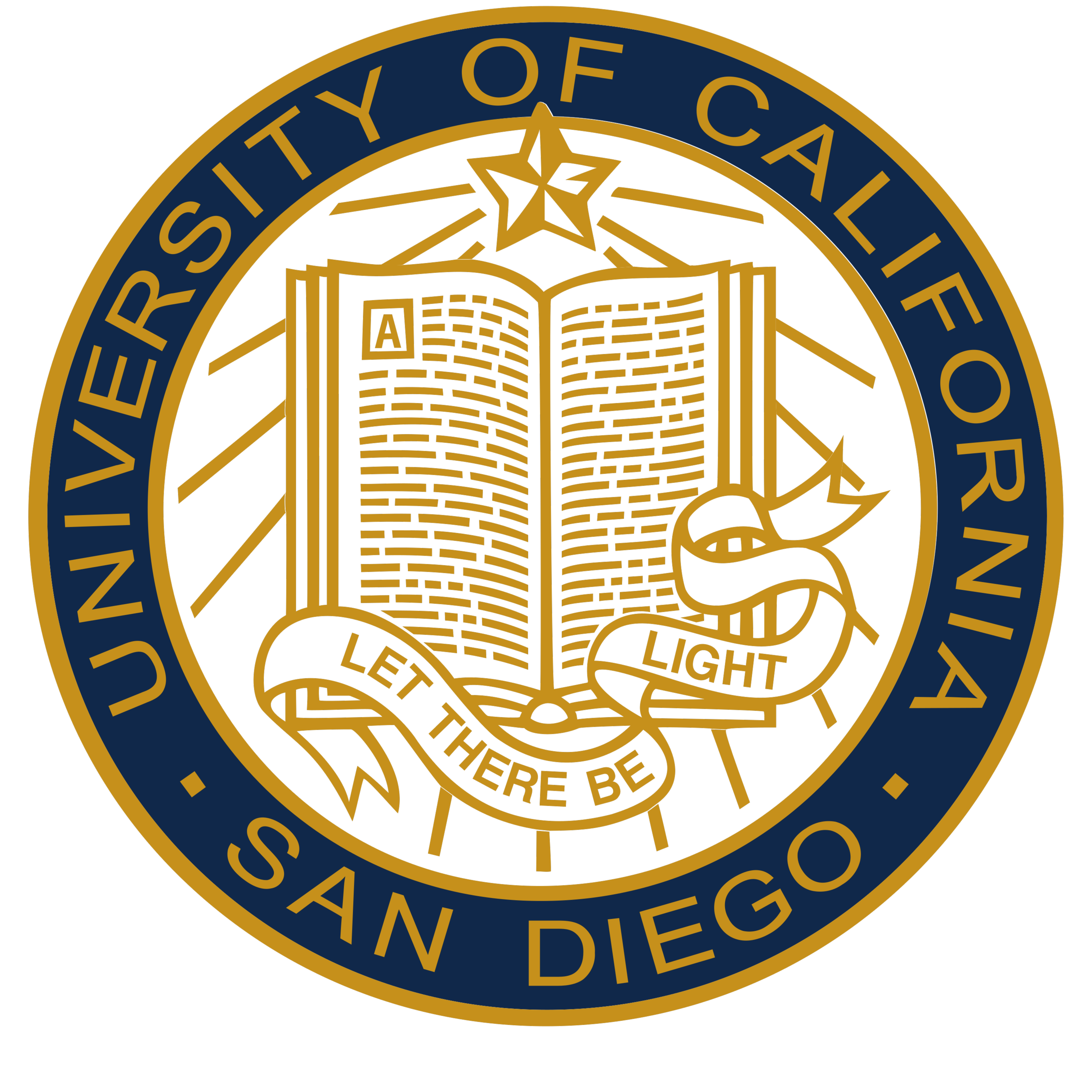}\hspace{13mm}%
      \raisebox{0.5mm}{\includegraphics[height=10.5mm]{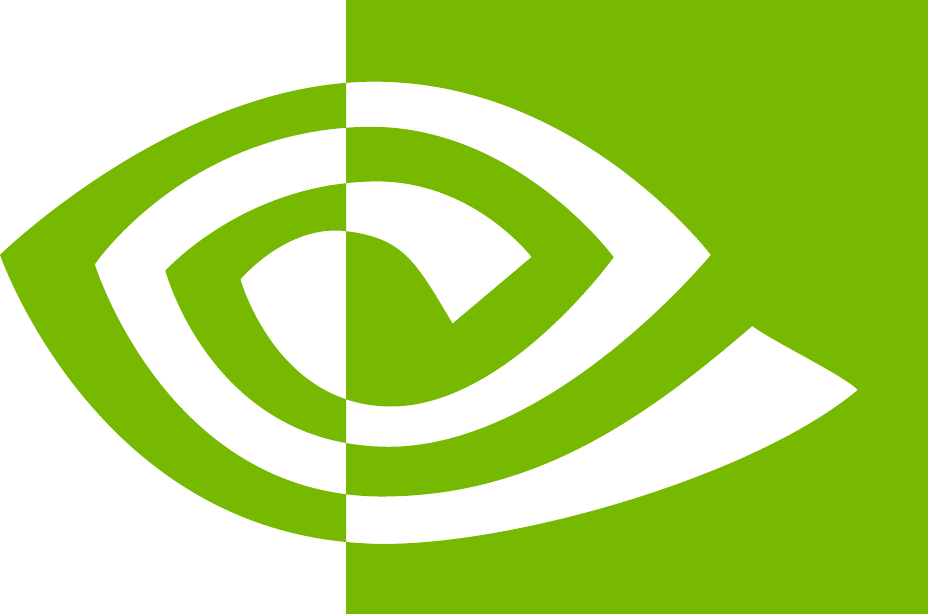}}%
    \hfil}%
    \kern3.35mm
    \hbox to \linewidth{\hfil%
      \includegraphics[height=11.5mm]{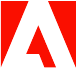}\hspace{17mm}%
      \includegraphics[height=11.5mm]{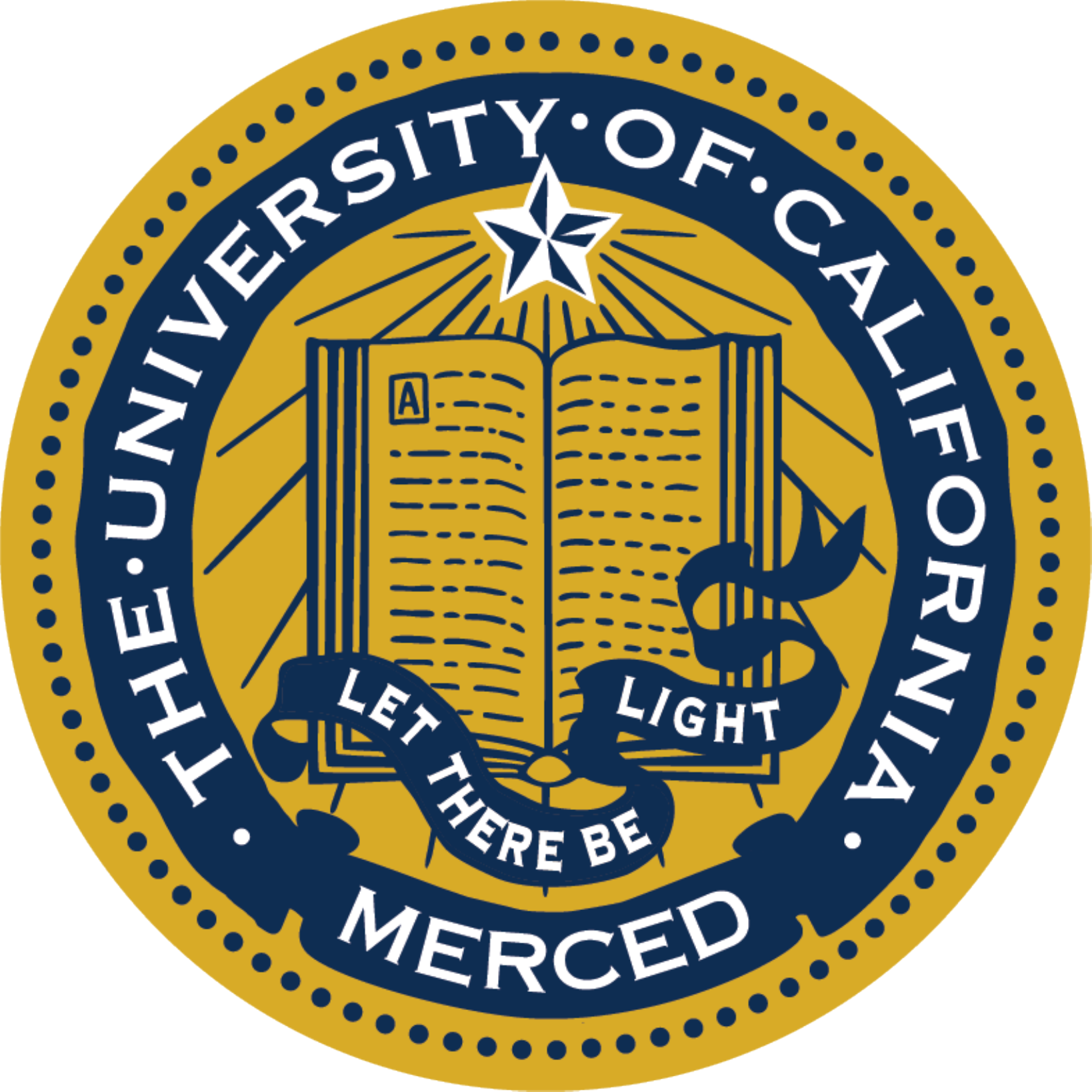}\hspace{17mm}%
      \includegraphics[height=11.5mm]{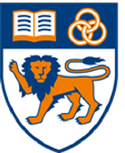}%
    \hfil}%
  }%
}

\renewcommand{\abstractinfont}{\fontsize{10}{12}\selectfont}
\abstract{

World generation aims to synthesize not merely plausible observations but the persistent world that gives rise to them: a scene whose state endures across viewpoints and time, evolves under physically plausible dynamics, and responds faithfully to camera and action control. Progress toward this goal spans general-purpose video synthesis, camera-conditioned video generation, explicit 3D and 4D scene generation, and interactive video world models. Yet these paradigms are evaluated with different tasks, interfaces, and metrics, leaving it unclear whether visually compelling outputs genuinely reflect such a world or merely a succession of locally plausible views. We present \textbf{WorldAtlas}, a unified benchmark with 5,000 core image-conditioned world specifications, 960 duration-specific memory inputs, and 4,961 evaluator-side reference videos. A shared next-state protocol maps each specification to a model’s native interface, records unsupported controls, and evaluates all outputs as videos, enabling capability-level comparison across paradigms. WorldAtlas measures four dimensions: \textbf{generative quality}, \textbf{spatiotemporal consistency}, \textbf{physical plausibility}, and \textbf{controllability}, with additional long-horizon revisitation tests for \textbf{memory}. We audit candidate metrics for discriminative power, robustness, redundancy, and agreement with human judgments, and introduce complementary measures where existing metrics leave gaps. Across 44 models/variants and 113 leaderboard runs, we find a recurring tension between perceptual fidelity and world consistency, with strong visual quality often accompanied by weak camera control or implausible dynamics. Interactive rollouts can remain locally smooth while progressively losing action fidelity and scene recoverability: among 19 models evaluated at both 30 and 60 seconds, strict action accuracy decreases for 18 and rendering recovery for 17. By making this tension measurable across paradigms, WorldAtlas reframes progress toward world intelligence as the reconciliation of open-ended generation with the physical and causal constraints of a persistent world.

}

\DeclareRobustCommand{\covericon}[1]{%
  \makebox[4mm][l]{\raisebox{-0.15ex}{\includegraphics[height=2.5mm]{logo/icons/#1.pdf}}}%
}
\checkdata[\covericon{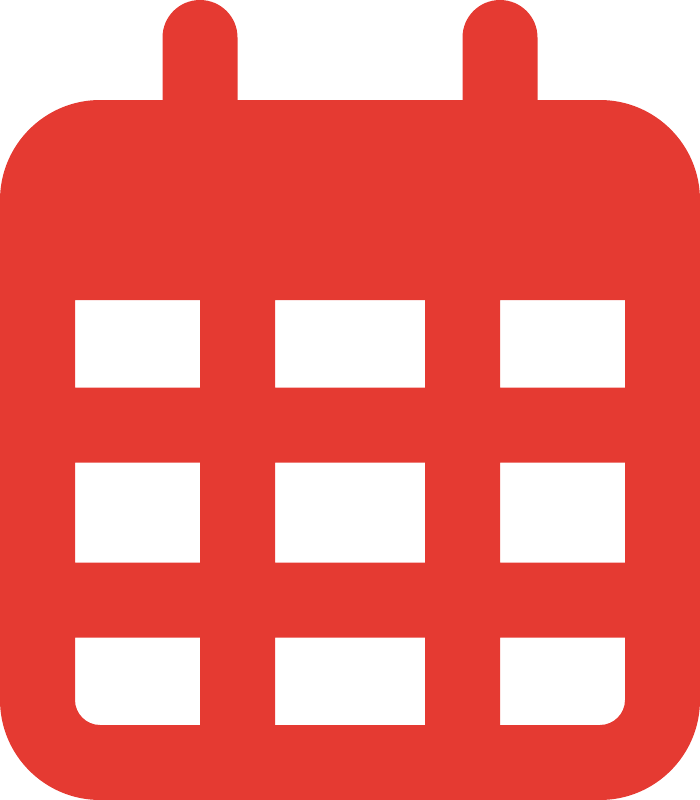}Date]{December 18, 2026}
\checkdata[\covericon{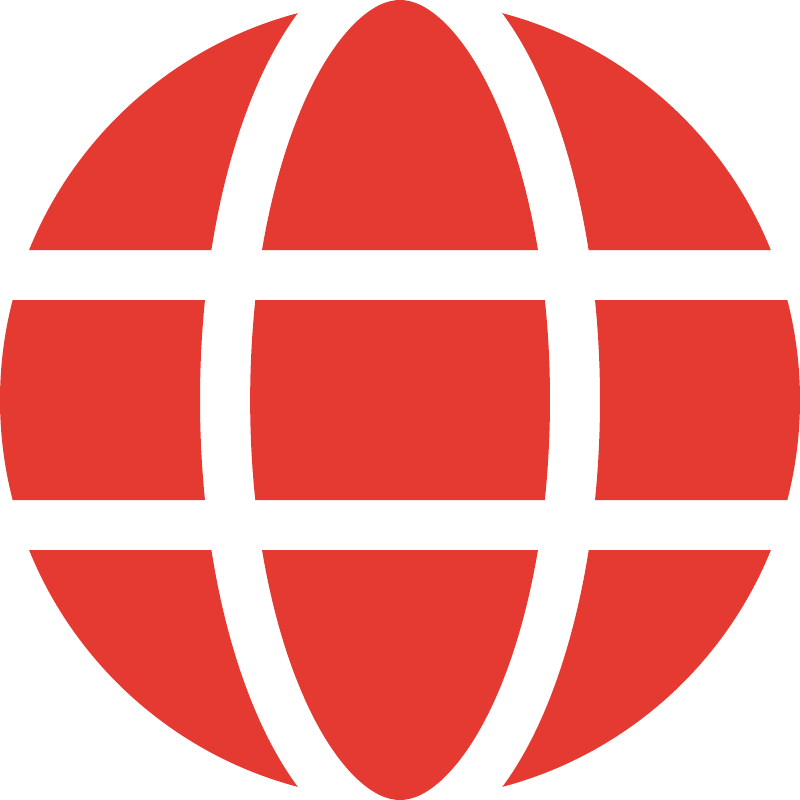}Project Page]{\url{https://openenvision.org/WorldAtlas}}
\checkdata[\covericon{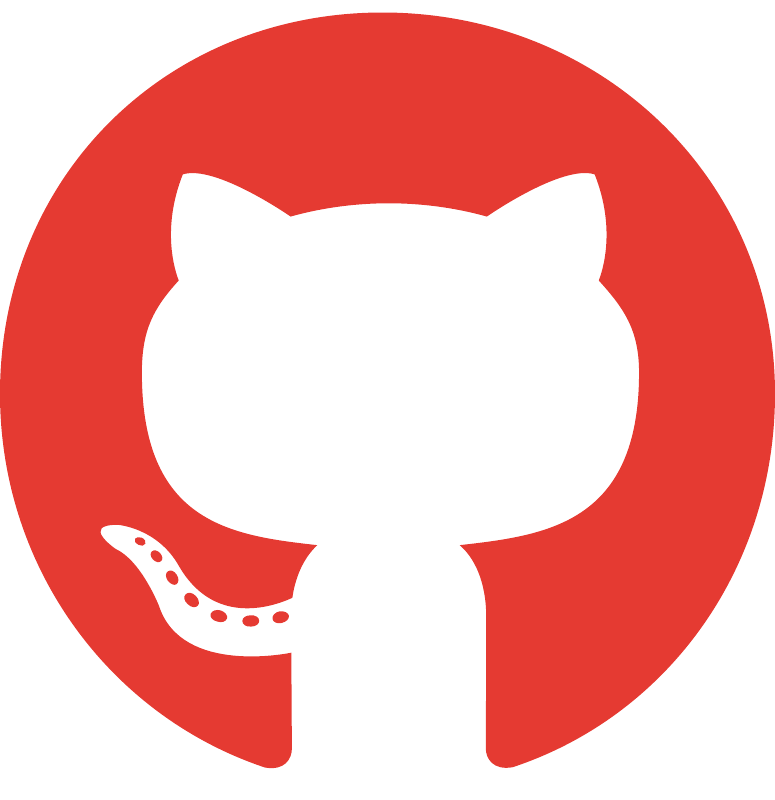}Code]{\url{https://github.com/OpenEnvision/WorldAtlas}}
\checkdata[\covericon{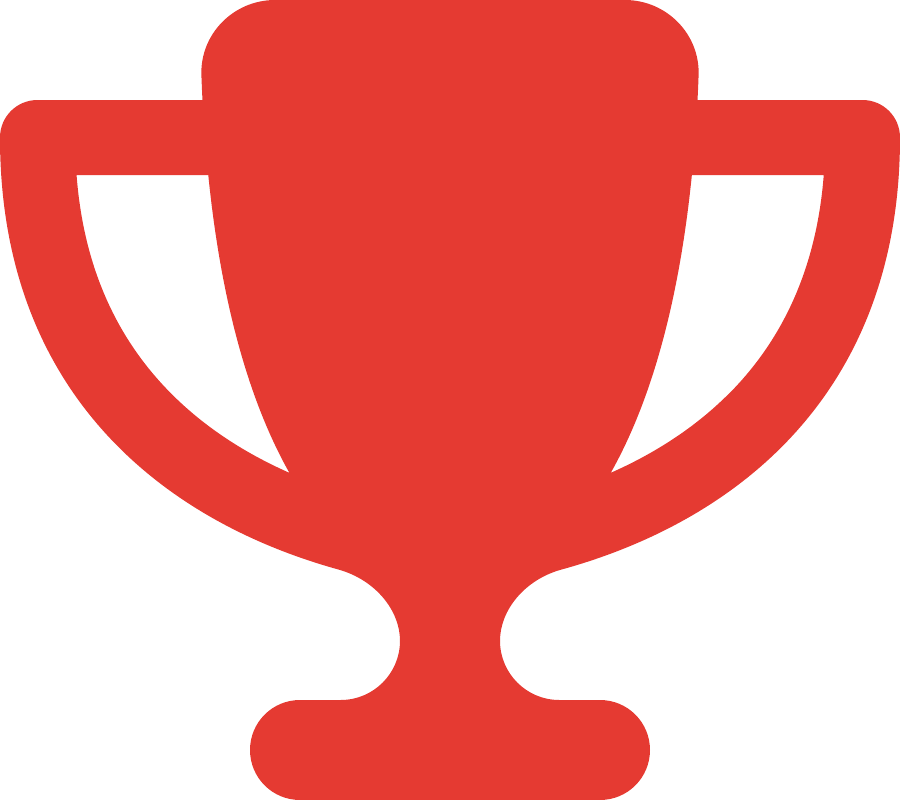}Leaderboard]{\url{https://openenvision.org/WorldAtlas/leaderboard}}

\begin{document}

\newgeometry{top=16mm,bottom=25mm,left=25mm,right=25mm}
\maketitle
\restoregeometry
\tableofcontents
\newpage
\pagestyle{reportstyle}

\input{sections/Introduction}
\input{sections/Taxonomy}
\input{sections/Arena}
\input{sections/Analysis}
\input{sections/Conclusion}

\clearpage

\begingroup
\raggedright
\bibliographystyle{plainnat}
\bibliography{main}
\endgroup
\clearpage

\beginappendix
\input{sections/appendix}

\end{document}

%% file: resources/packages.tex
\usepackage{natbib}

\usepackage{multirow}

\usepackage{cleveref}

\usepackage{amsmath}
\usepackage{dsfont}

\usepackage{subcaption}

%% file: tables/leaderboard_new/style.tex
\providecommand{\LBbest}[1]{{\color{oeredark}\bfseries #1}}
\providecommand{\LBsecond}[1]{\underline{#1}}
\providecommand{\LBlegend}{All scores are on $[0,100]$ ($\uparrow$). \LBbest{Bold red}: best; \LBsecond{underline}: second best. Ranks and emphasis use unrounded scores.}

%% file: sections/Introduction.tex
\section{Introduction}
\begin{figure}[H]
    \centering
    \includegraphics[width=\textwidth]{
        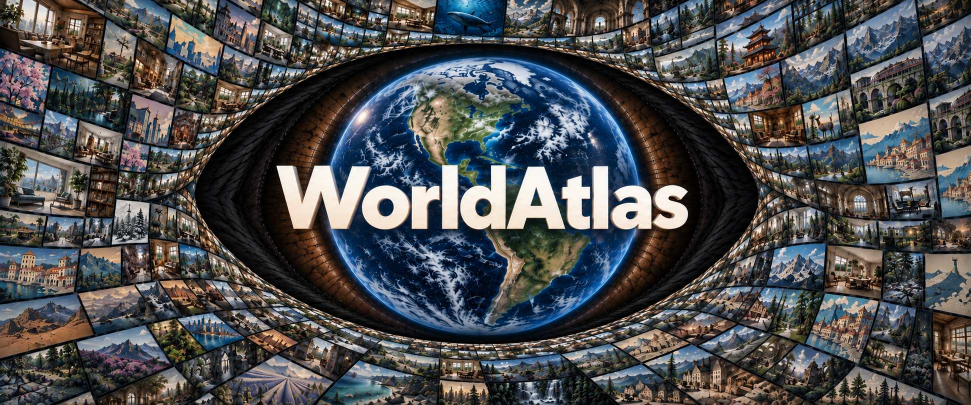
    }
    \caption{\textbf{WorldAtlas:} A unified, large-scale benchmark for advancing world intelligence through world generation.}
    \label{fig:teaser}
    \vspace{-1em}
\end{figure}

Recent advances in visual generation~\citep{openai2024sora} are shifting synthesis from isolated clips and assets toward world generation: the construction of environments that can be observed, evolved, and manipulated. A generated world, unlike a clip, is not exhausted by any single observation. Each rendered view is a partial projection of an underlying state that must remain the same world when revisited from a new viewpoint, advanced in time, or altered by an action. Systems pursuing this goal span general-purpose video synthesis~\citep{yang2024cogvideox,wan2025wan,nvidia2025cosmos}, camera-conditioned video generation~\citep{he2024cameractrl,bahmani2024ac3d}, explicit 3D and 4D scene generation~\citep{chung2023luciddreamer,wu2024cat4d}, and interactive video world models~\citep{bruce2024genie,zhang2025matrixgame}, and they differ substantially in representation, output format, and control interface. Their comparability therefore rests not on how a world is encoded internally but on whether their observable outputs sustain this invariance: entities and spatial relations must persist across viewpoints and time, state transitions must follow plausible dynamics, and control inputs must produce their intended causal effects while leaving unrelated content unchanged.

Evaluation has not kept pace with this shift. Most protocols still score a rollout at the perceptual level~\citep{huang2024vbench,liu2024evalcrafter} (Table~\ref{tab:benchmark-landscape}), through perceived quality, condition alignment, and temporal consistency, criteria a model can satisfy frame by frame without ever committing to a world behind them. Newer benchmarks probe physical plausibility~\citep{bansal2025videophy,li2025worldmodelbench} and camera control~\citep{duan2025worldscore}, mostly over short open-loop clips where long-horizon inconsistency rarely surfaces, while recent action-conditioned benchmarks extend evaluation to multi-turn or minute-scale rollouts~\citep{fang2026iworldbench,xu2026worldmark,xu2026worldroambench}; yet across both lines, each benchmark remains tied to a particular representation, model class, or control interface, so capabilities that ought to be compared are measured under incommensurable protocols. To broaden coverage, recent work increasingly employs general-purpose LLMs, MLLMs, and agentic harnesses as judges~\citep{zheng2023llmjudge,chen2026harnessevalw}. Such judges reach world properties that fixed metrics miss, yet remain susceptible to hallucination~\citep{li2023pope} and evaluation hacking, reporting objects, relations, or causal events that never appear, or responding to superficial visual cues, embedded text~\citep{hwang2025foolingjudges}, and prompt phrasing~\citep{pan2026bileveljudge} rather than to scene structure. More fundamentally, no judge of rendered observations can determine from appearance alone whether they arise from a persistent and causally coherent world; settling that question requires interrogating the world rather than scoring its renderings, through transformations whose correct outcome is fixed in advance.
\input{tables/leaderboard_new/benchmark_landscape}

To operationalize this principle, we introduce \textbf{WorldAtlas} (Figure~\ref{fig:teaser}), a large-scale benchmark for general world generation systems. WorldAtlas decomposes world generation into distinct capabilities and probes each with transformations whose correct outcome is established in advance, so that a system is judged by what its world does under a specified query rather than by how its renderings appear in aggregate. Because a shared next-state specification is mapped to each model's native interface, a single protocol covers video, 3D, 4D, and interactive systems without presuming a common internal representation, output format, or explicit world state. WorldAtlas comprises 10,000+ curated assets spanning diverse scenes and probing viewpoint transformation, temporal evolution, physical events, and action-conditioned change, and reports four capabilities that together span observation, evolution, and intervention. \textbf{Generative quality} measures visual fidelity and condition alignment. \textbf{Spatiotemporal consistency} tests whether object identities, geometry, and spatial relations persist across viewpoints and time. \textbf{Physical plausibility} assesses whether state transitions follow credible dynamics. \textbf{Controllability} examines whether instructions, camera trajectories, and actions produce their intended effects while leaving unrelated scene content intact. An orthogonal long-horizon \textbf{memory} further tests whether previously observed content is preserved and recovered upon revisitation. Every metric enters the suite only after an audit of its discriminative power, robustness to nuisance variation, redundancy, and agreement with human judgments, with new measures introduced where existing metrics leave gaps, so that a higher score reflects a more capable world generator rather than a less demanding test. Dimension scores are reported alongside the overall score, so that strong visual quality cannot mask failures in geometry, physics, or control.

Across 44 models/variants and 113 leaderboard runs, the properties a coherent world must jointly satisfy repeatedly come apart. Strong aggregate performance does not ensure controllability: in static generation, models ranked second through tenth lie within $2.57$ overall points yet span $39.21$--$56.38$ in control, and the two strongest camera followers rank only 31st and 34th. Temporal consistency and physical plausibility dissociate: in dynamic generation, the two most consistent eligible models ($94.40$ and $90.10$) score $32.93$ and $37.88$ on physical plausibility. From 30 to 60 seconds, local smoothness survives while action fidelity and scene recovery erode: the median smoothness change is $-0.02$, whereas strict action accuracy declines for 18 of 19 shared models and rendering recovery for 17. Memory itself decomposes: the model that most often passes the return gate leads in neither geometric closure nor rendering recovery, while the strongest recoverers rarely pass it. No model leads on every dimension. What remains is less a deficit of realism than a failure to sustain a world that persists, evolves coherently, and changes only as intended. Progress toward world intelligence therefore hinges on reconciling open-ended generation with the physical and causal constraints of a persistent world.

The main contributions of this paper are as follows:
\begin{itemize}
    \item \textbf{Unified Evaluation Protocol for World Generation.} We introduce \textbf{WorldAtlas}, a large-scale unified benchmark that evaluates world generation through video alone. Because every generator models a dynamic world that evolves under external conditions and can be observed as video, a single next-state protocol scores all outputs in one shared observation space, comparing the generated worlds.

    \item \textbf{Large-scale Diagnostic Suite for World Generation.} We curate over 10{,}000 evaluation assets: 5{,}000 core world specifications, 960 long-horizon memory inputs, and 4{,}961 evaluator-side reference videos. Across diverse scenes, the suite probes what should persist across viewpoints and time and what should change through physical events and interventions, distinguishing faithful world evolution from unintended state changes that aggregate perceptual scores can otherwise conceal.

    \item \textbf{Unified Evaluation of World Generation Paradigms.} Across 44 generation systems, none yet masters world generation: visual quality often outpaces the world behind it. Strong static rendering rarely coexists with faithful camera control, near-tied dynamic leaders trade consistency against physics, and long-horizon rollouts stay locally smooth as action fidelity and scene recoverability erode.

\end{itemize}

%% file: tables/leaderboard_new/benchmark_landscape.tex
\begingroup
\definecolor{benchblue}{HTML}{416BA9}
\definecolor{benchgold}{HTML}{AA8132}
\definecolor{benchgray}{HTML}{B9BFC4}
\newcommand{\benchfull}[1][benchblue]{\tikz[baseline=-0.5ex]{\draw[#1,line width=.55pt] (0,0) circle (.87ex);\draw[#1,line width=.55pt] (-.43ex,0)--(-.08ex,-.32ex)--(.48ex,.37ex);}}
\newcommand{\benchpartial}{\tikz[baseline=-0.5ex]{\fill[benchgold] (0,0) -- (90:.87ex) arc (90:270:.87ex) -- cycle;\draw[benchgold,line width=.55pt] (0,0) circle (.87ex);}}
\newcommand{\benchnone}{\tikz[baseline=-0.5ex]{\draw[benchgray,line width=.55pt] (0,0) circle (.87ex);\draw[benchgray,line width=.55pt] (-.35ex,0)--(.35ex,0);}}
\newcommand{\benchhead}[1]{{\sffamily\bfseries #1}}
\newcommand{\benchheading}[2]{\makecell[c]{\benchhead{#1}\\\benchhead{#2}}}
\begin{table}[H]
\centering
\caption{\textbf{Comparison of benchmarks.} General video benchmarks largely score short clips on quality and text alignment, and world-model benchmarks probe isolated capabilities. Among the benchmarks listed, WorldAtlas alone directly covers all seven criteria and reports the largest case count.}
\label{tab:benchmark-landscape}
\vspace{-0.5em}
{\fontsize{7.25}{9.6}\selectfont
\setlength{\tabcolsep}{1.1pt}
\renewcommand{\arraystretch}{1.14}
\begin{tabularx}{\linewidth}{>{\raggedright\arraybackslash}Xr*{11}{c}}
\toprule
\multirow{2}{*}{\benchhead{Benchmark}} &
  \multicolumn{2}{c}{\benchhead{Scale}} &
  \multicolumn{6}{c}{\benchhead{Evaluation setup}} &
  \multicolumn{4}{c}{\benchhead{Capability coverage}} \\
\cmidrule(lr){2-3}\cmidrule(lr){4-9}\cmidrule(l){10-13}
  & \benchhead{Cases} & \benchhead{Models}
  & \benchhead{Inputs} & \benchhead{Scoring} & \benchheading{Multi-}{scene}
  & \benchheading{Camera}{Ctrl.} & \benchheading{Multi-}{style} & \benchhead{Rollout}
  & \benchhead{Quality} & \benchhead{Control} & \benchheading{S--T}{consist.} & \benchhead{Physics} \\
\midrule
\multicolumn{13}{l}{\benchhead{General video generation benchmarks}} \\
\rowcolor{tabalt}
EvalCrafter \citep{liu2024evalcrafter} & 700 prompts & 8
  & T & Metrics & \benchnone & \benchpartial & \benchpartial & ---
  & \benchfull & \benchpartial & \benchpartial & \benchnone \\
VBench (v1) \citep{huang2024vbench} & 946 prompts & 4
  & T & Metrics & \benchnone & \benchpartial & \benchpartial & ---
  & \benchfull & \benchpartial & \benchpartial & \benchnone \\
\rowcolor{tabalt}
VBench-2.0 \citep{zheng2025vbench2} & 1,013 prompts & 4
  & T & Hybrid & \benchpartial & \benchfull & \benchnone & 5.0--10.1\,s
  & \benchpartial & \benchfull & \benchfull & \benchfull \\
Video-Bench \citep{han2025videobench} & 419 prompts & 7
  & T & LLM judge & \benchnone & \benchnone & \benchpartial & ---
  & \benchfull & \benchpartial & \benchpartial & \benchpartial \\
\midrule
\multicolumn{13}{l}{\benchhead{World model benchmarks}} \\
\rowcolor{tabalt}
WorldSimBench \citep{qin2025worldsimbench} & --- & 8
  & I/T & Hybrid & \benchnone & \benchnone & \benchpartial & ---
  & \benchfull & \benchfull & \benchpartial & \benchpartial \\
WorldModelBench \citep{li2025worldmodelbench} & 350 & 14
  & I/T & LLM judge & \benchnone & \benchnone & \benchpartial & ---
  & \benchpartial & \benchpartial & \benchpartial & \benchfull \\
\rowcolor{tabalt}
WorldScore \citep{duan2025worldscore} & 3,000 & 20
  & I/T/C & Metrics & \benchfull & \benchfull & \benchfull & ---
  & \benchfull & \benchfull & \benchfull & \benchpartial \\
MIND \citep{ye2026mind} & 150 & 2
  & I/V/C & Metrics & \benchnone & \benchfull & \benchpartial & ---
  & \benchfull & \benchfull & \benchfull & \benchnone \\
\rowcolor{tabalt}
Omni-WorldBench \citep{wu2026omniworldbench} & 1,068 & 18
  & I/T/C & Hybrid & \benchnone & \benchfull & \benchpartial & ---
  & \benchfull & \benchfull & \benchfull & \benchpartial \\
WorldMark \citep{xu2026worldmark} & 500 & 10
  & I/T/C & Metrics & \benchnone & \benchfull & \benchfull & 20/40/60\,s
  & \benchfull & \benchfull & \benchfull & \benchnone \\
\rowcolor{tabalt}
iWorld-Bench \citep{fang2026iworldbench} & 4,900 & 14
  & I/T/C & Metrics & \benchnone & \benchfull & \benchnone & 3.2--7.6\,s
  & \benchfull & \benchfull & \benchpartial & \benchnone \\
WBench \citep{ying2026wbench} & 289 & 20
  & I/T/C & Hybrid & \benchnone & \benchfull & \benchfull & 2--9 turns
  & \benchfull & \benchfull & \benchfull & \benchfull \\
\rowcolor{tabalt}
MBench \citep{zhang2026mbench} & 1,040 & 14
  & I/T/C & Hybrid & \benchnone & \benchfull & \benchnone & $\sim$25\,s
  & \benchpartial & \benchfull & \benchfull & \benchpartial \\
WorldOlympiad \citep{zhao2026worldolympiad} & 1,000 & 8
  & I/T/C & Hybrid & \benchnone & \benchfull & \benchpartial & ---
  & \benchpartial & \benchfull & \benchfull & \benchfull \\
\rowcolor{tabalt}
WorldRoamBench \citep{xu2026worldroambench} & 1,006 & 12
  & I/T/C & Hybrid & \benchnone & \benchfull & \benchfull & 10--60\,s
  & \benchfull & \benchfull & \benchfull & \benchfull \\
WorldExam \citep{yang2026worldexam} & 1,474 & 20
  & I/T/C & Hybrid & \benchnone & \benchfull & \benchfull & ---
  & \benchfull & \benchfull & \benchfull & \benchfull \\
\rowcolor{tabalt}
HappyWorld-Bench \citep{bai2026happyworld} & 1,692 & 14/9/8\textsuperscript{a}
  & I/T/C & Hybrid & \benchfull & \benchfull & \benchpartial & $\leq$60\,s
  & \benchfull & \benchfull & \benchfull & \benchfull \\
\midrule
\rowcolor{oeaccent}
\textcolor{oeredark}{\textbf{WorldAtlas}} & \textbf{5,000} & \textbf{44}
  & \textbf{I/T/C} & \textbf{Metrics} & \benchfull[oeredark] & \benchfull[oeredark] & \benchfull[oeredark] & \textbf{30/60\,s}
  & \benchfull[oeredark] & \benchfull[oeredark] & \benchfull[oeredark] & \benchfull[oeredark] \\
\bottomrule
\end{tabularx}
}
\par\vspace{0.4em}
\begin{minipage}{\linewidth}
\fontsize{7.2}{9.2}\selectfont
\benchfull\ Direct coverage\quad
\benchpartial\ Limited or indirect coverage\quad
\benchnone\ No documented coverage\par
\benchhead{Inputs}: image (I), video (V), text (T), camera/action controls (C).
\benchhead{Scoring}: Metrics, fixed measures including learned predictors; LLM judge, (vision-)language model judgments; Hybrid, both.
\benchhead{Multi-scene}: transitions into specified new regions of one world.
\benchhead{Camera Ctrl.}: a dedicated score for following requested camera motion.
\benchhead{Multi-style}: explicit style categories.
Open-ended or text-scored transitions, qualitative or proxy camera checks, and prompt-only or mixed styles count as limited.
\benchhead{Rollout}: reported durations or turns. \benchhead{S--T consist.}: spatiotemporal consistency.\par
\textsuperscript{a}\,Evaluated models across three tracks: 14 video, 9 spatial, and 8 embodied.\par
\end{minipage}
\end{table}
\vspace{-1em}
\endgroup

%% file: sections/Taxonomy.tex
\section{Background and Related Works}
\label{sec:background-related}

\subsection{World Generation Benchmarks}
\label{subsec:world-generation-benchmarks}
World generation benchmarks have progressed from scoring isolated observations toward testing whether a generated world remains coherent and responsive (Table~\ref{tab:benchmark-landscape}). Perceptual benchmarks such as VBench~\citep{huang2024vbench} and EvalCrafter~\citep{liu2024evalcrafter} assess visual fidelity, text alignment, motion quality, and temporal or subject consistency over short clips, criteria that local plausibility alone can satisfy. Physics-oriented benchmarks such as VideoPhy~\citep{bansal2025videophy}, PhyGenBench~\citep{meng2025phygenbench}, Physics-IQ~\citep{motamed2026physicsiq}, and WorldModelBench~\citep{li2025worldmodelbench} probe law-governed outcomes through controlled experiments or concept-specific prompts, but remain confined to video generation. WorldScore~\citep{duan2025worldscore} spans representations by casting video, 3D, and 4D generation as camera-conditioned next-scene generation, yet covers physical dynamics only partially and leaves memory and action-conditioned interaction untested. Interactive benchmarks fill part of this gap: WorldSimBench~\citep{qin2025worldsimbench}, iWorld-Bench~\citep{fang2026iworldbench}, and WorldMark~\citep{xu2026worldmark} probe action following; MIND~\citep{ye2026mind}, MBench~\citep{zhang2026mbench}, and Omni-WorldBench~\citep{wu2026omniworldbench} test memory under revisitation, occlusion, and state change; and broader suites such as WBench~\citep{ying2026wbench}, WorldOlympiad~\citep{zhao2026worldolympiad}, WorldRoamBench~\citep{xu2026worldroambench}, WorldExam~\citep{yang2026worldexam}, and HappyWorld-Bench~\citep{bai2026happyworld} combine several of these capabilities. In parallel, evaluation increasingly relies on MLLM judges or agents that actively interrogate worlds~\citep{zheng2023llmjudge,chen2026harnessevalw}, extending coverage but inheriting the hallucinations and shortcut biases of the underlying models~\citep{li2023pope,hwang2025foolingjudges,pan2026bileveljudge}. Coverage has thus broadened along two disjoint fronts: breadth across paradigms has so far come without breadth across capabilities, and vice versa. WorldAtlas unites both from a single premise: any world generator, whatever its representation, models a 4D world that evolves under external conditions and is observable as video. One next-state protocol therefore evaluates video, 3/4D, and interactive systems in a shared observation space, comparing the worlds they produce rather than the representations they use. WorldAtlas applies this protocol to over 10{,}000 curated assets and reports four capability dimensions individually and an orthogonal memory axis that measures whether states persist, not how well any single state is rendered.

\subsection{World Generation Models}
\label{subsec:world-generation-models}
World generation models differ less in what they render than in where they keep world state and how they update it. Video foundation models such as Sora~\citep{openai2024sora}, CogVideoX~\citep{yang2024cogvideox}, Wan~\citep{wan2025wan,wan2025wan22}, and Cosmos~\citep{nvidia2025cosmos} learn appearance and dynamics in spatiotemporal latents, scaling to open-domain synthesis but leaving geometry and state implicit within a bounded context. Camera-conditioned models expose viewpoint as a control: CameraCtrl~\citep{he2024cameractrl} and AC3D~\citep{bahmani2024ac3d} inject poses into video diffusion, GEN3C~\citep{ren2025gen3c} keeps a persistent 3D cache, and SANA-WM~\citep{zhu2026sanawm} extends camera control to minute-scale sequences. Structured 3D methods instead store state in spatial representations, from the meshes of SceneScape~\citep{fridman2023scenescape} and Text2Room~\citep{hollein2023text2room} to the Gaussians of LucidDreamer~\citep{chung2023luciddreamer} and the surfels of WonderWorld~\citep{yu2024wonderworld}, while WorldGen~\citep{wang2025worldgen} and Lyra~2.0~\citep{shen2026lyra2} generate traversable scenes. Revisits and viewpoint control thus come nearly free, but the geometry is largely static and accumulates reconstruction error as it grows~\citep{schneider2025worldexplorer}. 4D methods make this structure dynamic: 4D-fy~\citep{bahmani2023fourdfy}, CAT4D~\citep{wu2024cat4d}, and DimensionX~\citep{sun2025dimensionx} pair generative priors with dynamic representations, WorldReel~\citep{fang2025worldreel} jointly generates video, geometry, and motion, and LivingWorld~\citep{mun2026livingworld} animates scenes with persistent motion fields, yet most remain bounded in space and time and action-agnostic. Interactive video models close the loop with action conditioning: Genie~\citep{bruce2024genie}, GameNGen~\citep{valevski2024gamengen}, and Matrix-Game~\citep{zhang2025matrixgame} established the setting, WorldPlay~\citep{sun2025worldplay} and Matrix-Game~3.0~\citep{wang2026matrixgame3} add memory, and LingBot-World~2.0~\citep{gao2026lingbotworld2} sustains minute-scale interaction. But their state remains confined to a finite context, leaving long-horizon persistence and precise control fragile~\citep{xiao2025worldmem,xu2026worldroambench}. The lines now converge: learned models externalize state, explicit methods borrow video priors, and code world models go furthest, encoding state and rules as executable programs rendered by an engine or video model~\citep{chen2026codeworldmodel,huang2026programmableworldmodel}. Because hybrids can draw the line between explicit state and learned synthesis almost anywhere, model class no longer predicts whether a system will forget, freeze, or ignore its user, so capability must be measured on the generated world itself: whether it persists, evolves plausibly, and responds to control.

%% file: sections/Arena.tex
\section{WorldAtlas Arena}
\label{sec:arena}

\subsection{Design Overview}
\begin{figure}[H]
    \centering
    \includegraphics[width=\textwidth]{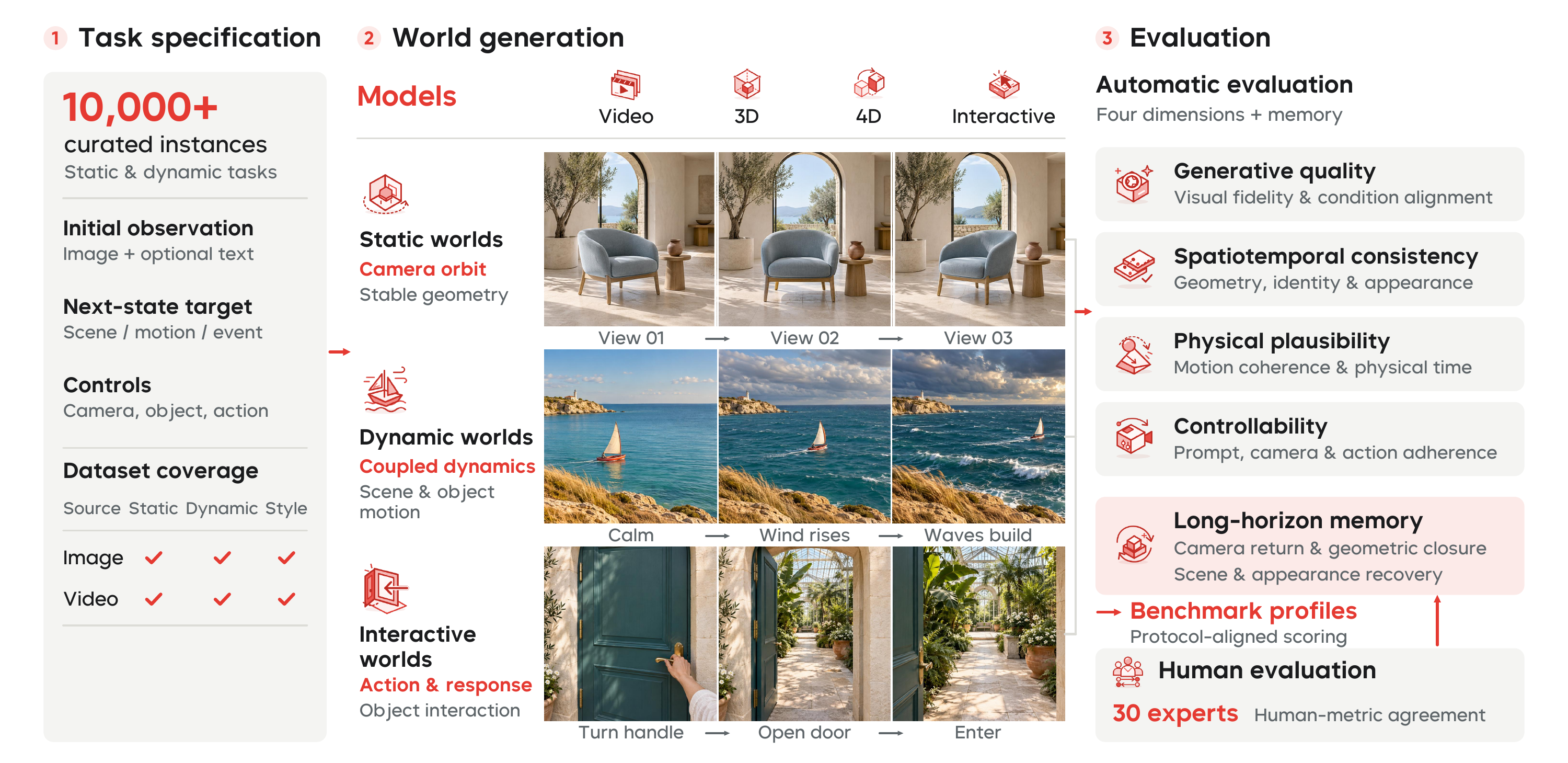}
    \caption{\textbf{Design overview of WorldAtlas Arena.} (1)~Each specification among over 10,000 curated assets comprises an observed image, a next-state target, a camera trajectory, and optional object or action controls. (2)~Model-specific adapters map these shared specifications to video, 3D, 4D, and interactive systems for static, dynamic, and interactive generation. (3)~Automated metrics assess generative quality, spatiotemporal consistency, physical plausibility, and controllability; separate long-horizon tests probe memory. Metrics are validated against 200 domain annotators (including 30 senior experts).}
    \label{fig:arena_overview}
    \vspace{-0.5em}
\end{figure}

WorldAtlas operationalizes world generation through a unified next-state protocol over a 4D world (Figure~\ref{fig:arena_overview}): each system advances a specified world state through its native interface and outputs the result as video, so that all capabilities are evaluated in a shared observation space without assuming any internal representation. The protocol comprises three core components: \textbf{(i) Standardized world specifications.} Each specification specifies an observed visual context, a target world outcome, and, where applicable, viewpoint trajectories, object-level controls, or state-changing interventions, thereby decoupling the task objective from each system's native interface. Task semantics are preserved across interfaces, with all transformations and unsupported conditioning channels documented to ensure reproducibility and to distinguish native control from proxy conditioning. \textbf{(ii) Large-scale and diverse evaluation suite.} WorldAtlas comprises 5,000 curated specifications supporting static, dynamic, and, where applicable, interaction-conditioned evaluation. To probe generalization across scene and control regimes, the suite spans indoor and outdoor environments, photorealistic and stylized content, diverse physical events, and both camera- and object-controllable settings. \textbf{(iii) Multidimensional metric suite.} Outputs are evaluated along four dimensions, namely generative quality, spatiotemporal consistency, physical plausibility, and controllability, together with an orthogonal long-horizon memory axis. Because no single score suffices as evidence of world generation capability, we audit candidate metrics for discriminative power, robustness to nuisance variation, redundancy, and agreement with human judgments, retaining validated measures and developing new ones where existing metrics fall short.

Together, these components make video the medium of evaluation rather than its object: each dimension interrogates a different property of the 4D world behind the frames. Generative quality asks whether this world is faithfully rendered, spatiotemporal consistency whether its entities, geometry, and spatial relations persist across viewpoints and time, physical plausibility whether its state evolves under credible dynamics, and controllability whether interventions take effect without disturbing unrelated content; memory extends the test of persistence to long-horizon revisitation. Reporting dimension scores alongside the overall score ensures that strong visual quality cannot mask a world that fails to persist, evolve plausibly, or respond as intended.

\subsection{World Specification}
\label{subsec:arena_tasks}

\begin{figure}[H]
    \centering
    \includegraphics[width=\linewidth]{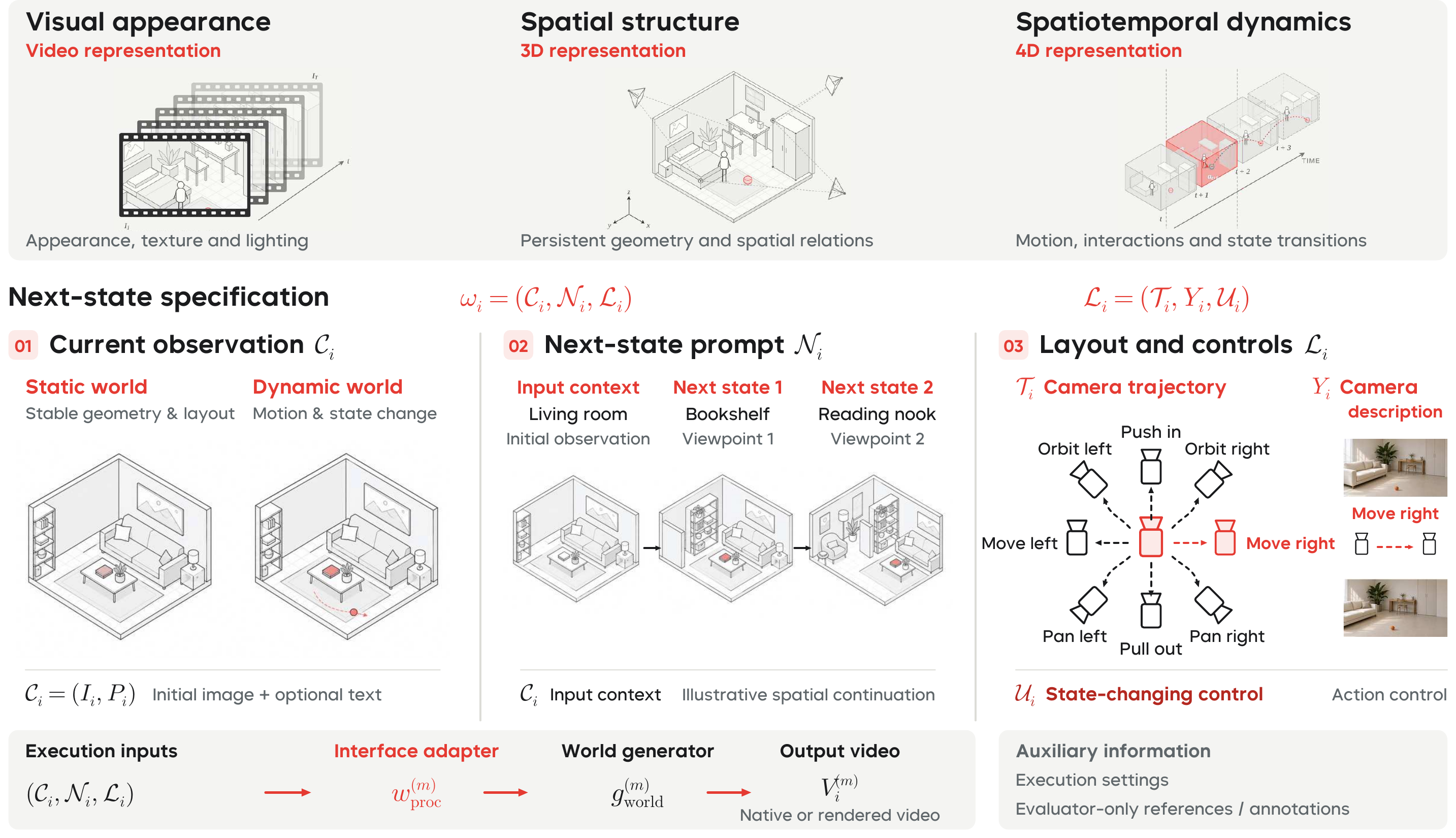}
    \caption{\textbf{World specification.} \textit{Top:} Video, 3D, and 4D representations capture the appearance, spatial structure, and dynamics of one world. \textit{Middle:} A specification $\omega_i=(\mathcal{C}_i,\mathcal{N}_i,\mathcal{L}_i)$ defines where the world starts, which state comes next, and how the transition is viewed and controlled. \textit{Bottom:} Model-specific adapters translate $\omega_i$ into each generator's native inputs, and all outputs are evaluated as native or rendered video.}
    \label{fig:world_spec}
    \vspace{-1em}
\end{figure}

\textbf{Definition.}
WorldAtlas Arena formulates world generation as next-state generation (Figure~\ref{fig:world_spec}). Each world specification comprises an observed image, a next-state target described in text, and layout and control inputs that specify the camera trajectory and, where applicable, object-level controls or state-changing interventions. Given a specification, a system outputs a video depicting a world state absent from the input, such as an unobserved viewpoint, a future time, or the outcome of an intervention; ``next'' thus denotes a state transition rather than the immediately following frame. Systems with explicit 3D or 4D representations produce this video by rendering along the specified camera trajectory. Regardless of modality, generated observations must remain consistent with the available evidence in terms of entity existence and identity, geometry, appearance, spatial relations, and environmental state, while correctly realizing the changes required by the specified transition.

\textbf{Formulation.}
We decompose world generation into a sequence of \emph{next-state generation} tasks. A scene is an observation from a particular viewpoint, whereas a world state is the configuration underlying it, including entities, geometry, appearance, spatial relations, dynamics, and the persistent effects of prior changes. The next state may therefore correspond to an unobserved viewpoint, a later time, or the outcome of an intervention, not necessarily the immediately following frame. Each task is specified by a triplet
\[
    \omega_i = (\mathcal{C}_i, \mathcal{N}_i, \mathcal{L}_i),
    \qquad
    \mathcal{C}_i = (I_i, P_i),
    \qquad
    \mathcal{L}_i = (\mathcal{T}_i, Y_i, \mathcal{U}_i),
\]
where the current observation $\mathcal{C}_i$ comprises an image $I_i$ and an optional text description $P_i$, and $\mathcal{N}_i$ is a text prompt describing the next state without prescribing a unique pixel-level result. The layout and control $\mathcal{L}_i$ consists of a camera trajectory $\mathcal{T}_i = (\boldsymbol{\Pi}_{i,1}, \ldots, \boldsymbol{\Pi}_{i,H_i})$ of $H_i$ camera matrices, a text prompt $Y_i$ describing the camera movement, and an optional sequence of state-changing controls $\mathcal{U}_i$. Three task regimes follow: spatial continuation moves the camera along $\mathcal{T}_i$ with $\mathcal{U}_i = \varnothing$ while the world persists; autonomous evolution keeps $\mathcal{U}_i = \varnothing$ but advances time; and intervention-conditioned generation sets $\mathcal{U}_i \neq \varnothing$, with $\mathcal{N}_i$ describing the intended outcome. A world generation model $m$ then generates a video
\[
    V_i^{(m)} = g_{\mathrm{world}}^{(m)}\big(w_{\mathrm{proc}}^{(m)}(\mathcal{C}_i, \mathcal{N}_i, \mathcal{L}_i)\big),
    \label{eq:next-state-generation}
\]
where $g_{\mathrm{world}}^{(m)}$ denotes the model, whose output is rendered along $\mathcal{T}_i$ when it uses an explicit 3D or 4D representation, and $w_{\mathrm{proc}}^{(m)}$ is a model-specific pre-processing step that adapts the encoding of the specification to the model's interface, for instance substituting $Y_i$ for $\mathcal{T}_i$ when camera matrices are unsupported, without altering its task semantics. This factorization separates where the world is observed, specified by $\mathcal{T}_i$ and $Y_i$, from what it should contain and how it should change, specified by $\mathcal{N}_i$ and $\mathcal{U}_i$.

\textbf{Task regimes.}
WorldAtlas Arena organizes instances into two regimes according to the source of variation in the rollout: viewpoint change over a fixed world state, or state change under a fixed or explicitly controlled viewpoint. Each regime constrains the factor that the other varies, so variation required in one constitutes an error in the other. The regimes are complementary rather than hierarchical: a model may sustain a coherent static scene yet fail to evolve it plausibly, or produce convincing motion within a world that does not persist under viewpoint change.

\begin{itemize}[leftmargin=*, itemsep=2pt, topsep=2pt]
    \item \textbf{Static world generation} evaluates spatial persistence. The world state is time-invariant ($\mathcal{U}_i=\varnothing$, no temporal evolution), and all variation arises from camera motion specified by $\mathcal{T}_i$ and $Y_i$, with $\mathcal{N}_i$ describing the content revealed through spatial continuation. All generated views must be explainable by a single persistent 3D scene. Re-observed regions preserve entity identity, appearance, geometry, topology, materials, and spatial and semantic relations across viewpoints and generation steps. Newly revealed regions extend the observed scene coherently, and any change in world state counts as inconsistency rather than dynamics.

    \item \textbf{Dynamic world generation} evaluates temporal transition. The world state evolves as specified by $\mathcal{N}_i$, and all Image Dynamic tasks specify a fixed camera pose throughout the rollout so that scene dynamics are not confounded with camera motion. Passive instances ($\mathcal{U}_i=\varnothing$) assess autonomous evolution from the initial state, whereas event-conditioned instances specify a single initiating event or action in $\mathcal{U}_i$ and assess its consequences. Throughout the horizon, the rollout must depict a single persistent world undergoing continuous, physically plausible change. Entity identity and spatiotemporal continuity are preserved, and every transition remains consistent with the initial evidence and, where applicable, the specified cause.
\end{itemize}

\subsection{Dataset Curation}
\begin{figure}[H]
    \centering
    \includegraphics[width=\textwidth]{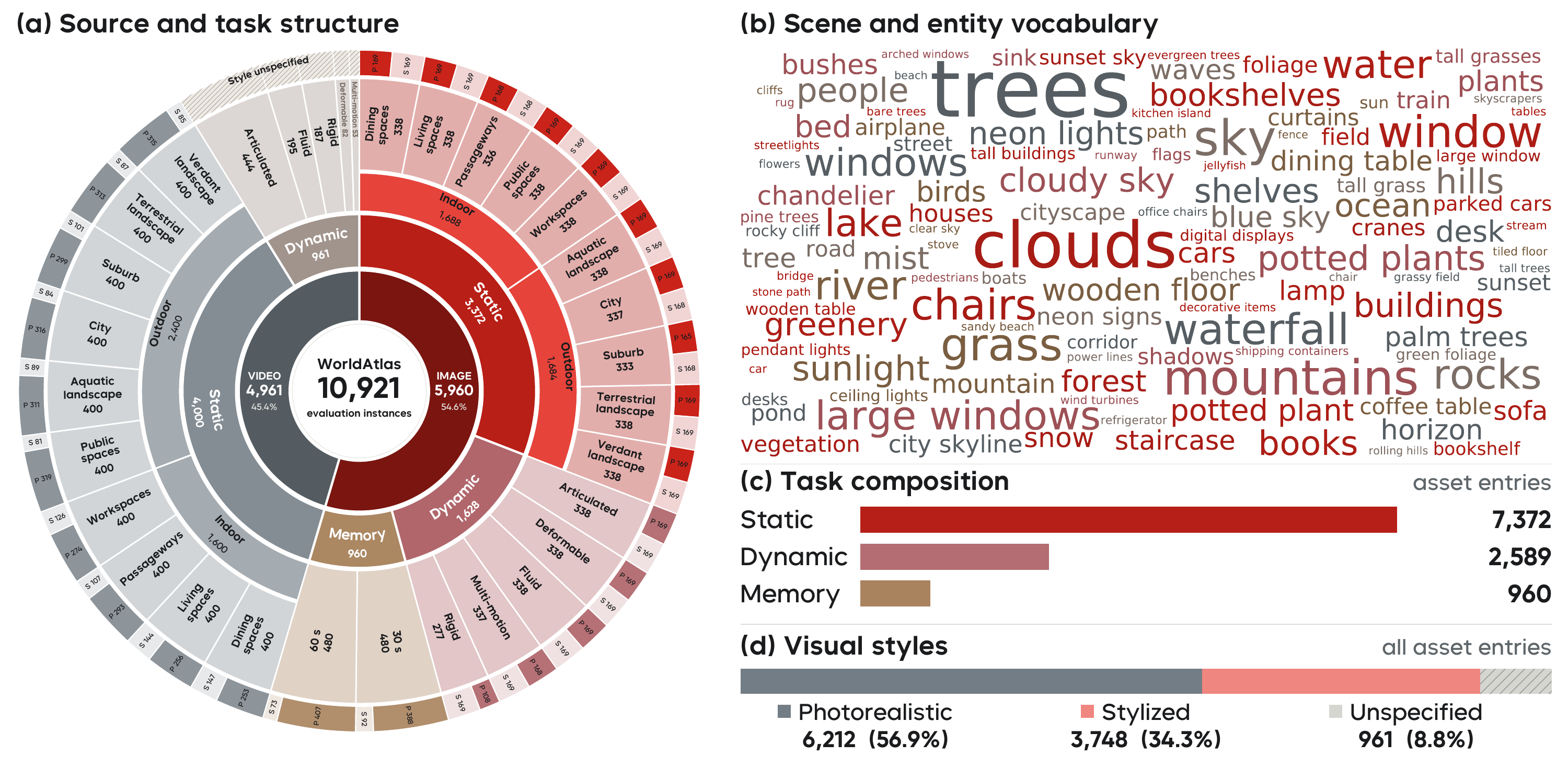}
    \caption{\textbf{WorldAtlas dataset composition and vocabulary.}
    (a) Asset hierarchy; (b) qualitative scene and entity word cloud;
    (c) asset composition; and (d) visual-style distribution.
    Counts cover 10,921 asset entries: 5,000 core image inputs, 960 duration-specific memory inputs, and 4,961 evaluator-side reference videos.
    In panels~(a) and~(d), the 961 dynamic reference videos appear under ``Unspecified'' because they are not split by style tag in the summary inventory, although this pool contains both photorealistic and stylized clips (Figure~\ref{fig:photorealistic-dynamic-world-videos}).
    }
    \label{fig:worldatlas-composition-vocabulary}
\end{figure}

WorldAtlas Arena contains 5,000 core image-conditioned world specifications---3,372 static and 1,628 dynamic---whose hierarchy, vocabulary, and style distribution are summarized in Figure~\ref{fig:worldatlas-composition-vocabulary}. Each starts from a single observed image and includes a next-state target and applicable controls, spanning indoor and outdoor environments and photorealistic and stylized domains. Long-horizon memory evaluation uses two additional, duration-specific suites with 480 inputs at 30 seconds and 480 at 60 seconds. Separately, 4,961 reference videos (4,000 static and 961 dynamic) provide evaluator-side evidence; these clips are not additional generation tasks and are never provided to the evaluated models. Following the notation above, each instance is a world specification $\omega_i=(\mathcal{C}_i,\mathcal{N}_i,\mathcal{L}_i)$, where $\mathcal{C}_i=(I_i,P_i)$ pairs the observed image with its verified description, $\mathcal{N}_i$ is the next-state prompt, and $\mathcal{L}_i=(\mathcal{T}_i,Y_i,\mathcal{U}_i)$ contains the camera trajectory, its textual description, and optional state-changing controls. Reference clips and annotations are stored separately and are never provided to the evaluated models.

\subsubsection{Curation of the Current Observation \texorpdfstring{$\mathcal{C}$}{C}}
The current observation $\mathcal{C}_i=(I_i,P_i)$ pairs an image with its description. We source candidate images and videos from the candidate pools and collection channels summarized in Table~\ref{tab:worldatlas-source-datasets} and apply the filtering
pipeline in Appendix~\ref{app:filtering}; each retained candidate is captioned and assigned to a predefined category, and every caption and label is manually verified. Retained-entry statistics
are reported in Table~\ref{tab:worldatlas-dataset-statistics}, and illustrative cases in Appendix~\ref{app:dataset-cases}.

\begin{itemize}[leftmargin=*, itemsep=2pt, topsep=2pt]
    \item \textbf{Static and dynamic worlds.}
    Static-world observations span ten scene categories, five indoor and five outdoor, testing whether geometry, entity identity, and spatial relations persist under viewpoint changes. Dynamic-world observations cover five motion categories: rigid-body motion, articulated motion, deformable motion, fluid dynamics, and multi-motion~\citep[Table~S4]{duan2025worldscore}. They test whether world states evolve through physically plausible dynamics while maintaining entity identity and spatiotemporal continuity.

    \item \textbf{Photorealistic and stylized domains.}
    Photorealistic observations provide naturalistic cues to material, illumination, and depth. For each selected photorealistic instance, we assign one of seven predefined styles~\citep[App.~B.2]{duan2025worldscore}, append the style directive to $P_i$, and generate the stylized $I_i$ with a text-to-image model. Video-derived instances are stylized through source-conditioned video-to-video generation, and the stylized initial frame serves as $I_i$. Each stylized instance shares the next-state prompt and controls of its photorealistic source, so that within-source comparisons hold the intended transition and controls fixed. Such comparisons remain conditional on the preservation checks in Appendix~\ref{app:stylization}.

    \item \textbf{Indoor and outdoor environments.}
    Indoor observations fall into dining spaces, living spaces, passageways, public spaces, and workspaces; outdoor observations fall into city, suburb, aquatic landscape, terrestrial landscape, and verdant landscape~\citep[Table~S4]{duan2025worldscore}. Indoor scenes are bounded and densely occluded, testing whether continuations respect enclosing structure and restore occluded content. Outdoor scenes are open and span large depth ranges, testing whether newly revealed regions remain consistent in scale and parallax with the near and distant elements already observed. Dynamic-world observations cover both environments. Reference videos share these ten categories but group public spaces as outdoor (Table~\ref{tab:worldatlas-dataset-statistics}).
\end{itemize}

\subsubsection{Curation of Next-State Prompts \texorpdfstring{$\mathcal{N}$}{N}}
Next-state prompts are generated autoregressively within each world sequence. For a sequence of ordered tasks $(i_1,\ldots,i_K)$, a multimodal large language model proposes a candidate prompt and entity list at each step $k$:
\[
    \begin{aligned}
    \mathcal{H}_{i_k}
        &= \bigl(P_{i_k},(\mathcal{N}_{i_j})_{j=1}^{k-1}\bigr), \\
    (\widetilde{\mathcal{N}}_{i_k},\widetilde{\mathcal{E}}_{i_k})
        &= F_{\mathrm{MLLM}}\bigl(\mathcal{J}_{i_k}, I_{i_k}, \mathcal{H}_{i_k}, \mathcal{L}_{i_k}\bigr),
        \qquad k=1,\ldots,K,
    \end{aligned}
    \label{eq:next-state-prompt-curation}
\]
where $I_{i_k}$ and $P_{i_k}$ form the current observation $\mathcal{C}_{i_k}$, and the history $\mathcal{H}_{i_k}$ augments $P_{i_k}$ with all previously accepted prompts, reducing to $P_{i_1}$ at $k=1$. The instruction $\mathcal{J}_{i_k}$ requests a concise, non-redundant description of the next scene or state transition, together with its salient entities: one to three newly revealed entities for spatial continuation~\citep[App.~B.3]{duan2025worldscore}, or the entities involved in the motion or event for dynamic tasks. Conditioning on $\mathcal{L}_{i_k}=(\mathcal{T}_{i_k},Y_{i_k},\mathcal{U}_{i_k})$ ensures that the candidate $\widetilde{\mathcal{N}}_{i_k}$ describes content reachable under the specified camera trajectory and, when $\mathcal{U}_{i_k}\neq\varnothing$, the intended consequence of the specified event. Reviewers verify that each candidate is compatible with the observation, earlier prompts, established scene structure and identities, visual style, and controls, and, for video-derived instances, with the evolution recorded in the reference clip. An accepted candidate becomes $\mathcal{N}_{i_k}$ and enters the history for the next step, and its verified entity list $\mathcal{E}_{i_k}$ is stored as an evaluator-side reference; rejected candidates are discarded.

\subsubsection{Curation of Layouts \texorpdfstring{$\mathcal{L}$}{L}}
Each layout pairs a camera trajectory $\mathcal{T}_i=(\boldsymbol{\Pi}_{i,1},\ldots,\boldsymbol{\Pi}_{i,H_i})$ with a natural-language description $Y_i$; together with the optional state-changing controls $\mathcal{U}_i$, it forms $\mathcal{L}_i=(\mathcal{T}_i,Y_i,\mathcal{U}_i)$. We curate eight camera movements~\citep[Fig.~5]{duan2025worldscore} that isolate the basic components of viewpoint change: push in and pull out alter viewing distance, pan left and pan right rotate the camera in place, move left and move right translate it laterally, and orbit left and orbit right combine rotation and translation around a scene point. These components place different demands on geometry: pure rotation reveals new content without parallax, whereas translation and orbiting require depth-consistent parallax and disocclusion. Pairing each trajectory with its description allows the same movement to be supplied to models with pose-based or text-based camera interfaces.

Each static-world task requiring a viewpoint change is assigned one of the eight layouts at random. For an intra-scene movement, which re-observes the current scene, we set $\mathcal{N}_i\leftarrow P_i$ and re-verify the entity list $\mathcal{E}_i$ against it; for an inter-scene movement, the curated $\mathcal{N}_i$ specifies the next scene to be revealed. For Image Dynamic tasks, $\mathcal{T}_i$ specifies the same camera pose at every step of the rollout, and $Y_i$ describes the fixed viewpoint. Any initiating event is specified separately in $\mathcal{U}_i$.

\subsection{Evaluation}
\label{subsec:arena_eval}
WorldAtlas Arena evaluates every system on its output video under the unified next-state protocol. Static evaluation targets cross-view consistency of geometry and appearance and adherence to the specified camera trajectory. Dynamic evaluation additionally assesses whether state transitions are temporally coherent, physically plausible, and consistent with the next-state prompt, and long-horizon rollouts of interactive models test whether action inputs are executed faithfully. Metrics are organized into four complementary dimensions, \textbf{physical plausibility}, \textbf{spatiotemporal consistency}, \textbf{controllability}, and \textbf{generative quality}, each reported where applicable, while an orthogonal \textbf{memory} axis tests whether previously observed content is preserved and recovered upon revisitation. We introduce the metrics for each dimension below. Citations identify the underlying metrics and pretrained estimators; the sampling, calibration, aggregation, and score transformations specified here are the WorldAtlas evaluation protocol.

\subsubsection{Physical Plausibility}
\label{sec:physics}
Physical plausibility cannot be verified without access to the underlying dynamics, so we approximate it with six video-based metrics covering the statistics, presence, and time scale of motion. FVMD compares the distribution of tracked-point kinematics against evaluator-side reference clips. Motion magnitude measures the strength of visible motion, so near-static outputs cannot score as plausible, and motion accuracy checks that this motion falls on the annotated objects. Three Physical FPS metrics compare the frame rate implied by the visible dynamics with the declared playback rate, in absolute and relative terms, and measure its variation within a video. Motion smoothness and TRAJAN, which assess temporal coherence, are reported under spatiotemporal consistency (Section~\ref{sec:consistency}), and long-sequence dynamic degree, defined below, under generative quality for long sequences. Throughout, $V=(I_0,\ldots,I_{T-1})$ denotes a generated video with $T$ frames.

\paragraph{Fr\'echet Video Motion Distance (FVMD).}
FVMD~\citep{liu2024fvmd} compares the motion distributions of generated and reference videos. We sample both sets at $8$ FPS (resized to $256\times256$) and extract up to $4$ $16$-frame clips per video. PIPs++~\citep{zheng2023pointodyssey} tracks $400$ points per clip; for point $j$ at frame $t$, velocity and acceleration are
\[
    \mathbf{v}_{t,j}=\mathbf{p}_{t,j}-\mathbf{p}_{t-1,j},
    \qquad
    \mathbf{a}_{t,j}=\mathbf{v}_{t,j}-\mathbf{v}_{t-1,j}.
\]
The initial velocity and acceleration are set to zero. Concatenated histograms of these features form a $1024$-dimensional clip descriptor. Let $(\boldsymbol{\mu}_g,\boldsymbol{\Sigma}_g)$ and $(\boldsymbol{\mu}_r,\boldsymbol{\Sigma}_r)$ be the empirical mean and covariance of the generated and reference descriptors, respectively. Their Fr\'echet distance is
\[
    \begin{aligned}
    D_{\mathrm{FVMD}}
    &=\left\|\boldsymbol{\mu}_g-\boldsymbol{\mu}_r\right\|_2^2 \\
    &\quad+\operatorname{tr}\!\left(
        \boldsymbol{\Sigma}_g+\boldsymbol{\Sigma}_r
        -2(\boldsymbol{\Sigma}_g\boldsymbol{\Sigma}_r)^{1/2}
    \right).
    \end{aligned}
\]
Lower values indicate closer motion distributions. We compute FVMD once per dynamic evaluation suite from independent, unpaired generated and reference clip sets. Each set contains at least $1025$ clips, the minimum sample count at which a $1024$-dimensional empirical covariance can be full rank.

\paragraph{Motion magnitude.}
Motion magnitude quantifies the strength of visible motion~\citep[App.~C.6]{duan2025worldscore}. SEA-RAFT~\citep{wang2024searaft} estimates the optical flow $\mathbf{F}_t(\mathbf{x})$ between consecutive frames at pixel $\mathbf{x}$. We compute the spatial median of its magnitude and average over frame pairs:
\[
    M_{\mathrm{mag}}
    =\frac{1}{T-1}\sum_{t=0}^{T-2}
    \operatorname*{median}_{\mathbf{x}}\,
    \left\|\mathbf{F}_t(\mathbf{x})\right\|_2.
\]
Flow vectors are expressed in source-video pixel units per consecutive native frame pair, without dividing by the frame interval. Higher values indicate stronger motion and help identify nearly static generations. Camera motion contributes when present, so this measure is interpreted jointly with control adherence and motion coherence.

\paragraph{Motion accuracy.}
Motion accuracy measures whether supervised object regions exhibit stronger motion than their surroundings~\citep[App.~C.5]{duan2025worldscore}. Source masks are aligned to the decoded first frame using the recorded conditioning resize/crop transform, then propagated by SAM~2~\citep{ravi2024sam2}. Let $M_t$ denote the dilated foreground mask and $m_t(\mathbf{x})=\|\mathbf{F}_t(\mathbf{x})\|_2$ the SEA-RAFT flow magnitude for consecutive decoded frames. For the set $\mathcal{V}$ of pairs with nonempty foreground and background, define
\[
    a_{\mathrm{mot}}
    =\frac{1}{|\mathcal{V}|}\sum_{t\in\mathcal{V}}
    \left[\max_{\mathbf{x}\in M_t}m_t(\mathbf{x})
        -\max_{\mathbf{x}\notin M_t}m_t(\mathbf{x})\right].
\]
The benchmark standardizes this contrast and linearly maps calibration anchors $z_-=-1.6147$ and $z_+=1.5180$ to $0.25$ and $0.75$:
\[
    z=\frac{a_{\mathrm{mot}}-\mu}{\sigma},
    \qquad
    S_{\mathrm{mot}}
    =\operatorname{clip}_{[0,1]}\!\left(
        0.25+\frac{0.5(z-z_-)}{z_+-z_-}\right),
    \quad \mu=-0.1965,\quad\sigma=2.3687.
\]
Higher scores indicate greater foreground motion salience. The statistic does not test a prescribed direction or speed, and its maxima are sensitive to flow outliers and native resolution/FPS. Empty-region pairs are excluded and counted in coverage; a video with no valid pairs is unavailable.

\paragraph{Long-sequence dynamic degree.}
Adapting the optical-flow dynamic-degree criterion in VBench~\citep{huang2024vbench}, this metric measures how consistently motion persists throughout a long rollout. We divide the video into $L$ clips and estimate RAFT flow~\citep{teed2020raft} between frames sampled at approximately $8$ Hz. Following the top-$5\%$ flow statistic in WBench~\citep[App.~C.2.4]{ying2026wbench}, let $\mathcal{P}_{\ell,t}$ contain the $5\%$ of pixels with the largest flow magnitudes for transition $t$ in clip $\ell$. The statistic and decision thresholds are
\[
    \begin{aligned}
        m_{\ell,t}
        &=\frac{1}{|\mathcal{P}_{\ell,t}|}
        \sum_{\mathbf{x}\in\mathcal{P}_{\ell,t}}
        \left\|\mathbf{F}_{\ell,t}(\mathbf{x})\right\|_2,\\
        \tau_{\ell}
        &=6\,\frac{\min(H_{\ell},W_{\ell})}{256},
        \qquad
        n_{\ell}=\max\!\left(1,\operatorname{round}\!\left(\frac{4N_{\ell}}{16}\right)\right),
    \end{aligned}
\]
where $H_{\ell}\times W_{\ell}$ is the evaluated frame resolution and $N_{\ell}$ is the number of sampled frames. A clip is dynamic if at least $n_{\ell}$ transitions exceed $\tau_{\ell}$. The rollout score is
\[
    S_{\mathrm{dyn}}
    =\frac{1}{L}\sum_{\ell=1}^{L}
    \mathbf{1}\!\left[
        \sum_{t=0}^{N_{\ell}-2}\mathbf{1}[m_{\ell,t}>\tau_{\ell}]
        \geq n_{\ell}
    \right].
\]
Higher scores indicate that more clips retain camera or scene motion, exposing rollouts that become inactive over time.

\paragraph{Physical FPS error.}
Physical FPS error measures whether visible dynamics agree with the declared playback clock. Visual Chronometer~\citep{gao2026chronometer} infers a physical frame rate $\widehat{f}_k$ from each of $K_f$ overlapping windows, using $30$ frames per window and a stride of $4$ frames. We compare the mean estimate with the nominal playback rate $f_{\mathrm{meta}}$:
\[
    \overline{f}_{\mathrm{phy}}
    =\frac{1}{K_f}\sum_{k=1}^{K_f}\widehat{f}_k,
    \qquad
    E_{\mathrm{abs}}
    =\left|\overline{f}_{\mathrm{phy}}-f_{\mathrm{meta}}\right|.
\]
Here $f_{\mathrm{meta}}$ is read from the video metadata, with a manifest fallback. Lower errors indicate better agreement between the apparent physical time scale and playback timing. The measure concerns generated dynamics, independently of inference throughput.

\paragraph{Relative Physical FPS error.}
To express timing mismatch relative to the declared frame rate, we normalize the absolute error:
\[
    E_{\mathrm{rel}}
    =\frac{E_{\mathrm{abs}}}{f_{\mathrm{meta}}}
    =\left|\frac{\overline{f}_{\mathrm{phy}}}{f_{\mathrm{meta}}}-1\right|.
\]
This dimensionless quantity supports comparison across playback rates; lower is better. The reported raw value is a ratio, with $100E_{\mathrm{rel}}$ giving the percentage error.

\paragraph{Intra-video Physical FPS variation.}
Global calibration can conceal local timing drift when faster and slower segments offset one another. We therefore measure variation among window-level Physical FPS estimates:
\[
    C_{\mathrm{intra}}
    =\frac{\sigma_{\mathrm{phy}}}{\overline{f}_{\mathrm{phy}}},
    \qquad
    \sigma_{\mathrm{phy}}
    =\operatorname{std}(\widehat{f}_1,\ldots,\widehat{f}_{K_f}).
\]
Lower values indicate a more stable physical clock within the video. Together, the three calibration metrics distinguish persistent time-scale mismatch from temporal instability.

\subsubsection{Spatiotemporal Consistency}
\label{sec:consistency}
Spatiotemporal consistency evaluates whether generated observations support coherent geometry and stable correspondences across viewpoints and time. Seven metrics probe multi-view geometry: MEt3R feature alignment, cross-view depth and color agreement, sparse epipolar geometry (error, inlier rate, and match coverage), and dense reprojection. Three probe temporal correspondence: optical-flow consistency, motion smoothness, and TRAJAN. The static suite scores the geometric metrics together with optical-flow and background consistency; the dynamic suite, whose fixed camera provides no parallax, scores the temporal metrics. Correspondence support is reported alongside residual error, since a small error over few matches can overstate coherence. All metrics use only the generated video $V=(I_0,\ldots,I_{T-1})$, and error metrics with bound $b$ are mapped by $\mathcal{R}_b(e)=\operatorname{clip}_{[0,1]}(1-e/b)$ so that higher is better.

\paragraph{MEt3R consistency.}
MEt3R~\citep{asim2025met3r} measures agreement between geometrically aligned features. For each consecutive generated pair $(I_a,I_b)$, DUSt3R~\citep{wang2024dust3r} recovers point maps, and FeatUp~\citep{fu2024featup} upsamples DINO features~\citep{caron2021dino}. Both feature point clouds are rendered into view $a$, yielding $\widehat{\mathbf{F}}_{a\mid a}$ and $\widehat{\mathbf{F}}_{b\mid a}$. Over their nonempty overlap $\Omega_{ab}$, directional similarity is
\[
    s(a,b)
    =\frac{1}{|\Omega_{ab}|}\sum_{\mathbf{x}\in\Omega_{ab}}
    \frac{\left\langle
        \widehat{\mathbf{F}}_{a\mid a}(\mathbf{x}),
        \widehat{\mathbf{F}}_{b\mid a}(\mathbf{x})
    \right\rangle}
    {\left\|\widehat{\mathbf{F}}_{a\mid a}(\mathbf{x})\right\|_2
     \left\|\widehat{\mathbf{F}}_{b\mid a}(\mathbf{x})\right\|_2}.
\]
We compute both directions and average dissimilarity over all consecutive pairs at the native frame rate:
\[
    E_{\mathrm{MEt3R}}
    =\frac{1}{T-1}\sum_{t=0}^{T-2}
    \left[1-\frac{s(t,t+1)+s(t+1,t)}{2}\right],
    \qquad
    S_{\mathrm{MEt3R}}=\mathcal{R}_{2}(E_{\mathrm{MEt3R}}).
\]
The raw distance lies in $[0,2]$, with lower values indicating stronger feature agreement after geometric alignment. Empty-overlap pairs retain the official implementation's finite output and overlap diagnostics; a zero distance in this case does not establish consistency. Invalid or non-finite outputs fail the measurement.

\paragraph{Geometric consistency.}
Geometric consistency measures agreement between depth estimates across views. Depth Anything~3 (DA3)~\citep{lin2025depthanything3} estimates depths and camera poses from frames sampled at approximately $3\,\mathrm{FPS}$ (stride $\max(1, \operatorname{round}(f/3))$) and constructs a colored point cloud. We adapt WBench's depth-based reprojection~\citep[App.~C.5.6]{ying2026wbench} to assess agreement in depth. For each target frame $t$, let $e_t^{\mathrm{depth}}$ denote the median relative mismatch between depths reprojected from other frames and the target depth map over valid comparisons. The score is
\[
    S_{\mathrm{geo}}
    =\left(1+\frac{1}{|\mathcal{T}_{\mathrm{geo}}|}
    \sum_{t\in\mathcal{T}_{\mathrm{geo}}}e_t^{\mathrm{depth}}\right)^{-1},
\]
where $\mathcal{T}_{\mathrm{geo}}$ contains frames with valid depth errors. Higher scores indicate that independently observed surfaces agree under the recovered camera geometry. This evaluates reconstruction self-consistency, without requiring metric depth ground truth.

\paragraph{Photometric consistency.}
Photometric consistency evaluates whether the same DA3 reconstruction also explains image appearance. For each target frame $t$, colors from the other frames are projected into view $t$ using the DA3 depths and poses, with z-buffering resolving visibility, and compared with the generated frame over the validly reprojected pixels~\citep[App.~C.5.6]{ying2026wbench}. With RGB intensities scaled to $[0, 1]$ ($L = 1$), let $\varepsilon_t$ be the mean squared RGB error over these pixels. The per-frame PSNR and its video-level mean are
\[
    \operatorname{PSNR}_t = 10\log_{10}\!\left(\frac{L^2}{\varepsilon_t}\right),
    \qquad
    P_{\mathrm{recon}} = \frac{1}{|\mathcal{T}_{\mathrm{photo}}|}
        \sum_{t\in\mathcal{T}_{\mathrm{photo}}} \operatorname{PSNR}_t,
\]
where $\mathcal{T}_{\mathrm{photo}}$ contains frames with at least $100$ validly reprojected pixels. The score is
\[
    S_{\mathrm{photo}} = 1 - 10^{-P_{\mathrm{recon}}/20},
\]
which for a single frame equals $1-\sqrt{\varepsilon_t}/L$, i.e., one minus the normalized RMSE. A video is marked unavailable if DA3 reconstruction fails or $\mathcal{T}_{\mathrm{photo}}$ is empty. Higher scores indicate closer color agreement after reprojection. Geometric and photometric consistency are reported independently: agreement in depth does not guarantee stable textures or colors, while changes in illumination can affect photometric agreement even when geometry is coherent.

\paragraph{Epipolar error.}
Epipolar error tests whether sparse correspondences admit a common two-view geometry. For up to $8$ adjacent pairs drawn from $N=12$ frames uniformly spaced across the full video (resized to a maximum width of $640$ pixels), we match SIFT features using Lowe's ratio test~\citep{lowe2004sift} and estimate a fundamental matrix with RANSAC~\citep{fischler1981ransac}. For pair $p$, let $\mathbf{F}_p$ be the estimated matrix and $(\mathbf{x}_{p,k},\mathbf{x}'_{p,k})$ a match in homogeneous pixel coordinates. The unsquared Sampson residual~\citep{hartley2004mvg} is
\[
    d_{p,k}
    =\frac{\left|{\mathbf{x}'_{p,k}}^{\mathsf T}
        \mathbf{F}_p\mathbf{x}_{p,k}\right|}
    {\sqrt{
        (\mathbf{F}_p\mathbf{x}_{p,k})_1^2+
        (\mathbf{F}_p\mathbf{x}_{p,k})_2^2+
        (\mathbf{F}_p^{\mathsf T}\mathbf{x}'_{p,k})_1^2+
        (\mathbf{F}_p^{\mathsf T}\mathbf{x}'_{p,k})_2^2}}.
\]
Writing $\mathcal{I}_p$ for RANSAC inliers and $\mathcal{P}$ for valid frame pairs, we aggregate robustly within and across pairs:
\[
    E_{\mathrm{epi}}
    =\operatorname*{median}_{p\in\mathcal{P}}
      \operatorname*{median}_{k\in\mathcal{I}_p}d_{p,k},
    \qquad
    S_{\mathrm{epi}}=\mathcal{R}_{5}(E_{\mathrm{epi}}).
\]
Lower raw error indicates closer agreement with the fitted epipolar constraint among accepted correspondences.

\paragraph{Epipolar inlier rate.}
The inlier rate measures how broadly the estimated geometry explains the candidate matches. Let $\mathcal{M}_p$ contain matches passing the ratio test for pair $p$. We average the fraction retained by RANSAC:
\[
    S_{\mathrm{inlier}}
    =\frac{1}{|\mathcal{P}|}\sum_{p\in\mathcal{P}}
    \frac{|\mathcal{I}_p|}{|\mathcal{M}_p|}.
\]
The score lies in $[0,1]$, with higher values indicating a larger proportion of geometrically compatible matches. It complements epipolar error by quantifying how many candidate correspondences support the fitted geometry.

\paragraph{Feature match coverage.}
Feature match coverage measures the number of geometrically consistent matches relative to the available keypoints. For keypoint counts $K_p^{a}$ and $K_p^{b}$ in the two frames, we compute
\[
    S_{\mathrm{coverage}}
    =\frac{1}{|\mathcal{P}|}\sum_{p\in\mathcal{P}}
    \min\!\left(
        \frac{|\mathcal{I}_p|}{\min(K_p^{a},K_p^{b})},\,1
    \right).
\]
Higher scores indicate that more detected features participate in valid cross-frame correspondences. Coverage complements the inlier rate, which can be high when only a few matches survive initial filtering. Here, coverage refers to the fraction of keypoints matched, rather than their spatial extent. All three epipolar metrics share the same estimation pass and are unavailable if no pair yields sufficient inliers.

\paragraph{Reprojection error.}
Reprojection error measures how well a dense reconstruction explains observed pixel correspondences~\citep[App.~C.2]{duan2025worldscore}. DROID-SLAM~\citep{teed2021droid} tracks frames at stride $4$ (adapted on longer clips to retain an approximately $30$-frame budget, resized to an area of roughly $512^2$ pixels) and jointly refines camera poses and per-pixel depths through dense bundle adjustment constrained by optical flow. Let $\mathbf{X}_j$ be a reconstructed scene point, $\pi_i$ the projection into frame $i$ using its recovered camera, and $\mathbf{u}_{ij}$ the corresponding observed pixel location. Over valid co-visible observations $\mathcal{O}$, we compute
\[
    E_{\mathrm{reproj}}
    =\frac{1}{|\mathcal{O}|}\sum_{(i,j)\in\mathcal{O}}
    \left\|\mathbf{u}_{ij}-\pi_i(\mathbf{X}_j)\right\|_2,
    \qquad
    S_{\mathrm{reproj}}=\mathcal{R}_{1.0719}(E_{\mathrm{reproj}}).
\]
Lower error indicates that reconstructed points project closer to their observed locations. This pixel-space residual complements the depth-space comparison in geometric consistency. Failed reconstructions or empty valid-observation sets produce unavailable scores.

\paragraph{Motion smoothness.}
We use VFIMamba~\citep{zhang2024vfimamba} to reconstruct alternating frames from their neighbors and measure local temporal continuity~\citep[App.~C.7]{duan2025worldscore}:
\[
    \widehat{I}_{2k+1}=\Phi(I_{2k},I_{2k+2}),
    \qquad k=0,\ldots,K-1,
    \qquad K=\left\lfloor\frac{T-1}{2}\right\rfloor.
\]
For $d\in\{\mathrm{MSE},\mathrm{SSIM},\mathrm{LPIPS}\}$, let $q_d=K^{-1}\sum_{k=0}^{K-1}d(\widehat{I}_{2k+1},I_{2k+1})$, where SSIM measures structural similarity~\citep{wang2004ssim} and LPIPS measures perceptual discrepancy~\citep{zhang2018lpips}. The final score is
\[
    S_{\mathrm{smooth}}
    =\frac{1}{3}\left[
        \mathcal{N}_{\mathrm{MSE}}(q_{\mathrm{MSE}})
        +\mathcal{N}_{\mathrm{SSIM}}(q_{\mathrm{SSIM}})
        +\mathcal{N}_{\mathrm{LPIPS}}(q_{\mathrm{LPIPS}})
    \right],
\]
where each $\mathcal{N}_d$ applies the fixed linear anchors in Table~\ref{tab:evaluation-bounds} (decreasing for MSE and LPIPS, increasing for SSIM). Higher scores indicate greater consistency with the interpolation prior. Joint interpretation with motion magnitude distinguishes smooth motion from static outputs.

\paragraph{Trajectory reconstruction (TRAJAN).}
TRAJAN~\citep{allen2025trajan} assesses motion coherence under a trajectory prior learned from real videos. We decode up to $150$ native frames at $256\times 256$ resolution (zero-padded to length $150$ when shorter). BootsTAPIR~\citep{doersch2024bootstap} extracts $4096$ point tracks, split equally into support and held-out query sets. A trajectory autoencoder encodes the support tracks and reconstructs each query track from a visible point. We compare reconstructed positions and visibility with the held-out tracker outputs using TAP-Vid Average Jaccard~\citep{doersch2022tapvid}:
\[
    S_{\mathrm{TRAJAN}}
    =\frac{1}{|\Delta|}\sum_{\delta\in\Delta}
    \frac{\mathrm{TP}_{\delta}}
         {\mathrm{TP}_{\delta}+\mathrm{FP}_{\delta}+\mathrm{FN}_{\delta}},
    \qquad \Delta=\{1,2,4,8,16\}.
\]
Thresholds are in pixels at $256\times256$ resolution. A true positive is visible in both tracks and localized within $\delta$ pixels; false positives and false negatives account for visibility and localization errors. Counts exclude the first frame and padding. Higher scores indicate more reconstructable motion, providing a measure of trajectory coherence under the learned prior.

\paragraph{Optical-flow average endpoint error (AEPE).}
Optical-flow AEPE measures short-term correspondence consistency through forward--backward tracking~\citep[App.~C.3]{duan2025worldscore}. SEA-RAFT~\citep{wang2024searaft} estimates forward flow $\mathbf{f}_t$ and backward flow $\mathbf{b}_t$ between consecutive frames. For each of $N$ points $\mathbf{p}_{t,k}$ sampled in a central crop, the forward location and returned location are
\[
    \mathbf{q}_{t,k}
    =\mathbf{p}_{t,k}+\mathbf{f}_t(\mathbf{p}_{t,k}),
    \qquad
    \mathbf{p}'_{t,k}
    =\mathbf{q}_{t,k}+\mathbf{b}_t(\mathbf{q}_{t,k}).
\]
We average the return displacement over sampled points and all consecutive pairs:
\[
    E_{\mathrm{AEPE}}
    =\frac{1}{(T-1)N}\sum_{t=0}^{T-2}\sum_{k=1}^{N}
    \left\|\mathbf{p}'_{t,k}-\mathbf{p}_{t,k}\right\|_2,
    \qquad
    S_{\mathrm{AEPE}}=\mathcal{R}_{1.192}(E_{\mathrm{AEPE}}).
\]
Lower error indicates more reversible local correspondences and provides a proxy for temporal appearance stability. The residual compares the starting and returned locations; it does not require ground-truth flow.

\paragraph{Background consistency.}
Background consistency measures continuity of global scene appearance using normalized CLIP ViT-B/32 image embeddings~\citep{radford2021clip} $\mathbf{f}_0,\ldots,\mathbf{f}_{N-1}$ across $N=12$ frames uniformly sampled over the entire video. We average adjacent-frame cosine similarities~\citep[App.~C.5.2]{ying2026wbench} and clip the result:
\[
    S_{\mathrm{background}}
    =\operatorname{clip}_{[0,1]}\!\left(
        \frac{1}{N-1}\sum_{i=0}^{N-2}
        \mathbf{f}_i^{\mathsf T}\mathbf{f}_{i+1}\right).
\]
Higher values indicate more stable scene-level representations across consecutive frames. The embeddings describe entire frames, so this is a proxy for background stability that can also respond to foreground changes and camera movement.

\subsubsection{Controllability}
\label{sec:control}
Controllability evaluates whether generated videos follow the controls specified by $\mathcal{N}_i$ and $\mathcal{L}_i$. Eight metrics cover three forms of control: instruction following, camera and object control, and action execution. Prompt alignment measures semantic agreement between the generated content and the textual instruction. Camera control measures whether the camera motion recovered from the video follows the requested trajectory, and motion accuracy (Section~\ref{sec:physics}) measures whether annotated object regions move more saliently than their surroundings, without testing a prescribed direction or speed. For interactive models, keystroke metrics compare the actions decoded from recovered camera poses with the commanded action sequence: strict and partial action accuracy assess exact and graded agreement of the executed action sets; normalized translation and rotation errors, nATE$_t$ and nATE$_r$~\citep[App.~C.4.1]{ying2026wbench}, measure deviations in trajectory shape and activity and are published as higher-is-better adherence scores $s_t$ and $s_r$; and a combined trajectory score serves as an aggregate diagnostic outside the four published control metrics. Exact and trajectory-level measures are reported together because a rollout can follow the overall shape of a commanded path while executing individual actions incorrectly.

\paragraph{Prompt alignment.}
Prompt alignment adapts CLIPScore~\citep{hessel2021clipscore} to measure agreement between the target instruction $q$ and generated content at protocol-selected anchor frames $\{I_i\}_{i=1}^{M}$. CLIP ViT-B/16~\citep{radford2021clip} provides unit-normalized image and text embeddings $\mathbf{z}_I(I_i)$ and $\mathbf{z}_T(q)$. We divide each native frame score $100\max(\mathbf{z}_I(I_i)^\mathsf{T}\mathbf{z}_T(q),0)$ by $100$ and average:
\[
    S_{\mathrm{prompt}}
    =\frac{1}{M}\sum_{i=1}^{M}
    \operatorname{clip}_{[0,1]}\!\left(
        \mathbf{z}_I(I_i)^\mathsf{T}\mathbf{z}_T(q)\right).
\]
The target must be explicitly supervised and independent of self-referential conditioning. Higher scores indicate stronger semantic agreement at the sampled observations. Because the comparison uses individual frames, it provides limited evidence about action timing or trajectory execution.

\paragraph{Camera control.}
Camera control evaluates recovered camera motion under a declared scoring policy. All Image Static results in Tables~\ref{tab:leaderboard-image-static} and~\ref{tab:leaderboard-image-static-controllability} use the default \emph{direction-confidence} policy rather than aligning monocular poses to a single fixed reference trajectory, because fixed-trajectory alignment is sensitive to run-to-run pose variance, extraction conventions, scale-sign ambiguity (which can under-penalize mirrored paths), and mismatched step amplitudes across paradigms. Instead, the direction-confidence policy pairs a scale-invariant, sign-preserving directional agreement term with a smoothstep confidence gate on raw MegaSaM pose magnitude above the noise floor, yielding stable comparisons across text-, action-, camera-, and 3D-conditioned models.

\emph{Pose recovery and segment partitioning.}
MegaSaM~\citep{li2025megasam} recovers $N$ camera-to-world poses $\widehat{\mathbf{T}}_t = (\widehat{\mathbf{R}}_t, \widehat{\mathbf{p}}_t) \in SE(3)$ (converted from MegaSaM's world-to-camera outputs via $\mathrm{SE3}^{-1}$). Each video is paired with an ordered intent sequence $(I_1, \ldots, I_K)$ taken from the model's recorded native discrete actions when available (e.g., WASD/IJKL chords) or otherwise from the WorldAtlas camera-path tokens. The pose track is partitioned into $K$ contiguous segments $\widehat{\mathbf{T}}_{s_k},\ldots,\widehat{\mathbf{T}}_{e_k}$ of length $w_k = e_k - s_k$ sharing boundary frames: boundaries follow explicit per-action frame counts when recorded, and otherwise split the $N-1$ frame transitions evenly (assigning remainders to earlier segments). Each intent $I_k$ specifies a local translation direction $\mathbf{u}_k \in \mathbb{R}^3$ ($+x$ right, $+z$ forward) and/or a local rotation axis $\mathbf{a}_k^{\mathrm{loc}} = \operatorname{unit}((\omega_{\mathrm{pitch}}, \omega_{\mathrm{yaw}}, 0)^{\mathsf T})$ (pitch around $x$, yaw around $y$), or is empty for \texttt{fixed}/\texttt{idle}.

\emph{Direction alignment and smoothstep confidence.}
Let $\operatorname{conf}(v; v_0, v_1) = u^2(3 - 2u)$ with $u = \operatorname{clip}_{[0,1]}((v - v_0)/(v_1 - v_0))$ be the cubic smoothstep confidence between noise floor $v_0$ and confident threshold $v_1$, with $(v_{t,0}, v_{t,1}) = (0.03, 0.15)$ pose units for translation and $(v_{r,0}, v_{r,1}) = (1.5^{\circ}, 8.0^{\circ})$ for rotation. For two vectors $\mathbf{v}, \mathbf{u}$ (with unit-normalized $\hat{\mathbf{v}}, \hat{\mathbf{u}}$), define the cosine alignment score
\[
    D(\mathbf{v}, \mathbf{u}) =
    \begin{cases}
        \operatorname{clip}_{[0,1]}\!\left(\dfrac{\hat{\mathbf{v}}^{\mathsf T} \hat{\mathbf{u}} + 1}{2}\right),
        & \|\mathbf{v}\|_2 \ge 10^{-9}\ \text{and}\ \|\mathbf{u}\|_2 \ge 10^{-9}, \\[6pt]
        0.5, & \text{otherwise.}
    \end{cases}
\]
Each segment $k$ with endpoints $(\widehat{\mathbf{R}}_{s_k}, \widehat{\mathbf{p}}_{s_k})$ and $(\widehat{\mathbf{R}}_{e_k}, \widehat{\mathbf{p}}_{e_k})$ is scored by motion type using endpoint displacement $\Delta\widehat{\mathbf{p}}_k = \widehat{\mathbf{p}}_{e_k} - \widehat{\mathbf{p}}_{s_k}$, magnitude $\delta_k = \|\Delta\widehat{\mathbf{p}}_k\|_2$, relative rotation $\Delta\widehat{\mathbf{R}}_k = \widehat{\mathbf{R}}_{s_k}^{\mathsf T} \widehat{\mathbf{R}}_{e_k}$, and geodesic angle $\theta_k = \frac{180}{\pi}\arccos\!\bigl(\operatorname{clip}_{[-1,1]}((\operatorname{tr}(\Delta\widehat{\mathbf{R}}_k)-1)/2)\bigr)$:
\begin{enumerate}[leftmargin=*, itemsep=2pt, topsep=2pt]
    \item \emph{Directional translation or rotation.}
    If translation is commanded, the intended world direction is $\mathbf{d}_k^{\mathrm{w}} = \mathbf{R}_k^{\mathrm{ref}} \hat{\mathbf{u}}_k$, where $\mathbf{R}_k^{\mathrm{ref}}$ propagates from $\widehat{\mathbf{R}}_0$ across pure-translation segments and updates to the end orientation of the adaptive reference segment after rotations:
    \[
        s_{t,k} = c_{t,k}\, D(\Delta\widehat{\mathbf{p}}_k, \mathbf{d}_k^{\mathrm{w}}) + (1 - c_{t,k})\cdot 0.5,
        \qquad
        c_{t,k} = \operatorname{conf}(\delta_k;\, 0.03, 0.15).
    \]
    If rotation is commanded, the recovered Rodrigues axis (defined when $\theta_k \ge 10^{-6}\,\mathrm{deg}$ and $|\sin\theta_k| \ge 10^{-9}$; otherwise unmeasurable, giving $D=0.5$) and rotation score are
    \[
        \begin{aligned}
        \hat{\mathbf{a}}_k &= \operatorname{unit}\!\left(\frac{1}{2\sin\theta_k}\bigl(\Delta R_{21}-\Delta R_{12},\, \Delta R_{02}-\Delta R_{20},\, \Delta R_{10}-\Delta R_{01}\bigr)^{\mathsf T}\right), \\
        s_{r,k} &= c_{r,k}\, D(\hat{\mathbf{a}}_k, \mathbf{a}_k^{\mathrm{loc}}) + (1 - c_{r,k})\cdot 0.5,
        \qquad
        c_{r,k} = \operatorname{conf}(\theta_k;\, 1.5^{\circ}, 8.0^{\circ}).
        \end{aligned}
    \]
    The segment score $s_k$ averages whichever of $\{s_{t,k}, s_{r,k}\}$ are commanded.

    \item \emph{Stationary / \texttt{fixed} segment.}
    When neither translation nor rotation is commanded, any drift above the noise floor is penalized:
    \[
        s_k = 1 - \max\!\bigl(\operatorname{conf}(\delta_k;\, 0.03, 0.15),\; \operatorname{conf}(\theta_k;\, 1.5^{\circ}, 8.0^{\circ})\bigr).
    \]

    \item \emph{Orbital motion (\texttt{orbit\_left}, \texttt{orbit\_right}).}
    Because an orbit is a coupled position--orientation path rather than a single direction, an adaptive circular look-at reference $\mathbf{T}_k^{\mathrm{ref}}$ is aligned to $\widehat{\mathbf{T}}_{s_k}$ using the observed total rotation $\Theta_k$ (angle $\max(\Theta_k, 30^{\circ})$ if $\Theta_k \ge 3^{\circ}$ else $30^{\circ}$), chord-estimated radius $\max(\delta_k / (2\sin(\Theta_k/2)), 1.0)$ if $\Theta_k \ge 5^{\circ}$ else $1.0$, and mean displacement scale (matched when $>0.1$, else $1.0$). With per-segment mean translation and rotation ATE $(E_{t,k}, E_{r,k})$, cumulative path length $L_k$, and cumulative rotation $\Theta_k$,
    \[
        \begin{aligned}
        r_{t,k} &= \operatorname{clip}_{[0,1]}\!\left(\frac{E_{t,k}}{\max(L_k, 0.15)}\right),
        \qquad
        r_{r,k} = \operatorname{clip}_{[0,1]}\!\left(\frac{E_{r,k}}{\max(\Theta_k, 8.0^{\circ})}\right), \\
        s_k &= \frac{1}{2}\Bigl[c_{t,k}^{\mathrm{orb}}(1 - r_{t,k}) + (1 - c_{t,k}^{\mathrm{orb}})\cdot 0.5 \\
            &\qquad\ + c_{r,k}^{\mathrm{orb}}(1 - r_{r,k}) + (1 - c_{r,k}^{\mathrm{orb}})\cdot 0.5\Bigr],
        \end{aligned}
    \]
    where $c_{t,k}^{\mathrm{orb}} = \operatorname{conf}(L_k;\, 0.03, 0.15)$ and $c_{r,k}^{\mathrm{orb}} = \operatorname{conf}(\Theta_k;\, 1.5^{\circ}, 8.0^{\circ})$.
\end{enumerate}

\emph{Video aggregation and mapping to $[0, 100]$.}
The per-video score is the segment-length-weighted mean
\[
    S_{\mathrm{cam}}^{\mathrm{dir}}(V) = \frac{\sum_{k=1}^{K} w_k s_k}{\sum_{k=1}^{K} w_k} \in [0, 1].
\]
For a suite with measurable sample set $\mathcal{M}$, Table~\ref{tab:leaderboard-image-static-controllability} publishes $100 \cdot |\mathcal{M}|^{-1} \sum_{V \in \mathcal{M}} \operatorname{clip}_{[0,1]}(S_{\mathrm{cam}}^{\mathrm{dir}}(V))$ directly, without applying any nonlinear error-reference remapping. Under this formulation, a nearly static output on a moving command receives confidence $c \approx 0$ and blends toward the neutral baseline of $50.0$, whereas scores above $90$ require both deliberate above-threshold motion ($c \to 1$) and tight directional alignment ($D \to 1$). Camera control is computed only for samples carrying the required supervision and is omitted from Image Dynamic, where the camera is fixed.

\paragraph{Keystroke strict action accuracy.}
Strict accuracy measures exact execution of commanded atomic action sets~\citep[Eq.~(1)]{xu2026worldroambench}. Let $\mathcal{I}$ contain observed consecutive native-frame intervals, $G_i$ the commanded action set, $P_i$ the action set decoded from recovered poses, and $w_i=1/f$ the interval duration at video frame rate $f$. Then
\[
    S_{\mathrm{strict}}
    =\frac{\sum_{i\in\mathcal{I}}w_i\,
        \mathbf{1}[P_i=G_i]}{\sum_{i\in\mathcal{I}}w_i}.
\]
The decoder uses fixed thresholds shared across models: $0.06$ pose translation units/s and $6^{\circ}$/s for translation and rotation, respectively. These thresholds are not tuned to test labels, and ViPE~\citep{huang2025vipe} translation units are not interpreted as meters. For $F$ decoded frames, at most $F-1$ intervals are observable. Missing pose intervals are excluded and reported through coverage; unknown FPS or malformed frame mappings yields no score. A native action timeline takes precedence; uniform timing is an explicit assumption when only ordered tokens are available. The score measures label agreement, including correct idle intervals, without establishing calibrated motion amplitude.

\paragraph{Keystroke partial action accuracy.}
For partial matches between simultaneous actions~\citep[Eq.~(2)]{xu2026worldroambench}, we use duration-weighted set F1 under the same decoding and coverage rules:
\[
    \begin{aligned}
        F_1(P_i,G_i)
        &=\begin{cases}
            1,&P_i=G_i=\varnothing,\\
            \displaystyle\frac{2|P_i\cap G_i|}{|P_i|+|G_i|},&\text{otherwise},
        \end{cases}\\[2pt]
        S_{\mathrm{partial}}
        &=\frac{\sum_{i\in\mathcal{I}}w_iF_1(P_i,G_i)}
            {\sum_{i\in\mathcal{I}}w_i}.
    \end{aligned}
\]
This score penalizes both omitted and spurious actions. For example, predicting five actions that include the single requested action yields $F_1=1/3$, whereas strict accuracy is zero. Higher scores indicate closer agreement between the requested and recovered action combinations.

\paragraph{Keystroke normalized translation error (nATEt).}
nATEt combines trajectory-shape error with a penalty for incorrect translation activity. Evaluation splits constant-action segments at observation gaps and compares interval endpoints at their native times. Let $e^{\mathrm{start}}_{t,i}$ and $e^{\mathrm{end}}_{t,i}$ be Euclidean position errors against the action-derived target at the two endpoints of interval $i$. The duration-normalized trapezoidal error and its shape component are
\[
    \mathrm{ATE}_t
    =\frac{\sum_{i\in\mathcal{I}}w_i
        (e^{\mathrm{start}}_{t,i}+e^{\mathrm{end}}_{t,i})/2}
        {\sum_{i\in\mathcal{I}}w_i},
    \qquad
    q_t=\operatorname{clip}_{[0,1]}\!\left(
        \frac{\mathrm{ATE}_t}{\max(\ell_{\mathrm{obs}},0.5)}\right),
\]
where $\ell_{\mathrm{obs}}$ is observed path length in pose units. For $d\in\{t,r\}$, let $c_{d,i},o_{d,i}\in\{0,1\}$ indicate commanded and observed activity. Define
\[
    a_d=
    \frac{\sum_{i\in\mathcal{I}}\mathbf{1}[c_{d,i}\ne o_{d,i}]}
        {\sum_{i\in\mathcal{I}}\mathbf{1}[c_{d,i}\lor o_{d,i}]},
    \qquad E_{\mathrm{nATEt}}=\max(q_t,a_t).
\]
Observed translation is active above $0.06$ pose units/s. The activity penalty captures both commanded-but-stalled and uncommanded motion. Lower error is better; the published adherence score is $s_t=100(1-E_{\mathrm{nATEt}})$. If translation is neither commanded nor observed, nATEt is unavailable. Target segment amplitudes are derived from the prediction, so this measures temporal shape and activity rather than independently calibrated displacement or speed.

\paragraph{Keystroke normalized rotation error (nATEr).}
nATEr applies the same construction to orientation. Let $e^{\mathrm{start}}_{r,i}$ and $e^{\mathrm{end}}_{r,i}$ be endpoint angular errors in degrees against the action-derived target, and $\theta_{\mathrm{obs}}$ the observed accumulated rotation. Define
\[
    \mathrm{ATE}_r
    =\frac{\sum_{i\in\mathcal{I}}w_i
        (e^{\mathrm{start}}_{r,i}+e^{\mathrm{end}}_{r,i})/2}
        {\sum_{i\in\mathcal{I}}w_i},
    \qquad
    q_r=\operatorname{clip}_{[0,1]}\!\left(
        \frac{\mathrm{ATE}_r}{\max(\theta_{\mathrm{obs}},10^{\circ})}\right).
\]
We compute $a_r$ using the activity-penalty formulation in Section~\ref{sec:control}, with observed activity defined by angular speed exceeding $6^{\circ}$/s. The final error is
\[
    E_{\mathrm{nATEr}}=\max(q_r,a_r).
\]
Lower values indicate closer rotational shape and activity; the published adherence score is $s_r=100(1-E_{\mathrm{nATEr}})$. A rotation axis that is neither commanded nor observed yields an unavailable component. The target angular amplitude is prediction-derived, so a low error does not establish execution of an independently specified angle. Both nATE components retain native timing without arc-length resampling or whole-track time stretching.

\paragraph{Keystroke trajectory score (diagnostic).}
As a diagnostic outside the four published long-sequence control metrics, the trajectory score combines the translation and rotation errors while retaining only components that are commanded or observed to be active. Let $\mathcal{D}=\{d\in\{t,r\}:\exists i\in\mathcal{I},\ c_{d,i}\lor o_{d,i}\}$. Then
\[
    S_{\mathrm{traj}}
    =\begin{cases}
        \displaystyle 1-\frac{1}{|\mathcal{D}|}
            \sum_{d\in\mathcal{D}}E_{\mathrm{nATE}d},
            &|\mathcal{D}|>0,\\[4pt]
        1,&|\mathcal{D}|=0.
    \end{cases}
\]
Excluding inactive components prevents a stationary, uncommanded component from diluting failure on an active one. The idle case applies only to valid observed trajectories; missing observations remain unavailable. Higher scores indicate better temporal shape and activity agreement. Because target amplitudes depend on the prediction, a direction-correct half-speed rollout can score well; a perfect score on a fully idle trajectory likewise provides no evidence of active control.

\subsubsection{Generative Quality}
\label{sec:quality}
Generative quality characterizes the fidelity of generated observations, independently of geometry, dynamics, and control. Fourteen metrics cover four aspects. Image quality, perceptual quality, and HPSv3 score individual frames and thus cannot detect temporal inconsistency. JEDi, the only metric here that requires reference videos, measures distributional agreement with them. Visual-stability metrics track the constancy of style, brightness distribution, color temperature, sharpness, flicker, and shot continuity. Long-sequence aesthetic and imaging quality report mean quality over extended rollouts~\citep[Eqs.~(7) and (8)]{xu2026worldroambench}, and drift metrics capture its largest chronological decline. The static and dynamic suites score nine metrics: the frame-level metrics, JEDi, and visual stability except shot continuity. The long-sequence suites score long-sequence aesthetic and imaging quality, their drift-based retention, segment continuity, long-sequence motion smoothness (Section~\ref{sec:memory}), and dynamic degree (Section~\ref{sec:physics}). Unless stated otherwise in a metric's definition, short-horizon frame-based quality and visual-stability metrics (image quality, brightness distribution consistency, color temperature consistency, sharpness retention, and temporal flickering) operate on $N=12$ frames $I_0, \ldots, I_{N-1}$ uniformly spaced across the entire video $[0, T-1]$ via linear index interpolation (so all models share $N=12$ full-clip samples regardless of native frame rate), whereas style consistency and perceptual quality evaluate $4$ protocol-selected anchor frames drawn across four equal temporal segments and HPSv3 samples up to $20$ uniformly spaced frames. Unless otherwise specified, scores lie in $[0, 1]$ with higher being better, and $\operatorname{clip}_{[0,1]}$ denotes clipping to this interval.

\paragraph{Style consistency.}
Style consistency measures preservation of color and texture statistics across the rollout using Gram-matrix style representations~\citep{gatys2015style} from VGG19~\citep{simonyan2014vgg}. The first selected anchor is the style reference~\citep[Sec.~3.3]{duan2025worldscore}. At each of five convolutional layers, we reshape the pre-activation features into $\mathbf{F}_{i,\ell}\in\mathbb{R}^{C_\ell\times H_\ell W_\ell}$ and compute
\[
    \mathbf{G}_{i,\ell}
    =\frac{\mathbf{F}_{i,\ell}\mathbf{F}_{i,\ell}^{\mathsf T}}
    {C_\ell H_\ell W_\ell},
    \qquad
    E_{\mathrm{style}}
    =\frac{1}{N-1}\sum_{i=1}^{N-1}\sum_{\ell=1}^{5}
    \frac{\|\mathbf{G}_{i,\ell}-\mathbf{G}_{0,\ell}\|_{\mathrm{F}}^2}{C_\ell^2}.
\]
Here, $\|\cdot\|_{\mathrm{F}}$ is the Frobenius norm, so each layer contributes the mean squared difference between Gram entries. The raw distance is converted using the fixed empirical bound $0.007$:
\[
    S_{\mathrm{style}}
    =\operatorname{clip}_{[0,1]}\!\left(1-\frac{E_{\mathrm{style}}}{0.007}\right).
\]
Higher scores indicate more stable feature correlations across anchors. All evaluated frames are resized to $512\times512$ and receive ImageNet normalization under a single unified GPU pipeline across all models.

\paragraph{Perceptual quality.}
Perceptual quality combines holistic visual quality with aesthetic appeal~\citep[App.~C.4]{duan2025worldscore}. For each prediction anchor, CLIP-IQA+~\citep{wang2023clipiqa} produces a native quality score $q_i$, while the LAION aesthetic predictor~\citep{laion2022aesthetic} applies a linear regressor $g$ to normalized CLIP ViT-L/14 features $\mathbf{z}_i$. We normalize the two components and average them across anchors:
\[
    u_i=\operatorname{clip}_{[0,1]}(q_i),
    \qquad
    a_i=\operatorname{clip}_{[0,1]}\!\left(\frac{g(\mathbf{z}_i)}{10}\right),
    \qquad
    S_{\mathrm{perceptual}}
    =\frac{1}{2N}\sum_{i=0}^{N-1}(u_i+a_i).
\]
The equal weighting combines sensitivity to visible degradation with a learned preference for appealing imagery. Each anchor is evaluated independently, so this score describes frame quality without establishing temporal consistency.

\paragraph{Image quality.}
Image quality evaluates technical image fidelity using MUSIQ~\citep{ke2021musiq} trained on SPAQ~\citep{fang2020spaq}, which predicts perceptual quality from image features at multiple scales. Given its native score $m_i$ on the $[0,100]$ scale, we normalize each selected frame before averaging:
\[
    v_i=\operatorname{clip}_{[0,1]}\!\left(\frac{m_i}{100}\right),
    \qquad
    S_{\mathrm{image}}=\frac{1}{N}\sum_{i=0}^{N-1}v_i.
\]
Higher values indicate better predicted image quality, including greater clarity and fewer visible distortions. This provides a dedicated technical-quality signal alongside the aesthetic component of perceptual quality.

\paragraph{Human preference score (HPSv3-Norm).}
We rescale native HPSv3 rewards~\citep{ma2025hpsv3}. We uniformly sample at most $20$ predicted frames and obtain their rewards $r_i$. Fixed percentile anchors normalize the video-level mean~\citep[App.~C.2.6]{ying2026wbench}:
\[
    \bar r=\frac{1}{N}\sum_{i=0}^{N-1}r_i,
    \qquad
    S_{\mathrm{HPS}}
    =\operatorname{clip}_{[0,1]}\!\left(
        \frac{\bar r-p_1}{p_{99}-p_1}\right),
    \quad p_1=5.21,\quad p_{99}=8.66.
\]
The percentile anchors are fixed across models, and normalization follows averaging of native rewards. Values outside $[p_1, p_{99}]$ saturate at the endpoints, so the native mean is retained for interpretation. For leaderboard display (Tables~\ref{tab:leaderboard-image-static-quality} and~\ref{tab:leaderboard-image-dynamic-quality}), the suite mean $\bar{S}_{\mathrm{HPS}}$ is further mapped through a frozen linear display stretch $[-0.20, 0.55]$, $S_{\mathrm{HPS}}^{\mathrm{pub}} = 100 \cdot \operatorname{clip}_{[0,1]}((\bar{S}_{\mathrm{HPS}} + 0.20)/0.75)$, so differences among generated videos in the lower raw range remain legible while keeping the underlying $[5.21, 8.66]$ raw mean recorded.

\paragraph{JEPA Embedding Distance (JEDi).}
We adapt JEDi~\citep{luo2025jedi} to compare generated and reference video distributions in V-JEPA feature space~\citep{bardes2024vjepa}, using the WorldAtlas sampling and kernel scaling specified below. Both sets are sampled at $8$ FPS into $16$-frame clips at $224\times224$ resolution. A V-JEPA ViT-Huge/16 encoder with a Something-Something-v2~\citep{mahdisoltani2018ssv2} attentive probe produces $1280$-dimensional clip features. For reference features $X=\{\mathbf{x}_i\}_{i=1}^{m}$ and generated features $Y=\{\mathbf{y}_j\}_{j=1}^{n}$, the degree-two kernel is $k(\mathbf{x},\mathbf{y})=(\mathbf{x}^{\mathsf T}\mathbf{y}/1280)^2$. We compute the biased squared maximum mean discrepancy~\citep[Eq.~(5)]{gretton2012mmd}, including diagonal terms:
\[
    \begin{aligned}
    \widehat{\operatorname{MMD}}^{2}(X,Y)
    ={}&\frac{1}{m^2}\sum_{i=1}^{m}\sum_{i'=1}^{m}
        k(\mathbf{x}_i,\mathbf{x}_{i'})
    +\frac{1}{n^2}\sum_{j=1}^{n}\sum_{j'=1}^{n}
        k(\mathbf{y}_j,\mathbf{y}_{j'})\\
    &-\frac{2}{mn}\sum_{i=1}^{m}\sum_{j=1}^{n}
        k(\mathbf{x}_i,\mathbf{y}_j),
    \end{aligned}
\]
with raw distance and normalized score
\[
    D_{\mathrm{JEDi}}=100\widehat{\operatorname{MMD}}^{2}(X,Y),
    \qquad
    S_{\mathrm{JEDi}}
    =\operatorname{clip}_{[0,1]}\!\left(1-\frac{D_{\mathrm{JEDi}}}{100}\right).
\]
Lower raw distance indicates closer video-feature distributions, providing a population-level signal of appearance, motion, and content diversity. JEDi yields one score per evaluation suite from independent video sets; it requires no sample pairing. The reference corpus is fixed across models, and scores from different corpus versions are not directly comparable.

\paragraph{Brightness distribution consistency.}
Brightness consistency measures preservation of the luminance distribution relative to the initial frame~\citep[Eqs.~(3)--(6)]{fang2026iworldbench}. For each grayscale frame on $[0,255]$, the fractions of pixels in $[0,85)$, $[85,170)$, and $[170,255]$ form a three-bin vector $\mathbf{b}_i$. Let $c(\mathbf{a},\mathbf{b})=\mathbf{a}^{\mathsf T}\mathbf{b}/(\|\mathbf{a}\|_2\|\mathbf{b}\|_2)$ denote cosine similarity. We define an exponential score transform and normalized temporal weights:
\[
    \mathcal{T}_{\lambda}(x)=\frac{e^{\lambda x}-1}{e^{\lambda}-1},
    \qquad
    w_{\alpha}(i)=\frac{e^{-\alpha i}}
        {\sum_{j=1}^{N-1}e^{-\alpha j}},
    \qquad i=1,\ldots,N-1.
\]
The score is
\[
    S_{\mathrm{brightness}}
    =\sum_{i=1}^{N-1}w_{0.05}(i)\,
        \mathcal{T}_{4}\!\left(c(\mathbf{b}_i,\mathbf{b}_0)\right).
\]
Higher values indicate stable proportions of dark, intermediate, and bright pixels. The nonlinear transform increases sensitivity near high similarity, while the exponential decay acts over the $N-1=11$ uniformly spaced full-clip samples (assigning $60.7\%$ of the first-step weight to the final frame and $47.7\%$ of total weight to the second half of the clip), making the weighting invariant to native frame rate.

\paragraph{Color temperature consistency.}
This metric measures palette stability using saturation-weighted hue histograms. Each frame is converted to HSV, and the OpenCV hue range $[0,180)$~\citep{opencvcolorconversions} is partitioned into seven bins to obtain a normalized histogram $\mathbf{h}_i$. Following iWorld-Bench~\citep[Eqs.~(7)--(9)]{fang2026iworldbench}, we combine similarity to the initial frame with similarity to the preceding frame:
\[
    \bar c_i
    =\frac{c(\mathbf{h}_i,\mathbf{h}_0)
            +c(\mathbf{h}_i,\mathbf{h}_{i-1})}{2},
    \qquad
    S_{\mathrm{color}}
    =\sum_{i=1}^{N-1}w_{0.10}(i)\,
        \mathcal{T}_{4}(\bar c_i).
\]
The two comparisons capture accumulated palette change and local transitions across the $N=12$ uniformly sampled frames. Higher scores indicate more stable hue distributions; the larger decay coefficient ($\alpha=0.10$) emphasizes early clip progress more strongly while still assigning $41.0\%$ of total weight to the second half of the clip. The metric operationalizes color-temperature consistency through hue statistics and does not estimate a physical temperature in kelvin.

\paragraph{Sharpness retention.}
Sharpness retention combines Tenengrad gradient energy with a BRISQUE distortion gate~\citep{mittal2012brisque}. On each grayscale frame scaled to $[0, 1]$, $3\times 3$ Sobel filters yield horizontal and vertical responses $G_{x,i}$ and $G_{y,i}$, with frame energy
\[
    T_i = \frac{1}{HW} \sum_{\mathbf{x}} \bigl(G_{x,i}(\mathbf{x})^2 + G_{y,i}(\mathbf{x})^2\bigr).
\]
Using the first $b = 2$ frames as an early baseline $T_{\mathrm{base}} = \operatorname{median}(T_0, \ldots, T_{b-1})$ (requiring $T_{\mathrm{base}} > 10^{-5}$; otherwise the sample is unavailable), later-frame retention is
\[
    R_{\mathrm{ten}} = \frac{1}{N - b} \sum_{i=b}^{N-1} \operatorname{clip}_{[0,1]}\!\left(\frac{T_i}{T_{\mathrm{base}}}\right).
\]
To distinguish genuine edge detail from high-frequency noise, BRISQUE supplies a per-frame distortion score $n_i$, with zero-variance frames assigned the worst-case fallback $n_{\mathrm{bad}} = 80.0$ so flat collapses remain penalized. With fixed bounds $n_{\mathrm{good}} = 30.0$ and $n_{\mathrm{bad}} = 80.0$, the linear distortion gate and final score are
\[
    G_{\mathrm{BRISQUE}} = \operatorname{clip}_{[0,1]}\!\left(\frac{n_{\mathrm{bad}} - \bar{n}}{n_{\mathrm{bad}} - n_{\mathrm{good}}}\right),
    \qquad
    S_{\mathrm{sharpness}} = \operatorname{clip}_{[0,1]}\!\bigl(R_{\mathrm{ten}}\, G_{\mathrm{BRISQUE}}\bigr),
\]
where $\bar{n} = N^{-1} \sum_{i=0}^{N-1} n_i$. Higher scores indicate sustained edge energy without high-frequency distortion, with the $N-b=10$ post-baseline samples weighted equally across the full rollout.

\paragraph{Temporal flickering.}
Following the pixel-difference criterion in VBench~\citep{huang2024vbench} and WBench~\citep[App.~C.2.3]{ying2026wbench}, temporal flickering measures adjacent-sample pixel stability across the $N=12$ uniformly sampled full-clip frames (yielding $11$ clip-spanning intervals). For decoded RGB frames with height $H$, width $W$, and values in $[0,255]$, define
\[
    e_i=\frac{1}{3HW}\sum_{h,w,c}
        |I_{i+1}(h,w,c)-I_i(h,w,c)|,
    \qquad
    S_{\mathrm{flicker}}
    =1-\frac{1}{255(N-1)}\sum_{i=0}^{N-2}e_i.
\]
If frame dimensions differ, the later frame is resized to match the earlier one. Higher scores indicate smaller pixel changes. Since differences are computed without motion compensation, legitimate object or camera motion also affects this metric; its interpretation therefore depends on the amount of motion in the rollout.

\paragraph{Segment continuity.}
Segment continuity detects abrupt shot transitions using TransNetV2~\citep{soucek2020transnetv2}. Framewise boundary probabilities are thresholded at $0.5$, and rising edges of the binary mask identify candidate cuts. Candidates are filtered to retain scenes of at least $10$ frames. If $C(V)$ is the number of retained cuts in video $V$, its score and the aggregate over $M$ evaluated videos are
\[
    S_{\mathrm{segment}}(V)=\mathbf{1}[C(V)=0],
    \qquad
    \overline{S}_{\mathrm{segment}}
    =\frac{1}{M}\sum_{v=1}^{M}\mathbf{1}[C(V_v)=0].
\]
Here, $\mathbf{1}[\cdot]$ is the indicator function, so the aggregate is the fraction of videos without detected cuts~\citep[App.~C.5.4]{ying2026wbench}. This tests shot continuity; identity persistence, geometric consistency, and motion freezes require their respective measurements.

\paragraph{Long-sequence aesthetic quality.}
For long rollouts, aesthetic quality measures mean visual appeal over the frames evaluated by the long-sequence protocol. Using the normalized LAION scores $a_i$ from the perceptual quality metric in Section~\ref{sec:quality}, we compute
\[
    S_{\mathrm{long\text{-}aes}}
    =\frac{1}{N}\sum_{i=0}^{N-1}a_i.
\]
Higher values indicate greater average aesthetic appeal. This isolates the aesthetic component over an extended horizon, while the drift metric below captures its chronological degradation.

\paragraph{Long-sequence imaging quality.}
Long-sequence imaging quality measures mean technical image quality over the rollout using MUSIQ-SPAQ. Frames are resized so that the longer side is $512$ pixels; native MUSIQ scores $m_i^{\mathrm{long}}$ are divided by $100$ and averaged:
\[
    S_{\mathrm{long\text{-}img}}
    =\frac{1}{N}\sum_{i=0}^{N-1}\frac{m_i^{\mathrm{long}}}{100}.
\]
Higher values indicate better sustained image clarity and fewer visible artifacts on average. The long-sequence sampling and preprocessing protocol is retained separately from the anchor-based image-quality evaluation.

\paragraph{Rollout aesthetic drift.}
Aesthetic drift adapts WorldRoamBench's relative quality-drop measure~\citep[Eq.~(9)]{xu2026worldroambench} to capture the largest chronological decline in LAION aesthetic quality from an earlier peak. Evaluated frames are grouped into $K$ ordered segments, with $K=10$ by default and equal-duration bins when timestamps are available. Let $q_j^{\mathrm{aes}}$ be the mean native aesthetic score in segment $j$. The running peak and maximum relative drawdown are
\[
    p_j^{\mathrm{aes}}=\max_{0\leq k\leq j}q_k^{\mathrm{aes}},
    \qquad
    D_{\mathrm{aes}}
    =\max_{0\leq j<K}
        \frac{p_j^{\mathrm{aes}}-q_j^{\mathrm{aes}}}
        {\max(p_j^{\mathrm{aes}},\varepsilon)},
    \quad \varepsilon=10^{-12}.
\]
The raw drift lies in $[0,1]$ and lower is better. Monotonically improving quality incurs zero drawdown, whereas a temporary decline remains detectable after recovery. We report mean quality alongside drift, since a consistently poor rollout can also have zero drawdown.

\paragraph{Rollout imaging drift.}
Imaging drift applies the same chronological drawdown criterion to MUSIQ-SPAQ scores, capturing deterioration in technical image quality. With segment means $q_j^{\mathrm{img}}$ and running peaks $p_j^{\mathrm{img}}$, we compute
\[
    p_j^{\mathrm{img}}=\max_{0\leq k\leq j}q_k^{\mathrm{img}},
    \qquad
    D_{\mathrm{img}}
    =\max_{0\leq j<K}
        \frac{p_j^{\mathrm{img}}-q_j^{\mathrm{img}}}
        {\max(p_j^{\mathrm{img}},\varepsilon)}.
\]
Lower drift indicates less degradation from the best quality attained earlier in the sequence. Both drift metrics require finite, nonnegative observations spanning at least two time points and two temporal segments. Invalid observations are not silently removed, preserving the chronology on which degradation is measured.

\subsubsection{Memory}
\label{sec:memory}
\label{subsubsec:arena-memory}
Memory evaluation tests whether previously observed content persists and is recovered when the camera returns to an earlier viewpoint~\citep{ye2026mind,ying2026wbench}. A model generates a 30- or 60-second video from a single image along a prescribed closed camera path (Figure~\ref{fig:motion_loops}), and estimated camera poses pair each return frame with the earlier frame from the same viewpoint. Six measures build on this pairing: the return gate verifies that the camera departs and revisits; scene F1 and geometric closure assess geometric agreement at revisited views; revisit fidelity and rendering recovery assess visual agreement; and memory half-life captures how fidelity decays with elapsed time. Return completion is reported separately because visual similarity alone cannot establish a revisit. Object permanence and two alternative protocols, based on action-segment splits and endpoint pairing, serve as diagnostics outside the published scores. Four companion metrics, scored under generative quality, guard against mistaking similarity between degraded or frozen frames for memory.

\paragraph{Object permanence.}
Object permanence compares the evolution of a masked object's appearance with that in a reference video. Aligned dynamic masks define reference crops $R_t$ and prediction crops $P_t$, with prediction frames resized to the reference resolution. An anchor crop $A$ is taken immediately before the sampled window when available, or from its first frame otherwise. For normalized DINOv2 features~\citep{oquab2023dinov2} $\mathbf{z}(\cdot)$, define
\[
    s_{\mathrm{DINO}}(X,Y)
    =\operatorname{clip}_{[0,1]}\!\left(
        \frac{\mathbf{z}(X)^{\mathsf T}\mathbf{z}(Y)+1}{2}\right).
\]
The score compares anchor-relative appearance curves and weights valid frames by mask coverage $w_t$:
\[
    S_{\mathrm{perm}}
    =\frac{\sum_t w_t\,
        \operatorname{clip}_{[0,1]}\!\left(
        1-\left|s_{\mathrm{DINO}}(A,P_t)-s_{\mathrm{DINO}}(A,R_t)\right|
        \right)}{\sum_t w_t}.
\]
Higher values indicate closer appearance evolution relative to the shared anchor. This is a reference-dependent persistence measure: it requires a readable reference video and valid aligned masks. Missing masks or the absence of valid crops yields an unavailable score.

\paragraph{Memory return gate.}
The return gate establishes whether the camera departed from its initial viewpoint and subsequently revisited an earlier one. ViPE~\citep{huang2025vipe} estimates camera-to-world poses $\mathbf{T}_t=(\mathbf{R}_t,\mathbf{p}_t)$. Let $E=\max_t\|\mathbf{p}_t-\mathbf{p}_0\|_2$ be the trajectory's translation extent and $\theta(i,j)$ the geodesic rotation angle in degrees. With rotation weight $\lambda=1$, the pose distance is
\[
    d(i,j)=\frac{\|\mathbf{p}_i-\mathbf{p}_j\|_2}{E}
        +\lambda\frac{\theta(i,j)}{180}.
\]
For degenerate translation extent, the translation term is omitted. At each frame $j\geq g$, we select the nearest earlier pose subject to a minimum temporal separation:
\[
    i^\star(j)=\arg\min_{0\leq i\leq j-g}d(i,j),
    \qquad
    g=\lceil f\Delta t_{\min}\rceil,
    \qquad \Delta t_{\min}=1\,\mathrm{s},
\]
where $f$ is the native frame rate. A candidate pair is retained when $d(i,j)\leq\tau_p=0.15$ and the intervening excursion $e(i,j)=\max_{i<k<j}d(i,k)$ is at least $\beta\tau_p$, with $\beta=3$. Writing $\mathcal{R}$ for these retained pairs, the gate is
\[
    G=\mathbf{1}\!\left[\max_t d(0,t)\geq\alpha\tau_p\right]
      \mathbf{1}[|\mathcal{R}|>0],
    \qquad \alpha=3.
\]
We report its mean as a return pass rate. Missing poses yield an unavailable result. A failed gate does not suppress subsequent measurements: when strict pairs are absent, nearest earlier poses satisfying the time gap supply fallback pairs, with gate status and pose distances retained. Such fallback comparisons can reflect viewpoint differences as well as content changes.

\paragraph{Memory scene F1.}
Memory scene F1 measures overlap between outbound and return point clouds, following the observation--revisit split in WorldRoamBench~\citep[Sec.~3.5.1]{xu2026worldroambench}. When available, we select the longest-gap supported revisit episode $(i^\star,j^\star)$, breaking ties by earlier endpoints. Its turnaround is the earliest internal maximum of distance from the episode's initial pose:
\[
    t^\star=\arg\max_{i^\star<t<j^\star}d(i^\star,t).
\]
The outbound segment $[i^\star,t^\star)$ and return segment $[t^\star,j^\star+1)$ must each contain at least two pose frames. ViPE depths, validity masks, and intrinsics yield point clouds $P_{\mathrm{obs}}$ and $P_{\mathrm{rev}}$, sampling up to eight frames per segment and $4096$ points per frame. The return cloud is aligned by trimmed ICP~\citep{chetverikov2002trimmedicp}. For nearest-neighbor distance $\delta(p,P)$ and threshold $\tau_d=0.02D$, where $D$ is the backend's scene-diagonal scale, define
\[
    R_c=\frac{\sum_{p\in P_{\mathrm{obs}}}\mathbf{1}[\delta(p,P_{\mathrm{rev}})<\tau_d]}
             {|P_{\mathrm{obs}}|},
    \qquad
    P_c=\frac{\sum_{q\in P_{\mathrm{rev}}}\mathbf{1}[\delta(q,P_{\mathrm{obs}})<\tau_d]}
             {|P_{\mathrm{rev}}|},
    \qquad F=\frac{2P_cR_c}{P_c+R_c}.
\]
Here, $R_c$ and $P_c$ quantify support in the two directions~\citep{knapitsch2017tanks}; $F=0$ when both vanish. After a failed gate without a supported episode, the fallback cloud measurement compares the two temporal halves, subject to the same minimum segment support. Overlap is affected by visibility, sampling, and reconstruction error, so unsupported points alone do not establish forgetting or hallucination.

The leaderboard score averages measurable cloud-overlap scores independently of return-gate status. For sample $n$, a measurable $F_n$ is retained whether the gate passes or fails; gate failure does not force the score to zero. Missing inputs, backend failures, and insufficient cloud support remain unavailable. For the nonempty measured set $\mathcal{M}$ out of $N$ tasks, we report
\[
    S_{\mathrm{scene}}=\frac{1}{|\mathcal{M}|}\sum_{n\in\mathcal{M}}F_n,
    \qquad c_{\mathrm{scene}}=\frac{|\mathcal{M}|}{N}.
\]
The score is unavailable when $\mathcal{M}$ is empty. With incomplete coverage, the unknown full-suite mean lies in
\[
    \left[
        \frac{\sum_{n\in\mathcal{M}}F_n}{N},\,
        \frac{\sum_{n\in\mathcal{M}}F_n+N-|\mathcal{M}|}{N}
    \right].
\]
Scene F1 and gate pass rate are reported separately; high scene F1 alone does not establish successful departure and return.

\paragraph{Memory revisit fidelity.}
Revisit fidelity measures recovery of previously generated visual content at matched estimated viewpoints. Pose-selected pairs are grouped by temporal gap, retaining at most $24$ pairs and preserving the shortest and longest gaps. For pair $(I_{i_k},I_{j_k})$, we combine DINOv2 similarity~\citep{oquab2023dinov2} with structural similarity (SSIM)~\citep{wang2004ssim}:
\[
    s_k=0.7\,s_{\mathrm{DINO}}(I_{i_k},I_{j_k})
        +0.3\,s_{\mathrm{SSIM}}(I_{i_k},I_{j_k}),
    \qquad
    S_{\mathrm{fid}}=\frac{1}{K}\sum_{k=1}^{K}s_k.
\]
Here, $K$ denotes the actual number of selected pairs, and $s_{\mathrm{SSIM}}$ averages per-channel RGB SSIM and clips it to $[0,1]$. Higher scores indicate stronger semantic and structural agreement with the earlier generated view. Strict revisits and nearest-pose fallback pairs retain distinct provenance. All published evaluations use the same fixed DINOv2 backbone across every model.

\paragraph{Memory geometric closure.}
Geometric closure tests compatibility between revisit feature matches and estimated camera geometry. For relative pose $\mathbf{T}_b^{-1}\mathbf{T}_a=(\mathbf{R},\mathbf{t})$ and nonzero baseline, the essential and fundamental matrices are related by standard epipolar geometry~\citep{hartley2004mvg}:
\[
    \mathbf{E}_{ab}=\left[\frac{\mathbf{t}}{\|\mathbf{t}\|_2}\right]_{\times}\mathbf{R},
    \qquad
    \mathbf{F}_{ab}=\mathbf{K}_b^{-\mathsf T}\mathbf{E}_{ab}\mathbf{K}_a^{-1},
\]
where $\mathbf{K}_a,\mathbf{K}_b$ are intrinsics and $[\cdot]_{\times}$ is the cross-product matrix. SIFT matches are triangulated. Let $f_+$ be the fraction of all matches yielding positive depth in both cameras, and let $e_{\mathrm{epi}}$ and $e_{\mathrm{rep}}$ be the backend's epipolar and reprojection residuals in pixels. The pair score is
\[
    s_{\mathrm{geo},k}
    =\frac{f_+}{2}\left[
        \exp\!\left(-\frac{e_{\mathrm{epi}}}{4}\right)
        +\exp\!\left(-\frac{e_{\mathrm{rep}}}{8}\right)\right].
\]
At near-zero baseline, we instead evaluate the pose-induced rotation homography $\mathbf{H}_{ab}=\mathbf{K}_b\mathbf{R}\mathbf{K}_a^{-1}$ using symmetric transfer error $e_{\mathrm{sym}}$:
\[
    s_{\mathrm{geo},k}=\exp(-e_{\mathrm{sym}}/8),
    \qquad
    S_{\mathrm{closure}}
    =\frac{1}{|\mathcal{K}_{\mathrm{geo}}|}
      \sum_{k\in\mathcal{K}_{\mathrm{geo}}}s_{\mathrm{geo},k}.
\]
The average uses measurable pairs satisfying the support requirements. The rotation homography is derived from the estimated pose, and insufficient finite triangulations yield no measurement. Higher scores indicate pose--feature agreement under the estimator; they do not provide an independent geometric ground truth.

\paragraph{Memory rendering recovery.}
Rendering recovery measures restoration of lighting, chroma, and texture at paired viewpoints. After matching image sizes and converting to OpenCV 8-bit CIELAB~\citep{opencvcolorconversions}, let $\bar L_a,\bar L_b$ be mean encoded lightness and $\bar{\mathbf{c}}_a,\bar{\mathbf{c}}_b$ mean chroma vectors with the $128$ offset removed. We compute
\[
    \Delta L=\frac{100}{255}|\bar L_a-\bar L_b|,
    \qquad
    \Delta C=\|\bar{\mathbf{c}}_a-\bar{\mathbf{c}}_b\|_2,
    \qquad
    (s_L,s_C,s_G)
    =\left(e^{-\Delta L/6},e^{-\Delta C/8},e^{-d_G/0.002}\right),
\]
where $d_G$ is the VGG19 Gram distance used for style consistency (evaluated uniformly at $512\times512$ on GPU for all models). The pair and video scores are
\[
    s_{\mathrm{rend},k}=\frac{s_L+s_C+s_G}{3},
    \qquad
    S_{\mathrm{rend}}=\frac{1}{K}\sum_{k=1}^{K}s_{\mathrm{rend},k}.
\]
Higher scores indicate closer recovered appearance statistics. Spatial color means do not preserve object outlines, making rendering recovery complementary to DINOv2/SSIM fidelity.

\paragraph{Memory half-life.}
Memory half-life summarizes the dependence of revisit fidelity on elapsed time using an exploratory exponential fit. For pair gap $\Delta t_k=(j_k-i_k)/f$ and fidelity $s_k$, we fit
\[
    \widehat{s}(\Delta t)=a\exp(-\Delta t/\tau)+b,
    \qquad
    t_{1/2}=\tau\ln2,
    \qquad
    S_{\mathrm{half}}
    =\operatorname{clip}_{[0,1]}\!\left(\frac{t_{1/2}}{60\,\mathrm{s}}\right).
\]
Here, $t_{1/2}$ is the time for the fitted excess above offset $b$ to halve. The fit requires at least five pairs, multiple distinct gaps, a fidelity range of at least $0.02$, finite $R^2\geq0.3$, and finite positive $\tau$. Insufficient support, unmeasurable decay, or unreliable fits remain unavailable. Larger values indicate slower fitted fidelity decay over the observed gap range; correlated pair samples and estimator errors prevent interpreting this as a causal memory lifetime.

\paragraph{Scene memory F1 under action-based segmentation.}
This alternative protocol applies the bidirectional point-cloud F1 defined under \emph{Memory scene F1} in Section~\ref{sec:memory} to observation and revisit clouds taken from precomputed per-segment clouds when available, or obtained by splitting the reconstruction at ground-truth action-segment boundaries. Invalid points are removed, optional voxel downsampling precedes trimmed ICP, and the distance threshold is either configured or set to $0.02D$. It serves as a diagnostic outside the published scene F1, because an action-based split does not establish a completed geometric revisit, and overlap along a non-loop path measures only consistency between trajectory segments.

\paragraph{Memory revisit consistency under endpoint pairing.}
This alternative protocol compares the first and last sampled frames, resizing the last to the first. Its closure score combines DINOv2, SSIM, and a bounded pixel-error term:
\[
    s_{\mathrm{MSE}}
    =1-\operatorname{clip}_{[0,1]}\!\left(
        \frac{\operatorname{MSE}(I_0,I_{N-1})}{0.08}\right),
    \qquad
    S_{\mathrm{end}}
    =0.55s_{\mathrm{DINO}}+0.25s_{\mathrm{SSIM}}+0.20s_{\mathrm{MSE}}.
\]
All three similarities use the endpoint pair, with MSE evaluated under the backend's fixed image scaling. Visual departure is measured at the $25\%$, $50\%$, and $75\%$ positions, indexed by $\mathcal{Q}$:
\[
    \delta=\frac{1}{|\mathcal{Q}|}\sum_{q\in\mathcal{Q}}
        [1-s_{\mathrm{DINO}}(I_0,I_q)],
    \qquad
    S_{\mathrm{progress}}
    =\operatorname{clip}_{[0,1]}\!\left(\frac{\delta-0.03}{0.18-0.03}\right).
\]
The final score is
\[
    S_{\mathrm{endpoint}}
    =S_{\mathrm{end}}(0.65+0.35S_{\mathrm{progress}}).
\]
A static video with perfect endpoint similarity therefore scores $0.65$. The metric measures visual departure and return without verifying camera geometry and remains distinct from pose-aligned fidelity.

The long-sequence protocol also reports four companion quality and dynamics metrics that guard against mistaking similarity between degraded or frozen frames for memory without requiring a closed camera path: long-sequence aesthetic and imaging quality (Section~\ref{sec:quality}), long-sequence dynamic degree (Section~\ref{sec:physics}), and long-sequence motion smoothness, defined below.

\paragraph{Long-sequence motion smoothness.}
We apply WBench's interpolation-based motion evaluation~\citep[App.~C.2.5]{ying2026wbench} to short clips. AMT-S~\citep{li2023amt} interpolates odd-indexed frames from their even-indexed neighbors. For clip $\ell$, let $e_\ell$ be mean absolute RGB error between the generated intermediate frames and their interpolated estimates, on the $[0,255]$ scale. Averaging over $L$ clips gives
\[
    \widehat I_{2k+1}=\Phi_{\mathrm{AMT\text{-}S}}(I_{2k},I_{2k+2}),
    \qquad
    S_{\mathrm{long\text{-}smooth}}
    =\frac{1}{L}\sum_{\ell=1}^{L}
        \operatorname{clip}_{[0,1]}\!\left(1-\frac{e_\ell}{255}\right).
\]
Higher scores indicate greater temporal interpolatability across the rollout. This uses AMT-S and absolute pixel error, a separate measurement from the VFIMamba-based short-horizon smoothness score.

%% file: sections/Analysis.tex
\section{Leaderboard and Analysis}
\label{sec:analysis}

\subsection{Metric Validation}
Before human evaluation, we assembled a broad pool of candidate metrics for each dimension and screened it against two sources of evidence: validation results reported in prior benchmarks~\cite{huang2024vbench,duan2025worldscore}, and preliminary statistical analyses of WorldAtlas outputs that assessed each candidate's discriminative power across models, robustness to nuisance variation, and redundancy with other candidates. The metrics retained after this screening constitute the reported suite, and each capability dimension was validated through a blinded human preference study with 200 domain annotators (30 senior experts and 170 PhD, master's, and undergraduate students; Appendix~\ref{sec:human-preference-validation}). Across suites and capabilities, metric-induced preferences agree with expert judgments, and metric scores and the resulting model rankings remain stable when video resolution and aspect ratio are varied, supporting comparison across the native output formats of the evaluated systems. All leaderboard scores are normalized to $[0,100]$, with higher values indicating better performance.

\subsection{Evaluated Models}

\input{tables/leaderboard_new/model_roster}
We evaluate 44 model entries, covering distinct models and their variants, over 113 model--suite runs in four suites: static world generation (41 entries, 3,372 instances per entry), dynamic world generation (33 entries, 1,628 instances per entry), and 30-second and 60-second long-sequence generation (19 and 20 entries, respectively, 480 instances per entry). By paradigm, the entries comprise 10 video foundation models, such as Wan~2.2~\citep{wan2025wan22}, Cosmos3-Nano~\citep{nvidia2026cosmos3nano}, and LTX~2.3~\citep{lightricks2026ltx23}; 6 camera- and geometry-conditioned video models, such as AC3D~\citep{bahmani2024ac3d} and GEN3C~\citep{ren2025gen3c}; 3 explicit 3D scene generators, namely FlashWorld~\citep{li2025flashworld}, LucidDreamer~\citep{chung2023luciddreamer}, and Lyra~2.0~\citep{shen2026lyra2}; and 25 interactive video world models, such as Matrix-Game~\citep{zhang2025matrixgame}, HY-WorldPlay~\citep{sun2025worldplay}, LingBot-World~\citep{robbyant2026lingbotworld}, and AlayaWorld~\citep{alaya2026world}. Table~\ref{tab:model-roster} lists each entry with its control interface (text, camera, or action) and the suites in which it is evaluated. Because model availability and interface support differ across suites, participant sets are not identical, and scores are comparable within a suite but not across suites.

\subsection{Results}
\subsubsection{Static World Generation}
\input{tables/leaderboard_new/image_static}
Table~\ref{tab:leaderboard-image-static} shows that visual fidelity and viewpoint execution are largely decoupled, and that the aggregate ranking reflects the former far more than the latter. Across the 41 models, the overall score is strongly rank-correlated with generative quality and spatiotemporal consistency (Spearman $\rho=0.92$ and $0.88$) but essentially uncorrelated with camera control ($\rho=-0.03$). This follows from the aggregation scheme: quality and consistency contribute 18 of the 20 atomic metrics, and prompt alignment varies little across models ($26.13$--$28.46$), so camera control, which spans $46.52$--$95.57$, carries only one-twentieth of the overall weight. Helios-Distilled thus leads Zing-0.5 by $1.07$ points overall despite a $34.30$-point camera-control deficit ($50.63$ versus $84.93$). That deficit costs about $1.7$ overall points, whereas its modest advantages in quality ($82.40$ versus $79.93$) and consistency ($90.27$ versus $86.57$) recover about $2.8$. Overall rank therefore offers limited evidence that a model can explore a scene on command, and, absent uncertainty estimates, small differences should be read descriptively. The leaderboard instead resolves into distinct capability profiles. FlashWorld, an explicit 3D generator, ranks first and is the only model that combines camera control above 85 with consistency above 88 ($90.05$ and $90.28$), consistent with rendering every view from a single persistent scene. An explicit representation is nonetheless insufficient on its own: LucidDreamer, which receives camera motion as text, reaches only $52.35$ in camera control and ranks 26th, while Lyra~2.0 achieves strong camera control ($88.38$) yet falls to 28th overall because its quality ($74.65$) and consistency ($84.06$) lag behind. The remaining models largely trade one capability for the other. Helios-Distilled (consistency $90.27$) and HY-WorldPlay AR Distilled (quality $82.47$, consistency $88.33$) preserve the scene well but follow the camera weakly ($50.63$ and $52.70$). Conversely, DreamX-World and Echo-WM attain the highest camera-control scores ($95.57$ and $94.53$) yet rank 34th and 31st overall, and, apart from FlashWorld, every other model with camera control above 90 ranks between 17th and 39th. Static world generation thus demands two capabilities that current models rarely combine: changing the observation as the camera prescribes while preserving the world being observed.

The atomic metrics (Tables~\ref{tab:leaderboard-image-static-quality}--\ref{tab:leaderboard-image-static-controllability}, and specifically Table~\ref{tab:leaderboard-image-static-spatiotemporal-consistency}) clarify why camera responsiveness does not imply re-observation of the same scene. Normalized geometric consistency saturates at $96.23$--$98.97$ across all models and barely discriminates among them, whereas feature-match coverage spans $14.12$--$53.28$ and is negatively rank-correlated with camera control ($\rho=-0.42$). The two strongest camera-control models fall well below the median coverage of $39.50$ (Echo-WM $22.58$; DreamX-World $29.05$). Because geometric consistency scores depth agreement only over valid reprojections, a model can satisfy it while matching few keypoints across views. Low coverage under strong camera response is consistent with following the trajectory by synthesizing new content rather than re-observing existing content, although model-level means cannot establish this mechanism. Progress within a model family exhibits the same tension: LingBot-World~2.0 raises camera control from $74.51$ to $87.53$ over LingBot-World, but its quality ($79.39$ versus $83.62$) and consistency ($81.84$ versus $86.53$) decline, lowering its overall rank from 4th to 23rd. Stronger control therefore does not by itself constitute an advance in static world generation. Moreover, because all scores are model-level means, even models strong on both axes, such as FlashWorld and AlayaWorld~1.1~DMD (camera control $83.09$, consistency $88.80$), are not shown to succeed on both within the same trajectories. Joint success at the trajectory level, where viewpoint execution and scene preservation hold within a single rollout, is the substantive requirement for exploring a persistent world and should be the target of both evaluation and model development.

\subsubsection{Dynamic World Generation}
\input{tables/leaderboard_new/image_dynamic}
Table~\ref{tab:leaderboard-image-dynamic} shows that temporal consistency and physical plausibility are not merely distinct but tend to trade off, so that similar aggregate scores can conceal opposite capability profiles. The top three models, Wan~2.2 TI2V-5B ($70.98$), MiniMax-H3-FL2VA ($70.69$), and Infinite-World ($69.86$), lie within $1.12$ points of one another. Yet Infinite-World exceeds Wan~2.2 TI2V-5B by $19.06$ points in consistency ($84.21$ versus $65.15$) while trailing it by $9.97$ points in physical plausibility ($50.58$ versus $60.55$). Because quality, physics, consistency, and control enter the overall mean with 9, 6, 3, and 1 atomic metrics, respectively, these two gaps nearly cancel ($+3.01$ versus $-3.15$ overall points), and the margin is set mainly by a modest quality advantage ($84.29$ versus $82.41$) alongside a small control edge ($31.28$ versus $29.64$). The trade-off extends across the leaderboard: over the 30 eligible models, consistency and physics are negatively rank-correlated (Spearman $\rho=-0.43$). The four most consistent models, AlayaWorld ($94.40$), Zing-0.5 ($90.10$), Cosmos3-Nano ($88.96$), and Matrix-Game~3.5 ($88.34$), all fall below the median physics score of $46.65$. Conversely, among the four most physically plausible models ($56.44$--$60.55$), three---Wan~2.2 TI2V-5B ($65.15$), CogVideo-X1.5 5B ($60.37$), and LingBot-World ($64.48$)---fall below the median consistency score of $71.58$, with MiniMax-H3-FL2VA ($57.70$ physics, $75.19$ consistency) the lone exception among the top six. Cosmos3-Nano shows the dissociation most sharply: it leads quality ($85.51$) yet ranks 22nd of 30 in physics ($40.17$). Visual fidelity and temporal coherence therefore provide incomplete evidence of plausible world evolution. Moreover, in the absence of per-instance uncertainty estimates, small score differences should not be interpreted as genuine performance gaps.

The atomic metrics (Tables~\ref{tab:leaderboard-image-dynamic-quality}--\ref{tab:leaderboard-image-dynamic-physical-plausibility}, notably Table~\ref{tab:leaderboard-image-dynamic-spatiotemporal-consistency}) localize this divergence and expose a consequential failure mode: internally stable motion on a miscalibrated time scale. AlayaWorld leads all three consistency metrics, namely optical-flow consistency ($98.18$), interpolation smoothness ($89.03$), and trajectory reconstructability ($95.99$), yet ranks third-lowest among eligible models in physics ($32.93$). Motion can thus be highly predictable within a sequence while departing from the statistics of plausible dynamics. Matrix-Game~2.0, which has the lowest physics score among all 33 entries ($29.05$), exhibits the same dissociation in time. Its intra-video Physical FPS stability reaches $97.56$, whereas its absolute and relative agreement with the declared playback rate are only $0.47$ and $0.08$, and its normalized FVMD score is $0.34$. This combination indicates a stable yet systematically mismatched inferred clock, which yields motion that appears fluent but fails to reproduce the pace and statistical structure of real motion. A slowed apparent clock also reduces inter-frame displacement, which favors flow consistency and motion smoothness, and may therefore contribute to the negative correlation between consistency and physics. Temporal regularity and temporal calibration are consequently distinct objectives, and consistency scores should be interpreted jointly with motion statistics and timing. Progress in modeling world evolution should be demonstrated not by smoother or sharper rollouts alone, but by more plausible motion statistics and timing at comparable visual quality and continuity.

\subsubsection{Long Sequence World Generation (30s)}
\input{tables/leaderboard_new/long_sequence_30s}
Table~\ref{tab:leaderboard-long-sequence-30s} reveals a gap between responding to individual actions and completing a coherent excursion. The top three models, Infinite-World ($69.33$), Echo-WM ($69.14$), and Matrix-Game~2.0 ($68.03$), lie within $1.30$ points overall, yet their control and memory profiles diverge. Infinite-World leads segment continuity ($100.00$) and normalized translation-trajectory adherence ($90.51$) but reaches only $33.96$ in strict action accuracy and $39.38\%$ on the return gate. Continuity records only the absence of detected cuts, and the translation score assesses trajectory shape and activity from prediction-derived amplitude, so neither establishes exact command execution or recovery of an earlier view. Matrix-Game~2.0 leads strict and partial action accuracy ($71.00$ and $85.90$), yet its return-gate pass rate ($30.42\%$) falls below the median of $34.17\%$, and its geometric closure is only $32.03$. Conversely, Alaya-EVOKE-Turbo attains the highest pass rate ($60.21\%$) with a strict accuracy of only $19.62$. Across the 19 models, action accuracy and return completion are only weakly related (Spearman $\rho=0.27$). Accurate responses over individual intervals therefore do not reliably compose into a closed loop, plausibly because small per-interval errors accumulate into trajectory drift, whereas a loop can still close despite imprecise intermediate commands. Return completion remains rare: only Alaya-EVOKE-Turbo and Echo-WM exceed $50\%$, the latter combining the highest imaging quality ($74.66$) with the second-highest pass rate ($54.37\%$). The closely spaced overall scores thus aggregate different strengths in visual quality, action following, and loop completion, and, absent per-instance uncertainty estimates, their ordering remains descriptive. Sustained coordination between action execution and scene preservation is therefore a central challenge already at 30 seconds.

The memory metrics distinguish appearance similarity at selected views from verified return to those views. The return-gate pass rate is uncorrelated with both revisit fidelity and rendering recovery ($\rho=-0.02$ for each), even though the latter two agree closely with each other ($\rho=0.73$); view-pair appearance scores thus carry essentially no information about whether the loop was completed. AlayaWorld exemplifies this gap: it achieves the highest revisit fidelity ($83.07$) with a pass rate of only $27.92\%$. Because the fidelity protocol may fall back to nearest-pose pairs when a strict return is absent, this score does not establish recovery after a completed excursion. Its appearance stability is also obtained under limited activity, as it attains the highest motion smoothness ($98.93$) but the lowest dynamic degree ($28.89$). Across models, dynamic degree is negatively correlated with revisit fidelity ($\rho=-0.37$), indicating that near-static rollouts can inflate appearance-based memory scores. Limited motion does not, however, explain return failure. DreamX-World leads both dynamic degree ($99.41$) and rendering recovery ($89.97$) yet has the second-lowest pass rate ($22.08\%$), and Zing-0.5 leads geometric closure ($61.38$) with a pass rate of only $24.79\%$. Rendering recovery compares appearance statistics and geometric closure tests pose--feature agreement on measurable pairs, so neither establishes that the camera completed the loop or that scene content persisted throughout it. Memory metrics should therefore be interpreted conditionally on a verified return, and progress should be demonstrated by preserving scene geometry and appearance through a verified departure and return while sustaining faithful responses to the prescribed actions.

\subsubsection{Long Sequence World Generation (60s)}
\label{subsubsec:results-long-60s}
\input{tables/leaderboard_new/long_sequence}
Table~\ref{tab:leaderboard-long-sequence} ranks Matrix-Game~3.0 first at 60 seconds ($72.31$), but its lead should not be read as uniformly stronger scene persistence. The model attains the highest partial action accuracy ($83.26$) and return-gate pass rate ($74.58\%$), the second-highest normalized memory-half-life score ($49.23$, behind Alaya-EVOKE-Turbo at $50.01$), and a high dynamic degree ($96.36$). Yet its geometric closure ($23.70$) is the fourth lowest of the 20 models, and its rendering recovery ($60.21$) remains far below the leaders in those metrics ($52.91$ and $88.75$). Complementary profiles appear elsewhere: Zing-0.5 leads geometric closure ($52.91$) with a pass rate of only $22.08\%$, and DreamX-World leads dynamic degree ($99.74$) and rendering recovery ($88.75$) with a pass rate of only $19.79\%$. At 60 seconds, these dissociations become systematic. The return-gate pass rate is negatively rank-correlated with geometric closure, rendering recovery, and revisit fidelity (Spearman $\rho=-0.43$, $-0.43$, and $-0.36$), whereas these relations are null or positive at 30 seconds. The return gate verifies an excursion and revisit under estimated camera poses, while closure, recovery, and fidelity score agreement on selected view pairs that may fall back to nearest-pose pairs when no strict return exists. The negative correlation is therefore consistent with view-pair scores favoring models that never complete the excursion. Unconditional recovery scores can thus reward a rollout for not leaving, and a meaningful memory assessment requires the excursion and the recovery of a consistent scene to succeed within the same trajectory.

Because Matrix-Game~3.0 appears only at 60 seconds, duration effects are assessed on the 19 model identifiers shared with Table~\ref{tab:leaderboard-long-sequence-30s}. As the horizon doubles, local smoothness persists while interaction degrades. Overall scores fall for 17 of the 19 models (median $-2.98$ points). Strict action accuracy declines for 18, partial accuracy for 16 (median $-5.43$), segment continuity for 18, and rendering recovery for 17. Motion smoothness, by contrast, is essentially unchanged (median $-0.02$). Matrix-Game~1.0 illustrates the extreme: it retains a smoothness of $97.19$ while its segment continuity collapses to $2.29$. Dynamic degree also declines for 14 models (median $-8.20$), suggesting that stable smoothness partly reflects diminishing motion rather than sustained coherent activity. The fitted memory-half-life score, in contrast, rises for 17 models (median $+6.66$) even as rendering recovery falls. Its change is negatively correlated with that of rendering recovery ($\rho=-0.40$), and at 60 seconds it tracks the return-gate pass rate ($\rho=0.64$), indicating that half-life reflects the availability and temporal spacing of revisit pairs rather than improved memory. Return-gate changes split almost evenly (10 decreases and 9 increases) and swing widely ($-18.74$ to $+25.00$ points), so they show no consistent duration trend. Absent per-instance uncertainty estimates, these patterns remain descriptive rather than a statistically established length effect. They nonetheless indicate that the horizon of visually smooth generation exceeds that of reliable interaction, and extending the usable horizon requires preserving controllability and spatial memory throughout extended interaction rather than smoothness between adjacent frames alone.

%% file: tables/leaderboard_new/model_roster.tex
\begin{table}[H]
\centering
\caption{\textbf{Evaluated models and benchmark controls.} The 44 model/variant entries cover all 113 visible model--suite evaluations across four model paradigms. Control labels record the benchmark metadata, and citations identify the model families or releases.}
\label{tab:model-roster}
\begingroup
\fontsize{8.1}{9.7}\selectfont
\setlength{\tabcolsep}{4pt}
\renewcommand{\arraystretch}{1.04}
\arrayrulecolor{oeline}
\begin{tabularx}{\textwidth}{@{}r>{\raggedright\arraybackslash}Xll@{}}
\toprule
\rowcolor{oeaccent}\textbf{\#} & \textbf{Model / variant} & \textbf{Benchmark control} & \textbf{Suites} \\
\midrule
\rowcolor{oeaccent}\multicolumn{4}{@{}l@{}}{\textbf{Video foundation models (10)}} \\
1 & CogVideo-X1.5 5B~\citep{cogvideo2024cogvideox15} & text & IS, ID \\
\rowcolor{tabalt}2 & Cosmos3-Nano~\citep{nvidia2026cosmos3nano} & text & IS, ID \\
3 & Helios-Distilled~\citep{yuan2026helios} & text & IS, ID \\
\rowcolor{tabalt}4 & LingBot-Video-Dense-1.3B~\citep{ma2026lingbotvideo} & text & IS, ID \\
5 & LingBot-Video-MoE-30B~\citep{ma2026lingbotvideo} & text & IS, ID \\
\rowcolor{tabalt}6 & LongCat-Video~\citep{meituan2025longcatvideo} & text & IS, ID \\
7 & LTX 2.3~\citep{lightricks2026ltx23} & text & IS, ID \\
\rowcolor{tabalt}8 & LTX 2.5~\citep{lightricks2026ltx25} & text & IS, ID \\
9 & MiniMax-H3-FL2VA~\citep{minimax2026h3} & text & IS, ID \\
\rowcolor{tabalt}10 & Wan 2.2 TI2V-5B~\citep{wan2025wan22} & text & IS, ID \\
\rowcolor{oeaccent}\multicolumn{4}{@{}l@{}}{\textbf{Camera- and geometry-conditioned video models (6)}} \\
11 & AC3D~\citep{bahmani2024ac3d} & camera & IS, ID \\
\rowcolor{tabalt}12 & GEN3C~\citep{ren2025gen3c} & camera & IS \\
13 & RealCam-I2V~\citep{li2025realcami2v} & camera & ID \\
\rowcolor{tabalt}14 & SANA-WM~\citep{zhu2026sanawm} & camera & IS, ID, 30, 60 \\
15 & Stable Virtual Camera~\citep{zhou2025stablevirtualcamera} & camera & IS, ID \\
\rowcolor{tabalt}16 & Warp-as-History~\citep{wang2026warphistory} & camera & IS \\
\rowcolor{oeaccent}\multicolumn{4}{@{}l@{}}{\textbf{Explicit 3D scene generators (3)}} \\
17 & FlashWorld~\citep{li2025flashworld} & camera & IS \\
\rowcolor{tabalt}18 & LucidDreamer~\citep{chung2023luciddreamer} & text & IS \\
19 & Lyra 2.0~\citep{shen2026lyra2} & camera & IS \\
\rowcolor{oeaccent}\multicolumn{4}{@{}l@{}}{\textbf{Interactive video world models (25)}} \\
\rowcolor{tabalt}20 & ABot-World~\citep{jiang2026abotworld} & action & IS, ID, 30, 60 \\
21 & Alaya-EVOKE~\citep{yin2026evoke} & camera & IS, ID, 30, 60 \\
\rowcolor{tabalt}22 & Alaya-EVOKE-Turbo~\citep{yin2026evoke} & camera & IS, ID, 30, 60 \\
23 & AlayaWorld 1.1 DMD~\citep{alaya2026world11} & camera & IS, ID, 30, 60 \\
\rowcolor{tabalt}24 & AlayaWorld~\citep{alaya2026world} & camera & IS, ID, 30, 60 \\
25 & Astra~\citep{zhu2025astra} & camera & IS, ID \\
\rowcolor{tabalt}26 & Astronex-World~\citep{zhou2026astronex} & camera & IS, ID, 30, 60 \\
27 & DreamX-World~\citep{dreamx2026world} & camera & IS, ID, 30, 60 \\
\rowcolor{tabalt}28 & Echo-WM~\citep{zhang2026echowm} & action & IS, ID, 30, 60 \\
29 & HY-WorldPlay~\citep{sun2025worldplay} & camera & 30, 60 \\
\rowcolor{tabalt}30 & HY-WorldPlay AR~\citep{sun2025worldplay} & camera & IS \\
31 & HY-WorldPlay AR Distilled~\citep{sun2025worldplay} & camera & IS \\
\rowcolor{tabalt}32 & HY-WorldPlay AR-RL~\citep{sun2025worldplay,wang2026worldcompass} & camera & IS \\
33 & Infinite-World~\citep{wu2026infiniteworld} & action & IS, ID, 30, 60 \\
\rowcolor{tabalt}34 & LingBot-World~\citep{robbyant2026lingbotworld} & camera & IS, ID \\
35 & LingBot-World-Fast~\citep{robbyant2026lingbotworld} & camera & 30, 60 \\
\rowcolor{tabalt}36 & LingBot-World 2.0~\citep{gao2026lingbotworld2} & camera & IS, ID, 30, 60 \\
37 & Matrix-Game 1.0~\citep{zhang2025matrixgame} & action & IS, 30, 60 \\
\rowcolor{tabalt}38 & Matrix-Game 2.0~\citep{he2025matrixgame2} & action & IS, ID, 30, 60 \\
39 & Matrix-Game 3.0~\citep{wang2026matrixgame3} & action & IS, ID, 60 \\
\rowcolor{tabalt}40 & Matrix-Game 3.5~\citep{qian2026matrixgame35} & camera & IS, ID, 30, 60 \\
41 & SolarWM~\citep{huang2026solarwm} & camera & IS, ID, 30, 60 \\
\rowcolor{tabalt}42 & SolarWM-H3~\citep{huang2026solarwm} & camera & IS, ID, 30, 60 \\
43 & YUME~\citep{mao2025yume} & text & IS, ID \\
\rowcolor{tabalt}44 & Zing-0.5~\citep{chen2026zing} & action & IS, ID, 30, 60 \\
\bottomrule
\end{tabularx}
\endgroup
\begin{minipage}{\textwidth}
\fontsize{7.4}{9.2}\selectfont\color{oemuted}
\textbf{Suites:} IS, image static (41 entries); ID, image dynamic (33 entries); 30/60, long sequences of 30\,s (19) / 60\,s (20).
\end{minipage}
\end{table}

%% file: tables/leaderboard_new/image_static.tex
\begin{table}[!htbp]
\centering
\caption{\textbf{Static world generation.} Quantitative comparison of 41 models and variants, each evaluated on 3,372 image-conditioned instances. Results summarize generative quality, spatiotemporal consistency, and control under prescribed viewpoint changes.}
\label{tab:leaderboard-image-static}
\begingroup
\fontsize{8.8}{10.4}\selectfont
\setlength{\tabcolsep}{3pt}
\renewcommand{\arraystretch}{1.05}
\arrayrulecolor{oeline}
\begin{tabularx}{\textwidth}{@{}r>{\raggedright\arraybackslash}Xrrrrr@{}}
\toprule
\rowcolor{oeaccent} \textbf{\#} & \textbf{Model} & \makecell{\textbf{Overall}\\$\uparrow$} & \makecell{Metrics\\$k/K$} & \makecell{Generative\\quality\\(9 metrics)} & \makecell{Spatiotemporal\\consistency\\(9 metrics)} & \makecell{Control\\(2 metrics)} \\
\midrule
1 & FlashWorld & \LBbest{83.67} & 20/20 & 82.61 & \LBbest{90.28} & 58.64 \\
\rowcolor{tabalt}2 & SolarWM-\allowbreak H3 & \LBsecond{83.13} & 20/20 & \LBbest{83.74} & 89.23 & 52.99 \\
3 & AlayaWorld 1.1 DMD & 81.83 & 20/20 & 80.77 & 88.80 & 55.30 \\
\rowcolor{tabalt}4 & LingBot-\allowbreak World & 81.67 & 20/20 & \LBsecond{83.62} & 86.53 & 51.05 \\
5 & Helios-\allowbreak Distilled & 81.63 & 20/20 & 82.40 & \LBsecond{90.27} & 39.21 \\
\rowcolor{tabalt}6 & Warp-\allowbreak as-\allowbreak History & 81.20 & 20/20 & 80.60 & 88.44 & 51.34 \\
7 & Wan 2.2 TI2V-\allowbreak 5B & 80.92 & 20/20 & 82.20 & 88.71 & 40.09 \\
\rowcolor{tabalt}8 & AlayaWorld & 80.88 & 20/20 & 80.01 & 89.70 & 45.18 \\
9 & HY-\allowbreak WorldPlay AR Distilled & 80.87 & 20/20 & 82.47 & 88.33 & 40.04 \\
\rowcolor{tabalt}10 & Zing-\allowbreak 0.5 & 80.56 & 20/20 & 79.93 & 86.57 & 56.38 \\
11 & GEN3C & 80.38 & 20/20 & 78.78 & 87.69 & 54.68 \\
\rowcolor{tabalt}12 & Matrix-Game 3.5 & 80.31 & 20/20 & 77.90 & 89.18 & 51.22 \\
13 & Cosmos3-\allowbreak Nano & 79.98 & 20/20 & 81.00 & 87.11 & 43.26 \\
\rowcolor{tabalt}14 & SolarWM & 79.83 & 20/20 & 78.70 & 86.04 & 56.99 \\
15 & Astronex-\allowbreak World & 79.76 & 20/20 & 81.47 & 86.28 & 42.77 \\
\rowcolor{tabalt}16 & Stable Virtual Camera & 79.14 & 20/20 & 78.21 & 84.89 & 57.48 \\
17 & Alaya-\allowbreak EVOKE-\allowbreak Turbo & 78.96 & 20/20 & 79.87 & 82.24 & 60.06 \\
\rowcolor{tabalt}18 & LTX 2.5 & 78.93 & 20/20 & 78.97 & 86.84 & 43.11 \\
19 & MiniMax-\allowbreak H3-\allowbreak FL2VA & 78.84 & 20/20 & 78.62 & 85.02 & 52.00 \\
\rowcolor{tabalt}20 & LongCat-\allowbreak Video & 78.58 & 20/20 & 80.47 & 84.92 & 41.54 \\
21 & Infinite-\allowbreak World & 78.57 & 20/20 & 76.40 & 86.74 & 51.50 \\
\rowcolor{tabalt}22 & Alaya-\allowbreak EVOKE & 78.49 & 20/20 & 78.87 & 82.26 & 59.81 \\
23 & LingBot-\allowbreak World 2.0 & 78.31 & 20/20 & 79.39 & 81.84 & 57.52 \\
\rowcolor{tabalt}24 & HY-\allowbreak WorldPlay AR-\allowbreak RL & 77.80 & 20/20 & 79.08 & 84.61 & 41.40 \\
25 & Matrix-Game 1.0 & 77.72 & 20/20 & 76.95 & 85.54 & 46.04 \\
\rowcolor{tabalt}26 & LucidDreamer & 77.33 & 20/20 & 76.51 & 86.39 & 40.26 \\
27 & SANA-\allowbreak WM & 77.25 & 20/20 & 75.89 & 82.36 & 60.42 \\
\rowcolor{tabalt}28 & Lyra 2.0 & 77.23 & 20/20 & 74.65 & 84.06 & 58.12 \\
29 & LTX 2.3 & 77.12 & 20/20 & 76.57 & 85.63 & 41.35 \\
\rowcolor{tabalt}30 & AC3D & 76.90 & 20/20 & 76.26 & 84.22 & 46.89 \\
31 & Echo-\allowbreak WM & 76.86 & 20/20 & 76.80 & 80.43 & \LBsecond{61.10} \\
\rowcolor{tabalt}32 & CogVideo-\allowbreak X1.5 5B & 76.72 & 20/20 & 76.03 & 86.23 & 37.02 \\
33 & YUME & 75.92 & 20/20 & 75.49 & 83.61 & 43.23 \\
\rowcolor{tabalt}34 & DreamX-\allowbreak World & 75.82 & 20/20 & 73.47 & 81.34 & \LBbest{61.57} \\
35 & HY-\allowbreak WorldPlay AR & 75.38 & 20/20 & 75.81 & 82.88 & 39.72 \\
\rowcolor{tabalt}36 & Astra & 74.77 & 20/20 & 74.32 & 82.00 & 44.33 \\
37 & LingBot-\allowbreak Video-\allowbreak MoE-\allowbreak 30B & 74.16 & 20/20 & 75.54 & 79.62 & 43.38 \\
\rowcolor{tabalt}38 & Matrix-Game 2.0 & 73.94 & 20/20 & 74.97 & 76.63 & 57.22 \\
39 & Matrix-Game 3.0 & 72.50 & 20/20 & 73.50 & 74.55 & 58.80 \\
\rowcolor{tabalt}40 & LingBot-\allowbreak Video-\allowbreak Dense-\allowbreak 1.3B & 69.87 & 20/20 & 68.08 & 78.37 & 39.73 \\
41 & ABot-\allowbreak World & 67.84 & 20/20 & 66.42 & 71.75 & 56.65 \\
\bottomrule
\end{tabularx}
\endgroup
\vspace{3pt}
\begin{minipage}{\textwidth}
\fontsize{7.2}{8.8}\selectfont\color{oemuted}
\LBlegend\ Overall averages atomic scores; dimensions are means within each metric group.
\end{minipage}
\end{table}

%% file: tables/leaderboard_new/image_dynamic.tex
\begin{table}[!htbp]
\centering
\caption{\textbf{Dynamic world generation.} 33 models on 1,628 instances per model. The 30 eligible models are ranked; three additional entries retain their available dimension scores.}
\label{tab:leaderboard-image-dynamic}
\begingroup
\fontsize{8.8}{10.4}\selectfont
\setlength{\tabcolsep}{3pt}
\renewcommand{\arraystretch}{1.05}
\arrayrulecolor{oeline}
\begin{tabularx}{\textwidth}{@{}r>{\raggedright\arraybackslash}Xrrrrrr@{}}
\toprule
\rowcolor{oeaccent} \textbf{\#} & \textbf{Model} & \makecell{\textbf{Overall}\\$\uparrow$} & \makecell{Metrics\\$k/K$} & \makecell{Generative\\quality\\(9 metrics)} & \makecell{Spatiotemporal\\consistency\\(3 metrics)} & \makecell{Physical\\plausibility\\(6 metrics)} & \makecell{Control\\(1 metric)} \\
\midrule
1 & Wan 2.2 TI2V-5B & \LBbest{70.98} & 19/19 & 84.29 & 65.15 & \LBbest{60.55} & 31.28 \\
\rowcolor{tabalt}2 & MiniMax-\allowbreak H3-\allowbreak FL2VA & \LBsecond{70.69} & 19/19 & 82.27 & 75.19 & 57.70 & 30.99 \\
3 & Infinite-\allowbreak World & 69.86 & 19/19 & 82.41 & 84.21 & 50.58 & 29.64 \\
\rowcolor{tabalt}4 & LTX 2.5 & 69.73 & 19/19 & 82.30 & 77.34 & 53.56 & 30.84 \\
5 & LingBot-\allowbreak World & 69.67 & 19/19 & 84.51 & 64.48 & 56.44 & 31.04 \\
\rowcolor{tabalt}6 & SolarWM-\allowbreak H3 & 69.32 & 19/19 & \LBsecond{84.70} & 81.19 & 46.73 & 30.90 \\
7 & Cosmos3-\allowbreak Nano & 68.86 & 19/19 & \LBbest{85.51} & 88.96 & 40.17 & 30.84 \\
\rowcolor{tabalt}8 & LTX 2.3 & 68.60 & 19/19 & 81.40 & 69.62 & 55.16 & 30.89 \\
9 & Echo-\allowbreak WM & 68.09 & 19/19 & 82.63 & 67.57 & 52.79 & 30.54 \\
\rowcolor{tabalt}10 & LongCat-\allowbreak Video & 67.73 & 19/19 & 81.81 & 66.33 & 53.40 & 31.20 \\
11 & Helios-\allowbreak Distilled & 67.55 & 19/19 & 82.60 & 85.22 & 42.22 & 31.07 \\
\rowcolor{tabalt}12 & Zing-\allowbreak 0.5 & 67.14 & 19/19 & 83.00 & \LBsecond{90.10} & 37.88 & 30.99 \\
13 & RealCam-\allowbreak I2V & 66.84 & 19/19 & 83.74 & 85.79 & 38.00 & 30.91 \\
\rowcolor{tabalt}14 & LingBot-\allowbreak World 2.0 & 66.69 & 19/19 & 82.25 & 53.80 & 55.83 & 30.55 \\
15 & Alaya-\allowbreak EVOKE-\allowbreak Turbo & 66.43 & 19/19 & 81.91 & 73.53 & 45.47 & \LBsecond{31.67} \\
\rowcolor{tabalt}16 & Alaya-\allowbreak EVOKE & 66.26 & 19/19 & 79.47 & 75.18 & 47.73 & \LBbest{31.83} \\
17 & Astronex-\allowbreak World & 66.15 & 19/19 & 80.05 & 66.08 & 51.21 & 30.92 \\
\rowcolor{tabalt}18 & SANA-\allowbreak WM & 66.08 & 19/19 & 81.94 & 59.52 & 51.46 & 30.69 \\
19 & CogVideo-\allowbreak X1.5 5B & 65.89 & 19/19 & 75.27 & 60.37 & \LBsecond{60.38} & 31.09 \\
\rowcolor{tabalt}20 & SolarWM & 65.76 & 19/19 & 81.92 & 79.14 & 40.66 & 30.65 \\
21 & AlayaWorld & 65.71 & 19/19 & 81.87 & \LBbest{94.40} & 32.93 & 30.91 \\
\rowcolor{tabalt}22 & Matrix-Game 3.5 & 64.95 & 19/19 & 80.41 & 88.34 & 35.76 & 30.77 \\
23 & AC3D & 64.81 & 19/19 & 82.66 & 76.49 & 37.84 & 31.07 \\
\rowcolor{tabalt}24 & ABot-\allowbreak World & 61.78 & 19/19 & 77.09 & 84.55 & 32.62 & 30.66 \\
25 & LingBot-\allowbreak Video-\allowbreak MoE-\allowbreak 30B & 60.30 & 19/19 & 76.98 & 38.82 & 51.02 & 30.18 \\
\rowcolor{tabalt}26 & Stable Virtual Camera & 58.87 & 19/19 & 78.13 & 65.72 & 31.23 & 30.85 \\
27 & DreamX-\allowbreak World & 58.72 & 19/19 & 73.49 & 48.53 & 46.57 & 29.33 \\
\rowcolor{tabalt}28 & YUME & 57.68 & 19/19 & 74.27 & 43.98 & 44.09 & 30.97 \\
29 & LingBot-\allowbreak Video-\allowbreak Dense-\allowbreak 1.3B & 56.84 & 19/19 & 70.46 & 46.83 & 45.94 & 29.65 \\
\rowcolor{tabalt}30 & Astra & 55.83 & 19/19 & 73.70 & 49.83 & 36.44 & 29.24 \\
\midrule
\multicolumn{8}{l}{\textit{Not eligible for Overall or consistency ranking}} \\
\rowcolor{tabalt}\textemdash & AlayaWorld 1.1 DMD & \textcolor{oemuted}{\textemdash} & 16/19 & 83.90 & \textcolor{oemuted}{\textemdash} & 35.31 & 31.09 \\
\textemdash & Matrix-Game 2.0 & \textcolor{oemuted}{\textemdash} & 16/19 & 82.88 & \textcolor{oemuted}{\textemdash} & 29.05 & 30.78 \\
\rowcolor{tabalt}\textemdash & Matrix-Game 3.0 & \textcolor{oemuted}{\textemdash} & 16/19 & 80.89 & \textcolor{oemuted}{\textemdash} & 30.65 & 30.80 \\
\bottomrule
\end{tabularx}
\endgroup
\vspace{3pt}
\begin{minipage}{\textwidth}
\fontsize{7.4}{9.2}\selectfont\color{oemuted}
\LBlegend\ Overall averages atomic scores; dimensions are means within each metric group. An em dash denotes an unavailable or ineligible entry.
\end{minipage}
\end{table}

%% file: tables/leaderboard_new/long_sequence_30s.tex
\begin{table}[H]
\centering
\caption{\textbf{Long-sequence world generation (30\,s).} Quantitative comparison of 19 models and variants, each evaluated on 480 instances. Together, the panels report 17 atomic metrics: seven for generative quality (Panel~A), and four for controllability and six for memory (Panel~B). Both panels list models in descending order of the overall score reported in Panel~A.}
\label{tab:leaderboard-long-sequence-30s}
\begingroup
\fontsize{8}{9.6}\selectfont
\setlength{\tabcolsep}{3pt}
\renewcommand{\arraystretch}{1.05}
\arrayrulecolor{oeline}
\begin{tabularx}{\textwidth}{@{}r>{\raggedright\arraybackslash}Xrrrrrrrr@{}}
\toprule
\rowcolor{oeaccent} \multicolumn{2}{l}{\textbf{A\quad Overall and quality}} & \textbf{Overall} & \multicolumn{7}{c}{\textbf{Generative quality} $\uparrow$} \\
\cmidrule(lr){4-10}
\# & Model & $\uparrow$ & Aes. & Img. & Aes.R & Img.R & Smooth & Cont. & Dyn. \\
\midrule
1 & Infinite-\allowbreak World & \LBbest{69.33} & 47.88 & 69.43 & 83.27 & 83.89 & 98.72 & \LBbest{100.00} & 83.92 \\
\rowcolor{tabalt}2 & Echo-\allowbreak WM & \LBsecond{69.14} & \LBsecond{50.49} & \LBbest{74.66} & 87.56 & \LBsecond{87.65} & 98.05 & 91.04 & 93.87 \\
3 & Matrix-Game 2.0 & 68.03 & 46.77 & 62.80 & 83.96 & 67.43 & 97.76 & 92.08 & 95.18 \\
\rowcolor{tabalt}4 & LingBot-\allowbreak World 2.0 & 67.09 & 49.76 & \LBsecond{74.64} & 86.27 & \LBbest{89.85} & 96.18 & 93.75 & 86.53 \\
5 & Alaya-\allowbreak EVOKE-\allowbreak Turbo & 66.44 & \LBbest{50.55} & 71.37 & \LBsecond{88.90} & 85.63 & 98.00 & 95.21 & 94.70 \\
\rowcolor{tabalt}6 & Zing-\allowbreak 0.5 & 66.43 & 49.02 & 69.47 & 86.11 & 79.74 & 98.43 & 97.92 & 87.63 \\
7 & Matrix-Game 3.5 & 66.36 & 48.12 & 67.37 & 85.14 & 73.56 & 98.76 & 97.92 & 76.30 \\
\rowcolor{tabalt}8 & SolarWM-\allowbreak H3 & 65.38 & 49.41 & 73.46 & 84.25 & 84.69 & 97.43 & 98.33 & 72.33 \\
9 & SANA-\allowbreak WM & 65.01 & 47.30 & 68.41 & 80.36 & 65.48 & 98.30 & 96.25 & 81.25 \\
\rowcolor{tabalt}10 & LingBot-\allowbreak World-\allowbreak Fast & 64.53 & 49.40 & 69.52 & 85.89 & 81.46 & 95.90 & 84.58 & \LBsecond{98.51} \\
11 & DreamX-\allowbreak World & 64.01 & 47.10 & 65.19 & 80.86 & 69.09 & 97.45 & \LBsecond{99.79} & \LBbest{99.41} \\
\rowcolor{tabalt}12 & Alaya-\allowbreak EVOKE & 63.78 & 49.88 & 72.68 & 86.96 & 87.22 & 98.64 & 95.83 & 60.79 \\
13 & ABot-\allowbreak World & 62.95 & 44.29 & 57.69 & 81.69 & 62.15 & 97.44 & 96.04 & 95.14 \\
\rowcolor{tabalt}14 & HY-\allowbreak WorldPlay & 62.88 & 48.86 & 69.91 & 85.10 & 79.65 & \LBsecond{98.88} & 94.58 & 67.04 \\
15 & AlayaWorld 1.1 DMD & 62.07 & 50.38 & 72.70 & 87.63 & 85.07 & 98.08 & 96.25 & 53.92 \\
\rowcolor{tabalt}16 & SolarWM & 60.38 & 44.51 & 58.14 & 76.98 & 53.13 & 96.46 & 92.29 & 91.46 \\
17 & AlayaWorld & 59.54 & 50.48 & 72.52 & \LBbest{89.59} & 85.55 & \LBbest{98.93} & 98.54 & 28.89 \\
\rowcolor{tabalt}18 & Astronex-\allowbreak World & 50.29 & 46.17 & 60.45 & 78.12 & 61.35 & 97.81 & 52.08 & 68.96 \\
19 & Matrix-Game 1.0 & 48.13 & 45.51 & 61.41 & 79.97 & 62.20 & 97.41 & 17.50 & 57.98 \\
\bottomrule
\end{tabularx}
\par\vspace{7pt}
\begin{tabularx}{\textwidth}{@{}r>{\raggedright\arraybackslash}Xrrrrrrrrrr@{}}
\toprule
\rowcolor{oeaccent} \multicolumn{2}{l}{\textbf{B\quad Control and memory}} & \multicolumn{4}{c}{\textbf{Controllability} $\uparrow$} & \multicolumn{6}{c}{\textbf{Memory} $\uparrow$} \\
\cmidrule(lr){3-6}\cmidrule(lr){7-12}
\# & Model & Strict & Partial & $s_t$ & $s_r$ & F1 & Gate & Revisit & Closure & Render & Half-life \\
\midrule
1 & Infinite-\allowbreak World & 33.96 & \LBsecond{75.60} & \LBbest{90.51} & 73.31 & 62.86 & 39.38 & 74.05 & 54.21 & 76.63 & 31.02 \\
\rowcolor{tabalt}2 & Echo-\allowbreak WM & 30.02 & 63.54 & 80.25 & 72.75 & 64.38 & \LBsecond{54.37} & 74.50 & 47.50 & 74.36 & 30.45 \\
3 & Matrix-Game 2.0 & \LBbest{71.00} & \LBbest{85.90} & \LBsecond{89.15} & 79.61 & 67.68 & 30.42 & 66.96 & 32.03 & 68.43 & 19.41 \\
\rowcolor{tabalt}4 & LingBot-\allowbreak World 2.0 & 34.00 & 65.88 & 71.12 & 80.10 & 59.90 & 39.79 & 70.52 & 47.02 & 64.24 & 30.94 \\
5 & Alaya-\allowbreak EVOKE-\allowbreak Turbo & 19.62 & 40.17 & 79.61 & 33.45 & 68.79 & \LBbest{60.21} & 75.93 & \LBsecond{54.37} & 81.29 & 31.64 \\
\rowcolor{tabalt}6 & Zing-\allowbreak 0.5 & 28.15 & 58.09 & 74.78 & 63.05 & 61.42 & 24.79 & 78.00 & \LBbest{61.38} & 83.78 & 27.51 \\
7 & Matrix-Game 3.5 & \LBsecond{49.31} & 73.66 & 35.46 & \LBbest{83.01} & 60.59 & 42.29 & \LBsecond{78.74} & 44.05 & 74.92 & \LBbest{38.90} \\
\rowcolor{tabalt}8 & SolarWM-\allowbreak H3 & 24.89 & 57.85 & 71.35 & \LBsecond{80.80} & 58.33 & 34.17 & 76.38 & 42.20 & 74.68 & 30.87 \\
9 & SANA-\allowbreak WM & 26.36 & 59.90 & 86.00 & 75.36 & 64.67 & 40.62 & 74.85 & 33.06 & 72.65 & 34.34 \\
\rowcolor{tabalt}10 & LingBot-\allowbreak World-\allowbreak Fast & 34.16 & 68.36 & 78.62 & 73.20 & 58.31 & 39.17 & 67.13 & 28.53 & 62.27 & 22.07 \\
11 & DreamX-\allowbreak World & 32.76 & 63.74 & 84.02 & 48.34 & 57.95 & 22.08 & 74.63 & 31.49 & \LBbest{89.97} & 24.32 \\
\rowcolor{tabalt}12 & Alaya-\allowbreak EVOKE & 31.78 & 47.42 & 76.85 & 20.95 & \LBsecond{69.69} & 46.46 & 74.17 & 49.50 & 78.54 & \LBsecond{36.87} \\
13 & ABot-\allowbreak World & 34.88 & 67.78 & 88.16 & 65.79 & 56.49 & 29.58 & 74.36 & 24.04 & 63.71 & 30.87 \\
\rowcolor{tabalt}14 & HY-\allowbreak WorldPlay & 27.58 & 44.87 & 84.01 & 48.65 & 63.71 & 29.79 & 76.10 & 40.56 & 82.63 & 26.98 \\
15 & AlayaWorld 1.1 DMD & 25.13 & 47.82 & 80.14 & 43.76 & 61.50 & 26.04 & 77.91 & 52.41 & 76.70 & 19.80 \\
\rowcolor{tabalt}16 & SolarWM & 21.55 & 55.04 & 81.19 & 66.44 & 54.33 & 37.50 & 72.80 & 42.35 & 61.80 & 20.54 \\
17 & AlayaWorld & 18.94 & 36.34 & 66.76 & 29.71 & \LBbest{71.94} & 27.92 & \LBbest{83.07} & 50.08 & \LBsecond{86.17} & 16.72 \\
\rowcolor{tabalt}18 & Astronex-\allowbreak World & 5.63 & 27.41 & 77.64 & 30.91 & 50.85 & 26.25 & 69.43 & 29.49 & 54.30 & 18.16 \\
19 & Matrix-Game 1.0 & 15.78 & 41.23 & 81.18 & 15.77 & 55.41 & 21.46 & 68.14 & 26.53 & 54.01 & 16.70 \\
\bottomrule
\end{tabularx}
\endgroup
\vspace{3pt}
\begin{minipage}{\textwidth}
\fontsize{7.2}{8.8}\selectfont\color{oemuted}
\LBlegend\ Overall is the mean of 17/17 available scores. \textbf{Quality:} Aes./Img., aesthetic/imaging quality; Aes.R/Img.R, aesthetic/imaging retention (published drift scores); Smooth, motion smoothness; Cont., segment continuity; Dyn., dynamic degree. \textbf{Control:} Strict/Partial, strict/partial action accuracy; $s_t/s_r$, normalized translation/rotation trajectory scores. \textbf{Memory:} F1, scene F1; Gate, return pass rate; Revisit, revisit fidelity; Closure, geometric closure; Render, rendering recovery; Half-life, normalized memory half-life (a score, not seconds).
\end{minipage}
\end{table}

%% file: tables/leaderboard_new/long_sequence.tex
\begin{table}[H]
\centering
\caption{\textbf{Long-sequence world generation (60\,s).} Quantitative comparison of 20 models and variants, each evaluated on 480 instances. Together, the panels report 17 atomic metrics: seven for generative quality (Panel~A), and four for controllability and six for memory (Panel~B). Both panels list models in descending order of the overall score reported in Panel~A.}
\label{tab:leaderboard-long-sequence}
\begingroup
\fontsize{8}{9.6}\selectfont
\setlength{\tabcolsep}{3pt}
\renewcommand{\arraystretch}{1.05}
\arrayrulecolor{oeline}
\begin{tabularx}{\textwidth}{@{}r>{\raggedright\arraybackslash}Xrrrrrrrr@{}}
\toprule
\rowcolor{oeaccent} \multicolumn{2}{l}{\textbf{A\quad Overall and quality}} & \textbf{Overall} & \multicolumn{7}{c}{\textbf{Generative quality} $\uparrow$} \\
\cmidrule(lr){4-10}
\# & Model & $\uparrow$ & Aes. & Img. & Aes.R & Img.R & Smooth & Cont. & Dyn. \\
\midrule
1 & Matrix-Game 3.0 & \LBbest{72.31} & 49.29 & 73.87 & \LBbest{90.52} & \LBsecond{89.05} & 95.87 & 74.79 & \LBsecond{96.36} \\
\rowcolor{tabalt}2 & Infinite-\allowbreak World & \LBsecond{68.70} & 46.51 & 68.00 & 83.82 & 80.72 & 98.65 & \LBbest{99.58} & 84.03 \\
3 & Matrix-Game 2.0 & 68.14 & 46.35 & 63.41 & 85.24 & 67.96 & 97.66 & 90.00 & 96.18 \\
\rowcolor{tabalt}4 & Echo-\allowbreak WM & 67.82 & \LBbest{50.65} & \LBsecond{74.87} & 88.13 & 86.28 & 98.08 & 88.33 & 95.19 \\
5 & Alaya-\allowbreak EVOKE-\allowbreak Turbo & 63.69 & 49.70 & 71.12 & \LBsecond{88.69} & 83.85 & 98.00 & 84.79 & 84.36 \\
\rowcolor{tabalt}6 & Zing-\allowbreak 0.5 & 63.62 & 47.46 & 64.60 & 83.18 & 66.50 & 98.59 & 96.88 & 85.03 \\
7 & DreamX-\allowbreak World & 63.20 & 45.88 & 63.48 & 81.26 & 65.87 & 97.39 & 97.50 & \LBbest{99.74} \\
\rowcolor{tabalt}8 & ABot-\allowbreak World & 63.09 & 43.26 & 54.96 & 82.58 & 58.55 & 97.56 & 92.29 & 94.09 \\
9 & Matrix-Game 3.5 & 62.89 & 48.26 & 69.06 & 85.01 & 76.10 & \LBbest{99.00} & \LBsecond{97.92} & 61.39 \\
\rowcolor{tabalt}10 & LingBot-\allowbreak World 2.0 & 61.42 & 49.54 & \LBbest{75.37} & 85.72 & \LBbest{89.16} & 97.10 & 87.92 & 56.68 \\
11 & LingBot-\allowbreak World-\allowbreak Fast & 60.84 & 49.21 & 69.85 & 86.05 & 78.90 & 96.41 & 60.00 & 91.24 \\
\rowcolor{tabalt}12 & Alaya-\allowbreak EVOKE & 60.67 & 48.98 & 72.67 & 86.64 & 84.81 & 98.62 & 93.54 & 47.77 \\
13 & SolarWM-\allowbreak H3 & 60.54 & 48.80 & 74.29 & 82.44 & 84.00 & 97.10 & 95.00 & 55.54 \\
\rowcolor{tabalt}14 & SANA-\allowbreak WM & 60.40 & 48.14 & 69.98 & 82.46 & 73.97 & 98.73 & 85.62 & 70.83 \\
15 & AlayaWorld 1.1 DMD & 59.09 & 49.76 & 73.13 & 86.38 & 83.32 & 98.01 & 94.58 & 48.55 \\
\rowcolor{tabalt}16 & HY-\allowbreak WorldPlay & 58.00 & 48.30 & 69.26 & 83.32 & 73.83 & \LBsecond{98.77} & 87.71 & 45.46 \\
17 & SolarWM & 57.15 & 42.92 & 50.95 & 74.01 & 41.47 & 97.19 & 88.96 & 83.26 \\
\rowcolor{tabalt}18 & AlayaWorld & 54.56 & \LBsecond{49.80} & 73.56 & 86.92 & 82.56 & 98.69 & 89.17 & 11.55 \\
19 & Astronex-\allowbreak World & 48.77 & 44.28 & 57.66 & 77.12 & 58.57 & 97.42 & 33.75 & 58.95 \\
\rowcolor{tabalt}20 & Matrix-Game 1.0 & 47.60 & 44.30 & 59.49 & 81.37 & 59.17 & 97.19 & 2.29 & 59.54 \\
\bottomrule
\end{tabularx}
\par\vspace{7pt}
\begin{tabularx}{\textwidth}{@{}r>{\raggedright\arraybackslash}Xrrrrrrrrrr@{}}
\toprule
\rowcolor{oeaccent} \multicolumn{2}{l}{\textbf{B\quad Control and memory}} & \multicolumn{4}{c}{\textbf{Controllability} $\uparrow$} & \multicolumn{6}{c}{\textbf{Memory} $\uparrow$} \\
\cmidrule(lr){3-6}\cmidrule(lr){7-12}
\# & Model & Strict & Partial & $s_t$ & $s_r$ & F1 & Gate & Revisit & Closure & Render & Half-life \\
\midrule
1 & Matrix-Game 3.0 & \LBsecond{64.15} & \LBbest{83.26} & \LBsecond{93.52} & 74.65 & 66.32 & \LBbest{74.58} & 69.82 & 23.70 & 60.21 & \LBsecond{49.23} \\
\rowcolor{tabalt}2 & Infinite-\allowbreak World & 31.96 & 73.32 & \LBbest{94.18} & 73.89 & 57.92 & 64.38 & 68.93 & 30.37 & 71.67 & 39.89 \\
3 & Matrix-Game 2.0 & \LBbest{66.11} & \LBsecond{82.21} & 91.15 & \LBbest{76.51} & \LBbest{75.00} & 48.33 & 62.88 & 20.64 & 59.98 & 28.70 \\
\rowcolor{tabalt}4 & Echo-\allowbreak WM & 32.63 & 66.61 & 83.41 & \LBsecond{74.91} & \LBsecond{68.31} & 51.25 & 68.29 & 28.70 & 62.80 & 34.50 \\
5 & Alaya-\allowbreak EVOKE-\allowbreak Turbo & 19.36 & 35.97 & 76.62 & 24.19 & 66.31 & \LBsecond{66.04} & 70.39 & 40.42 & 72.86 & \LBbest{50.01} \\
\rowcolor{tabalt}6 & Zing-\allowbreak 0.5 & 27.80 & 57.13 & 77.16 & 62.03 & 54.82 & 22.08 & 75.27 & \LBbest{52.91} & 78.18 & 31.83 \\
7 & DreamX-\allowbreak World & 30.64 & 64.19 & 90.69 & 47.75 & 58.51 & 19.79 & 72.50 & 27.51 & \LBbest{88.75} & 22.95 \\
\rowcolor{tabalt}8 & ABot-\allowbreak World & 31.21 & 61.37 & 89.95 & 60.47 & 52.83 & 50.42 & 74.60 & 25.01 & 61.64 & 41.78 \\
9 & Matrix-Game 3.5 & 40.85 & 53.87 & 37.82 & 60.61 & 60.39 & 33.54 & 77.84 & 47.53 & 76.58 & 43.28 \\
\rowcolor{tabalt}10 & LingBot-\allowbreak World 2.0 & 29.28 & 50.24 & 76.70 & 47.05 & 61.26 & 22.29 & 70.19 & 49.72 & 67.49 & 28.48 \\
11 & LingBot-\allowbreak World-\allowbreak Fast & 31.12 & 62.93 & 89.04 & 51.54 & 53.85 & 21.88 & 68.08 & 34.07 & 61.04 & 29.06 \\
\rowcolor{tabalt}12 & Alaya-\allowbreak EVOKE & 30.12 & 43.25 & 75.56 & 7.00 & 67.76 & 32.29 & 74.58 & 46.14 & 78.09 & 43.53 \\
13 & SolarWM-\allowbreak H3 & 18.27 & 43.17 & 66.37 & 54.78 & 61.52 & 22.29 & 75.04 & 41.26 & 74.03 & 35.20 \\
\rowcolor{tabalt}14 & SANA-\allowbreak WM & 22.96 & 48.67 & 86.43 & 45.26 & 60.93 & 21.88 & 72.57 & 30.39 & 71.84 & 36.12 \\
15 & AlayaWorld 1.1 DMD & 20.65 & 41.98 & 78.03 & 31.26 & 56.73 & 13.33 & \LBsecond{77.87} & \LBsecond{51.50} & 74.60 & 24.83 \\
\rowcolor{tabalt}16 & HY-\allowbreak WorldPlay & 18.74 & 32.68 & 84.55 & 34.69 & 62.56 & 30.63 & 73.35 & 31.80 & 75.20 & 35.13 \\
17 & SolarWM & 15.96 & 42.02 & 77.01 & 51.08 & 53.57 & 38.33 & 75.00 & 42.62 & 61.31 & 35.94 \\
\rowcolor{tabalt}18 & AlayaWorld & 18.35 & 29.53 & 64.07 & 6.38 & 65.30 & 28.13 & \LBbest{79.38} & 43.96 & \LBsecond{80.53} & 19.70 \\
19 & Astronex-\allowbreak World & 5.09 & 24.08 & 75.71 & 30.61 & 52.21 & 43.75 & 69.82 & 22.14 & 43.85 & 34.17 \\
\rowcolor{tabalt}20 & Matrix-Game 1.0 & 15.17 & 43.01 & 89.55 & 22.94 & 50.52 & 29.79 & 64.18 & 19.45 & 42.95 & 28.34 \\
\bottomrule
\end{tabularx}
\endgroup
\vspace{3pt}
\begin{minipage}{\textwidth}
\fontsize{7.2}{8.8}\selectfont\color{oemuted}
\LBlegend\ Overall is the mean of 17/17 available scores. \textbf{Quality:} Aes./Img., aesthetic/imaging quality; Aes.R/Img.R, aesthetic/imaging retention (published drift scores); Smooth, motion smoothness; Cont., segment continuity; Dyn., dynamic degree. \textbf{Control:} Strict/Partial, strict/partial action accuracy; $s_t/s_r$, normalized translation/rotation trajectory scores. \textbf{Memory:} F1, scene F1; Gate, return pass rate; Revisit, revisit fidelity; Closure, geometric closure; Render, rendering recovery; Half-life, normalized memory half-life (a score, not seconds).
\end{minipage}
\end{table}

%% file: sections/Conclusion.tex
\section{Conclusion}
\label{sec:conclusion}
We introduced \textbf{WorldAtlas}, a unified benchmark that evaluates world generation by probing how a generated world responds to prescribed viewpoint changes, temporal evolution, and interventions. By casting video, 3D, 4D, and interactive systems into a common next-state protocol over 10,000 curated assets with validated metrics, WorldAtlas reports generative quality, spatiotemporal consistency, physical plausibility, and controllability as distinct capabilities, while long-sequence revisitation tests whether a model remembers the world it has created. Across 44 models/variants and 113 leaderboard runs, a central finding emerges: visual fidelity is a poor proxy for world coherence. Visually strong outputs may lose scene identity under camera motion, exhibit implausible dynamics or temporal scale, drift from commanded actions over extended rollouts, or fail to recover a previously visited scene. These failures suggest that current systems are far better at rendering plausible observations than at maintaining an underlying world state. Photorealism attests to appearance, not to a world that persists, evolves coherently, and responds reliably to control. Progress should therefore be assessed on complete trajectories that jointly demonstrate faithful action execution, scene preservation, plausible evolution, and successful revisitation, rather than on isolated frames. Ultimately, the step from world generation to world intelligence is defined not by what a model can render, but by what it can sustain: a world that persists across observation, evolves under consistent laws, and answers to action. WorldAtlas provides the unified, large-scale yardstick for measuring that step.

%% file: sections/appendix.tex
\section{Appendix}
\label{sec:appendix}

\subsection{Author Contributions}
\label{app:author-contributions}
\newcommand{\contribrole}[1]{%
    \textcolor{oeredark}{\textbf{#1}}%
}

\begin{itemize}[leftmargin=*, itemsep=0.5\baselineskip]

    \item \textbf{OpenEnvision Team}:
    \contribrole{Project Team.}

    \item \textbf{Juanxi Tian (NTU \& OpenEnvision)}:
    \contribrole{Project Leader \& Core Contributor.}
    Leads the project; designs the evaluation protocol and evaluation suite, builds WorldAtlas, and writes the technical report.

    \item \textbf{Jiadong Hou (NTU \& OpenEnvision)}:
    \contribrole{Core Contributor.}
    Co-develops WorldAtlas and coordinates benchmark and leaderboard updates.

    \item \textbf{Xin Lin (UCSD \& OpenEnvision)}:
    \contribrole{Contributor.}
    Reviews and helps refine the evaluation; co-oversees evaluation data quality and result analysis.

    \item \textbf{Baiang Li (Princeton \& OpenEnvision)}:
    \contribrole{Contributor.}
    Reviews and helps refine the evaluation; co-oversees evaluation data quality and result analysis.

    \item \textbf{Boxue Yang (NTU \& OpenEnvision)}:
    \contribrole{Contributor.}
    Tests the evaluation pipelines and supports community outreach.

    \item \textbf{Hanqing Wang (OpenEnvision)}:
    \contribrole{Contributor.}
    Tests the evaluation pipelines and supports community outreach.

    \item \textbf{Zhenhao Zhang (OpenEnvision)}:
    \contribrole{Contributor.}
    Tests the evaluation pipelines and supports community outreach.

    \item \textbf{Haitian Zheng (Adobe)}:
    \contribrole{Advisor.}
    Advises on the design and development of WorldAtlas.

    \item \textbf{Zhifei Zhang (Adobe)}:
    \contribrole{Advisor.}
    Advises on the design and development of WorldAtlas.

    \item \textbf{Truong Nguyen (UCSD)}:
    \contribrole{Advisor.}
    Advises on the technical report.

    \item \textbf{Jianfei Yang (NTU)}:
    \contribrole{Advisor.}
    Advises on the technical report.

    \item \textbf{Yeying Jin (NUS)}:
    \contribrole{Advisor.}
    Advises on the technical report.

    \item \textbf{Ming-Hsuan Yang (UC Merced)}:
    \contribrole{Advisor.}
    Advises on the design and development of WorldAtlas.

    \item \textbf{Felix Heide (Princeton)}:
    \contribrole{Project Supervisor.}
    Supervises the project and guides the technical report.

    \item \textbf{Wei Xiong (Nvidia)}:
    \contribrole{Project Supervisor.}
    Supervises the project and guides the technical report.

    \item \textbf{Enze Xie (Nvidia)}:
    \contribrole{Project Supervisor.}
    Supervises the project and guides the technical report.

    \item \textbf{Wanhua Li (NTU)}:
    \contribrole{Project Supervisor.}
   Supervises the project and guides the technical report.

\end{itemize}

\clearpage

\subsection{Additional Details on World Specification}
\label{app:world-spec}
WorldAtlas treats every evaluated system, whatever its internal representation, as a generator of a 4D world that can be observed as video. Comparing such systems therefore requires two mappings. Following WorldScore~\citep[App.~A]{duan2025worldscore}, on the input side the pre-processing function $w_{\mathrm{proc}}^{(m)}$ introduced in Section~\ref{subsec:arena_tasks} encodes a shared world specification $\omega_i=(\mathcal{C}_i,\mathcal{N}_i,\mathcal{L}_i)$ into the native interface of system $m$. On the output side, the generated world is observed as a video in a shared observation space. Systems differ in whether they accept images, text, camera parameters, or actions, and in the conventions they adopt for each. The function $w_{\mathrm{proc}}^{(m)}$ changes only how a specification is encoded, never what it requires, so that systems are compared on the worlds they produce rather than on the interfaces or representations they use. A substituted channel, however, can convey less than the native one: a textual camera description, for instance, cannot specify magnitude and timing as precisely as a pose sequence. Every substitution is therefore recorded, and results obtained under proxy conditioning reflect interface limitations as well as generation capability.

\begin{figure}[H]
    \centering
    \includegraphics[width=0.81\linewidth]{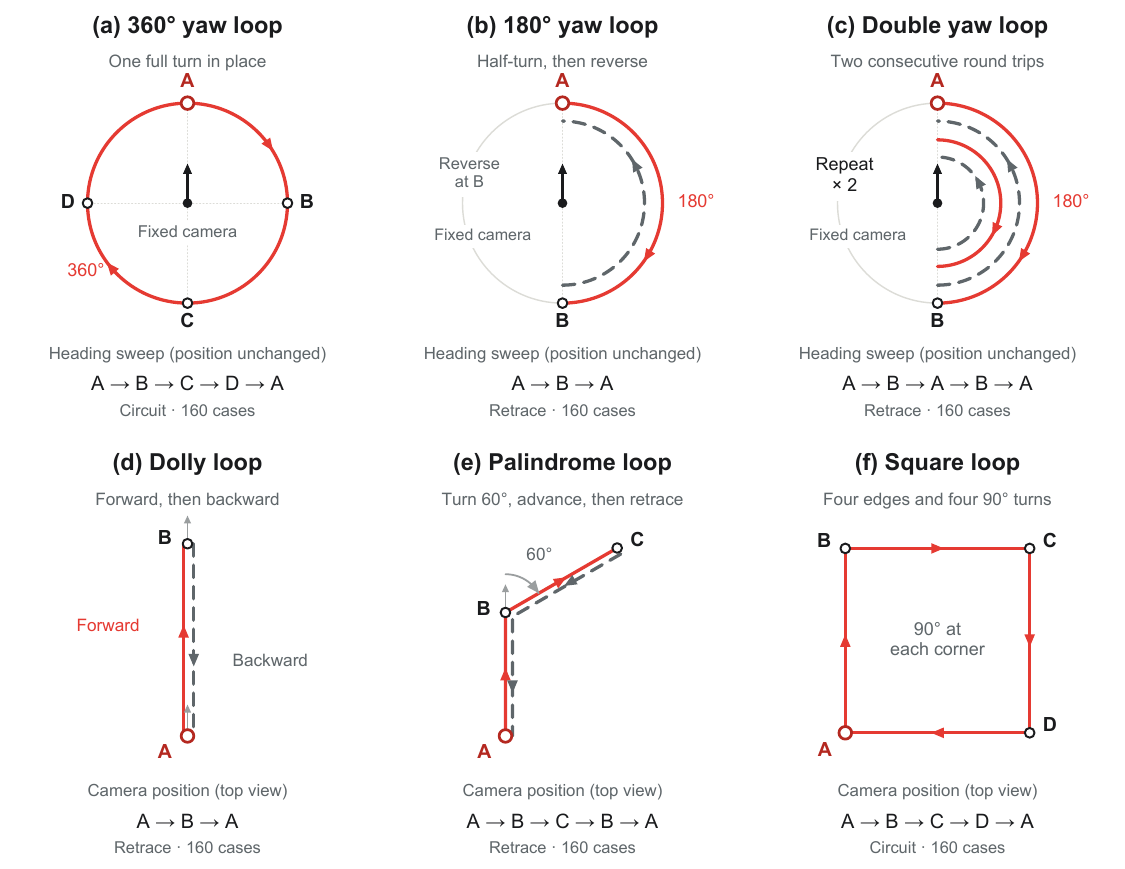}
    \caption{\textbf{Closed-loop camera trajectories.} Panels~(a)--(c) show yaw rotations in place; panels~(d)--(f) show camera positions in top view. Each prescribed loop returns to the initial viewpoint to assess scene memory.}
    \label{fig:motion_loops}
\end{figure}

\begin{itemize}[leftmargin=*, itemsep=2pt, topsep=2pt]
    \item \textbf{Current observation $\mathcal{C}_i$.}
    The image $I_i$ fixes the reference appearance, entity configuration, and visual style of the world, and serves both as the conditioning input and as the anchor against which appearance consistency is assessed. It is center-cropped to each system's native aspect ratio and then resized to its native resolution, which avoids the anisotropic stretching that would distort scene geometry. Systems with image input receive $I_i$ directly; systems without image input receive $P_i$ as a textual surrogate, and this substitution is recorded. For video-derived instances, $I_i$ is the initial frame of the source clip, while the clip itself is withheld from all systems and used only by the evaluator.

    \item \textbf{Layout and control $\mathcal{L}_i$.}
    The camera trajectory $\mathcal{T}_i$ is encoded according to each system's camera interface. Systems with explicit camera input receive a transformed trajectory $\mathcal{T}_i^{(m)}$ that matches their coordinate convention, pose parameterization, intrinsics, and number of output frames; systems driven by navigation actions receive the action sequence that realizes the same camera movement; and systems with neither input receive the textual description $Y_i$. All Image Dynamic tasks specify a fixed camera pose throughout the rollout so that in-scene change can be separated from camera motion, whereas in the closed-loop memory protocol $\mathcal{T}_i$ follows a closed path that returns to the initial viewpoint (Figure~\ref{fig:motion_loops}). When $\mathcal{U}_i\neq\varnothing$, the specified event is passed through the system's native object or action control where available and is otherwise expressed as a textual instruction. Every such substitution is recorded, so that results obtained under proxy conditioning remain distinguishable from those obtained under native control.

    \item \textbf{Next-state prompt $\mathcal{N}_i$.}
    The prompt specifies the requested content or transition. Static-world prompts describe the spatially coherent continuation and any newly revealed entities, whereas dynamic-world prompts describe the expected motion or state change and, for event-conditioned instances, the intended consequence of the event. Systems with explicit camera or action input receive $\mathcal{N}_i$ unchanged, which avoids redundant camera text; for text-only systems, $Y_i$ and any textual proxy for $\mathcal{U}_i$ are appended to $\mathcal{N}_i$ without repeating camera instructions it already contains.

    \item \textbf{Output video $V_i^{(m)}$.}
    Video generators return their native output, whereas systems with explicit 3D or 4D representations are rendered along $\mathcal{T}_i^{(m)}$. All systems are thus evaluated on what is observed along the specified trajectory rather than on the completeness of any underlying representation. Each output retains its native resolution and frame rate, and each metric applies the preprocessing given in its definition (Section~\ref{subsec:arena_eval}).
\end{itemize}

\subsection{Additional Details on Dataset Curation}
\label{app:dataset-curation}
\input{tables/leaderboard_new/source_datasets}

\input{tables/leaderboard_new/dataset_statistics}
This section describes the procedures for filtering candidate images and videos, generating their stylized counterparts, and curating next-state prompts. All filtering thresholds, sampling rules, and generation settings are fixed before model evaluation and documented for reproducibility.

\subsubsection{Source Collection and Filtering}
\label{app:filtering}
Candidate images and videos come from the scene datasets and collection channels summarized in Table~\ref{tab:worldatlas-source-datasets}. Beyond the academic datasets, we supplement the candidate pools via the official APIs of three stock-media platforms in compliance with their respective terms of use and rate limits: Unsplash~\citep{unsplash_api} for high-resolution editorial, landscape, and portrait photography (retaining photographer attribution metadata); Pexels~\citep{pexels_api} for real-world photographs and continuous video clips; and Pixabay~\citep{pixabay_api} for multi-resolution photographs alongside illustrations and vector artwork. All candidates then pass the screening below.

\textbf{Image filtering.}
Candidate images span indoor and outdoor environments, varied scene compositions, and multiple visual domains. Following WorldScore~\citep{duan2025worldscore}, each candidate passes an automatic screening stage followed by manual review. In the automatic stage, CLIP-IQA~\citep{wang2023clipiqa} and CLIP Aesthetic scores~\citep{laion2022aesthetic} remove images with severe perceptual degradation or low aesthetic appeal, and a fixed brightness threshold excludes substantially underexposed images. Perspective Fields~\citep{jin2023perspectivefields} estimates camera roll, pitch, and field of view; images with extreme roll or pitch or an excessively narrow field of view are discarded, as they provide insufficient spatial context for scene extension and camera-control evaluation. CLIP-similarity-based deduplication~\citep{radford2021clip} removes near-duplicate images and, for sequential sources, frames with substantial visual overlap. In the manual stage, reviewers exclude images with corrupted content, ambiguous composition, task-infeasible initial states, or descriptions not grounded in the visible content, as well as images incompatible with the intended next state or controls, while preserving intentional stylization and valid viewpoint variation.

\textbf{Video filtering.}
Candidate videos serve two roles: their initial frames become observed images, and the full clips become evaluator-side references. Screening therefore operates at both the frame and the clip level. Clips with decoding failures are removed, and cascaded shot detection segments the remaining videos at cuts and fades so that each clip depicts a single continuous shot. The image-level quality, exposure, and viewpoint criteria are applied to representative frames, in particular to the initial frame. At the clip level, LAION Aesthetics~\citep{laion2022aesthetic} and DOVER-Technical~\citep{wu2023dover} assess aesthetic and technical quality, adjacent-frame CLIP similarity flags abrupt content changes, and UniMatch optical flow~\citep{xu2023unimatch} measures motion magnitude, which is interpreted relative to the task so that valid static contexts, subtle motion, and rapid dynamics are all retained. Text-region detection flags intrusive overlays, and visual-similarity screening removes clips with excessive intra-clip redundancy or substantial overlap with other segments of the same source. Reviewers then inspect residual temporal artifacts, verify that the task-relevant entities and initial state are observable in the initial frame, and check consistency with the descriptions, controls, and reference annotations.

\textbf{Balancing and annotation.}
Curation targets coverage across source modality, scene category, visual domain, and task regime; the retained counts in Table~\ref{tab:worldatlas-dataset-statistics} are not exactly balanced. Each observation is assigned a verified description $P_i$, and its task-relevant annotations are stored as evaluator-side references that are never provided to the evaluated systems.

\subsubsection{Stylized Image and Video Generation}
\label{app:stylization}
Stylized counterparts of filtered photorealistic instances test robustness to appearance variation while holding scene content and task semantics fixed. We use the seven visual styles cataloged in WorldScore~\citep[App.~B.2]{duan2025worldscore} for both images and videos. The set includes anime, cyberpunk, Chinese ink painting, ukiyo-e, impressionism, post-impressionism, and Minecraft.

\textbf{Stylized image generation.}
For each selected image, a style is sampled, and its directive is appended to the verified description $P_i$. GPT Image~2.6~\citep{openai2026images26} produces the candidate from this prompt, which retains the task-relevant entities, attributes, and spatial relationships while specifying the target appearance. Each candidate is compared with its photorealistic source and retained only if it preserves salient entity identities and counts, spatial layout, scene geometry, object states, and task-relevant relations. Candidates exhibiting semantic drift, entity insertion or removal, viewpoint inconsistency, or geometric or state alteration are discarded.

\textbf{Stylized video generation.}
Stylized clips are produced by source-conditioned video-to-video generation, with a single sampled style applied throughout each clip. The source clip supplies structural and temporal guidance, and the style-augmented description specifies the target appearance. In addition to the image-level preservation criteria, each candidate must preserve inter-frame correspondence, entity identity, spatial structure, camera motion, object trajectories and motion directions, event order, interaction semantics, and the persistence of state changes. Clips exhibiting temporal flicker, inconsistent stylization, motion distortion, spatiotemporal drift, or discontinuous event evolution are discarded. The initial frame of an accepted clip serves as the stylized observed image, and the clip itself serves as the stylized reference. For both modalities, descriptions are re-verified against the stylized outputs, and the source's next-state prompt, controls, and reference annotations are transferred only after the preservation checks succeed. The sampled style and generation provenance are recorded, linking each stylized instance to its source for paired comparison. Because the retained photorealistic and stylized counts differ, pairing is defined by these source links rather than by row order or category membership.

\subsubsection{Next-State Prompt Curation}
\label{app:prompt-curation}
Next-state prompts are generated autoregressively within each world sequence by a multimodal large language model, following the formulation in the main text. At step $k$, the model receives the instruction $\mathcal{J}_{i_k}$, the observed image $I_{i_k}$, the history $\mathcal{H}_{i_k}$ of the verified description and all previously accepted prompts, and the layout and control $\mathcal{L}_{i_k}$, and returns a candidate prompt $\widetilde{\mathcal{N}}_{i_k}$ with an entity list $\widetilde{\mathcal{E}}_{i_k}$. The instruction requests a concise description of the next scene or state transition that does not restate content already established in the history, together with its salient entities: one to three newly revealed entities for spatial continuation, or the entities involved in the motion or event for dynamic tasks. Conditioning on $\mathcal{L}_{i_k}$ ensures that the candidate describes content reachable under the specified camera trajectory and, when $\mathcal{U}_{i_k}\neq\varnothing$, the intended consequence of the specified event. Reviewers verify that each candidate is compatible with the observation, earlier prompts, established scene structure and identities, visual style, and controls, and, for video-derived instances, with the evolution recorded in the reference clip. An accepted candidate becomes $\mathcal{N}_{i_k}$ and enters the history for the next step, and its verified entity list $\mathcal{E}_{i_k}$ is stored as an evaluator-side reference; rejected candidates are discarded. For intra-scene layouts, which re-observe the current scene, $\mathcal{N}_i$ is set to $P_i$, and the entity annotations are re-verified against it. Prompts are curated on photorealistic instances and transferred to their stylized counterparts as described above (see Figure~\ref{fig:next-state-prompt-examples} for static and dynamic examples).

\subsubsection{Dataset Cases}
\label{app:dataset-cases}
\begin{figure}[H]
    \centering
    \includegraphics[width=\linewidth]{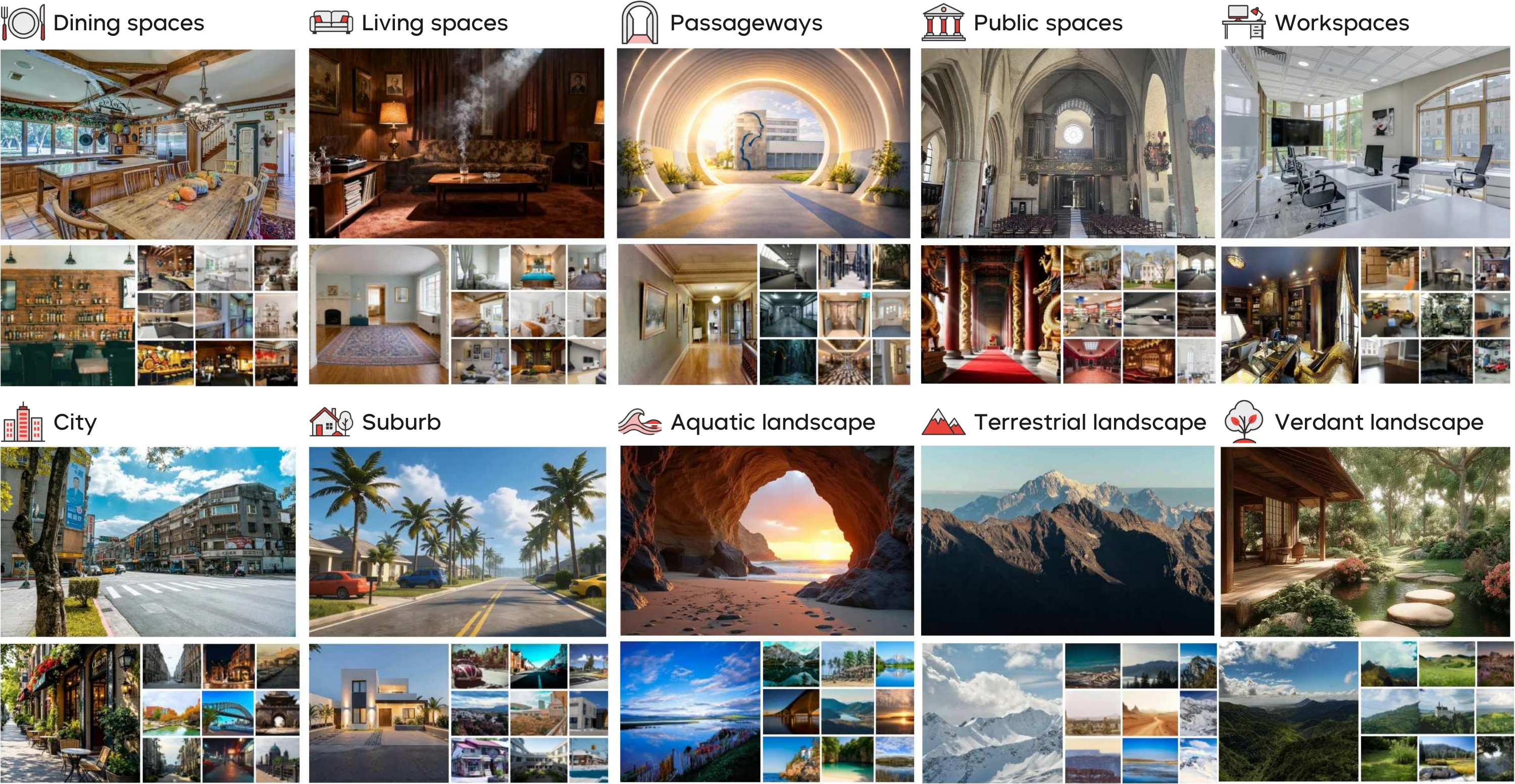}
    \caption{\textbf{Static-world images.}
    Representative images depicting static indoor and outdoor scenes in a photorealistic visual style.}
    \label{fig:static-world-images}
\end{figure}

\begin{figure}[H]
    \centering
    \includegraphics[width=\linewidth]{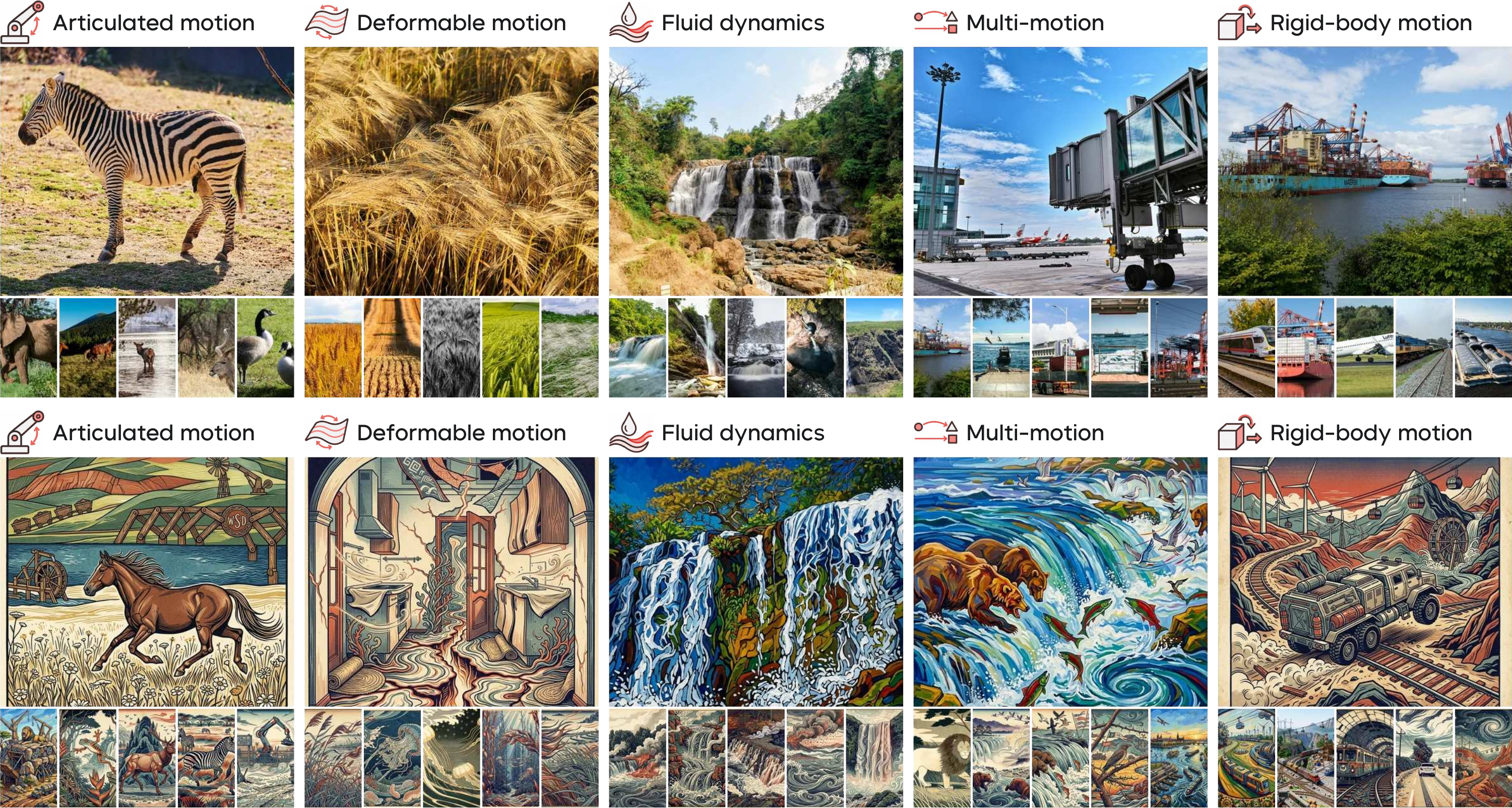}
    \caption{\textbf{Dynamic-world images.}
    Photorealistic (top) and stylized (bottom) examples across five motion categories.}
    \label{fig:dynamic-world-images}
\end{figure}

\begin{figure}[H]
    \centering
    \includegraphics[width=\linewidth]{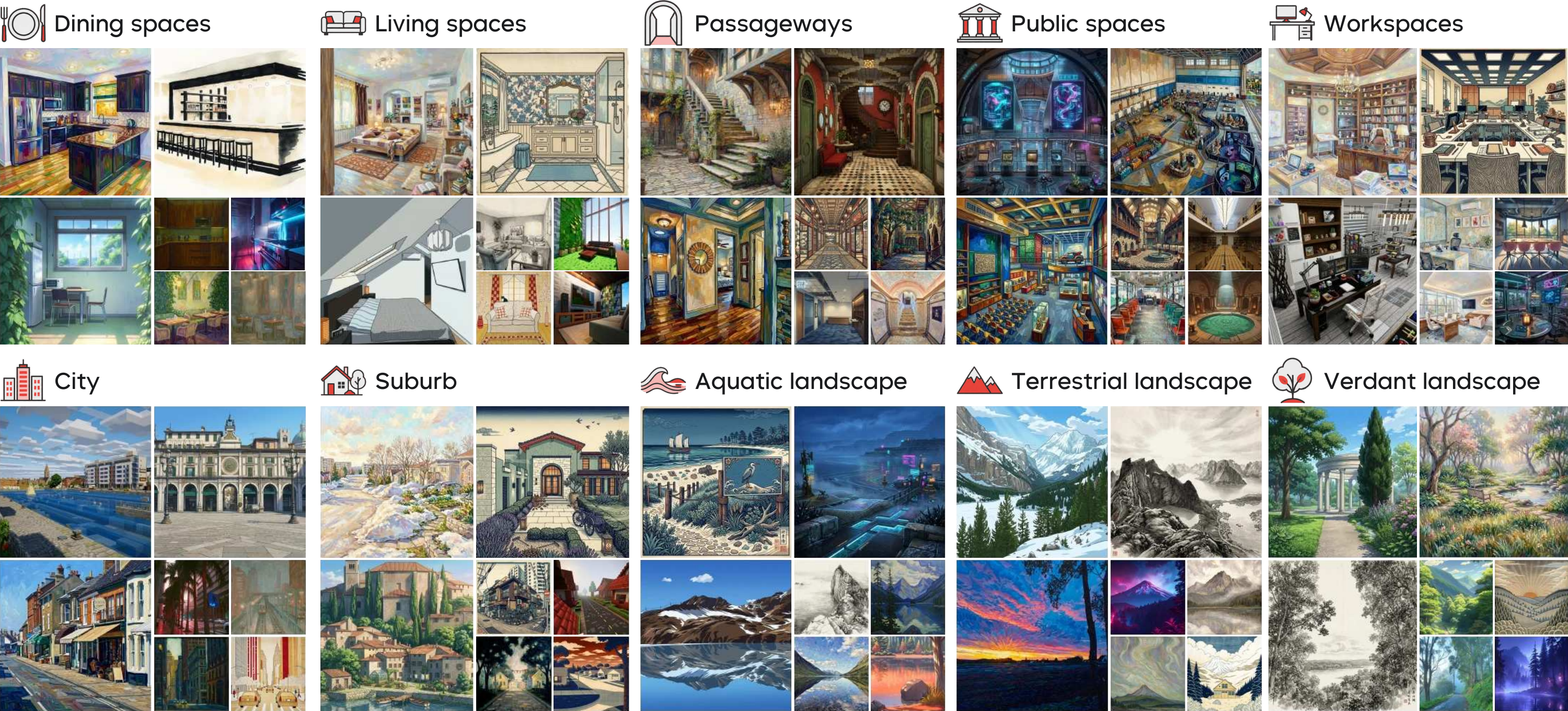}
    \caption{\textbf{Stylized static-world images.}
    Indoor and outdoor examples across ten scene categories.}
    \label{fig:stylized-static-world-images}
\end{figure}

\begin{figure}[H]
    \centering
    \includegraphics[width=\linewidth]{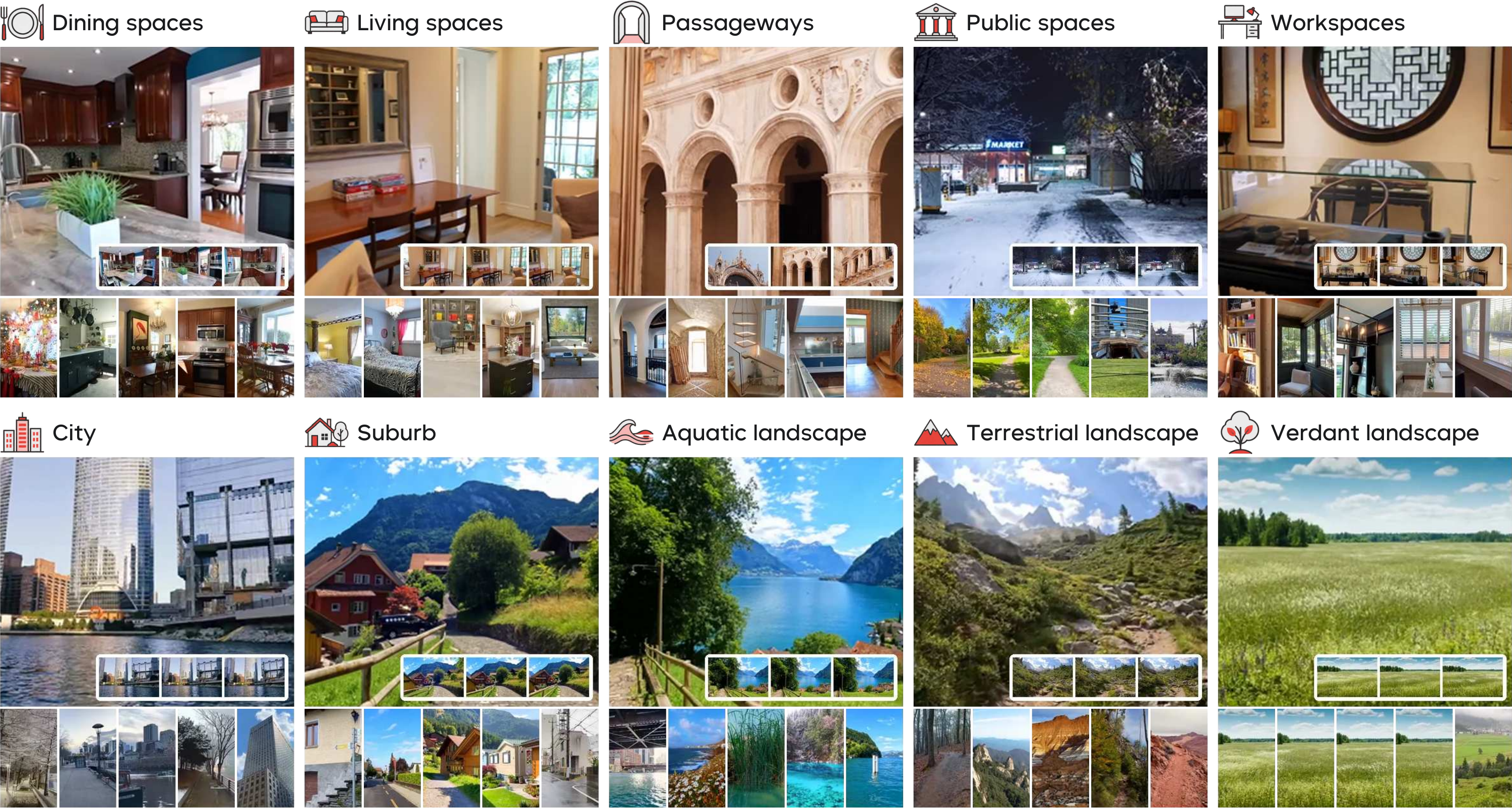}
    \caption{\textbf{Photorealistic static-world reference videos.}
Indoor and outdoor examples across ten scene categories. Insets show sampled frames.}

    \label{fig:photorealistic-static-world-videos}
\end{figure}

\begin{figure}[H]
    \centering
    \includegraphics[width=\linewidth]{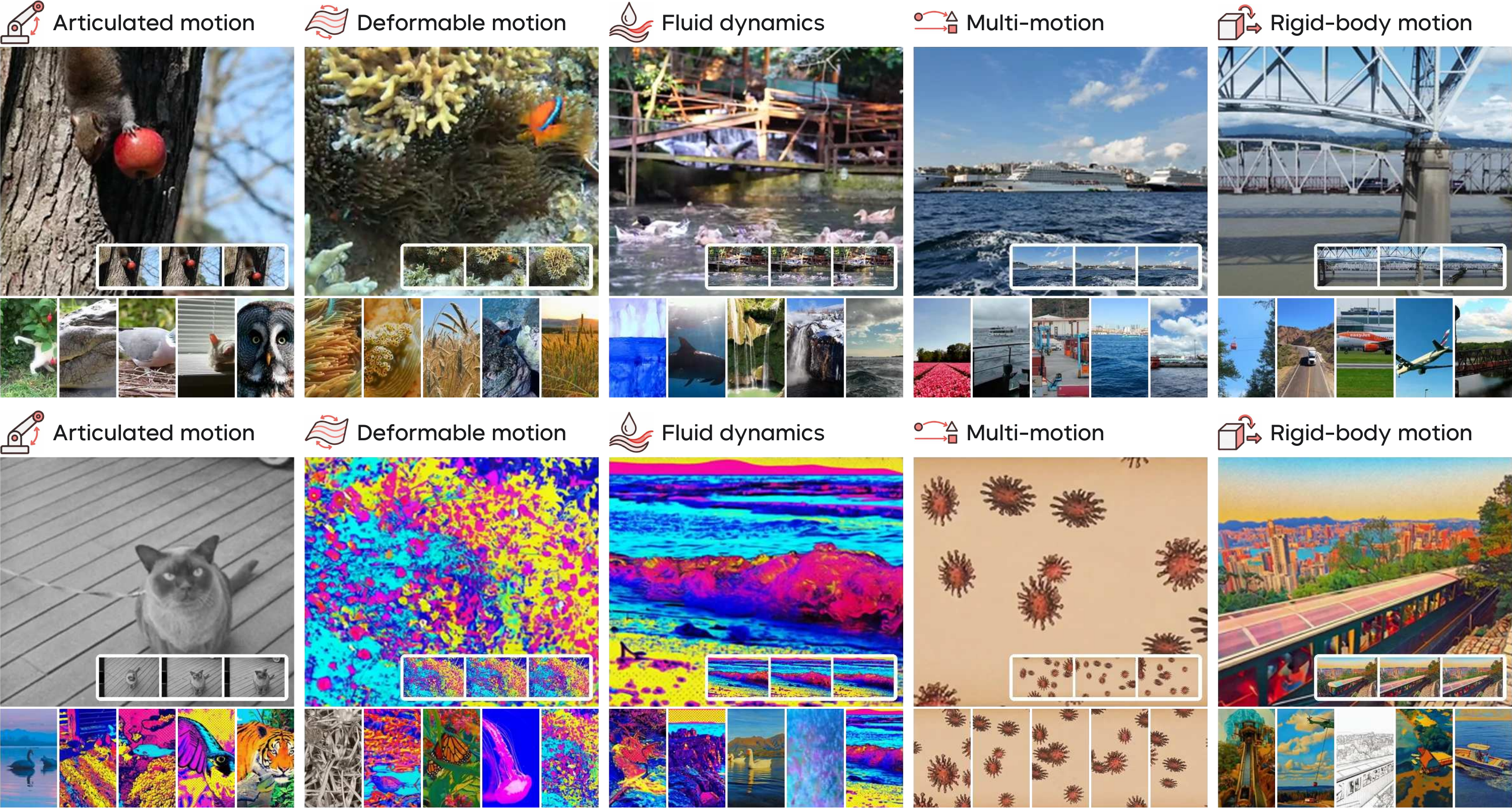}
    \caption{\textbf{Dynamic-world reference videos.}
Photorealistic (top) and stylized (bottom) examples across five motion categories. Insets show sampled frames.}

    \label{fig:photorealistic-dynamic-world-videos}
\end{figure}

\begin{figure}[H]
    \centering
    \includegraphics[width=\linewidth]{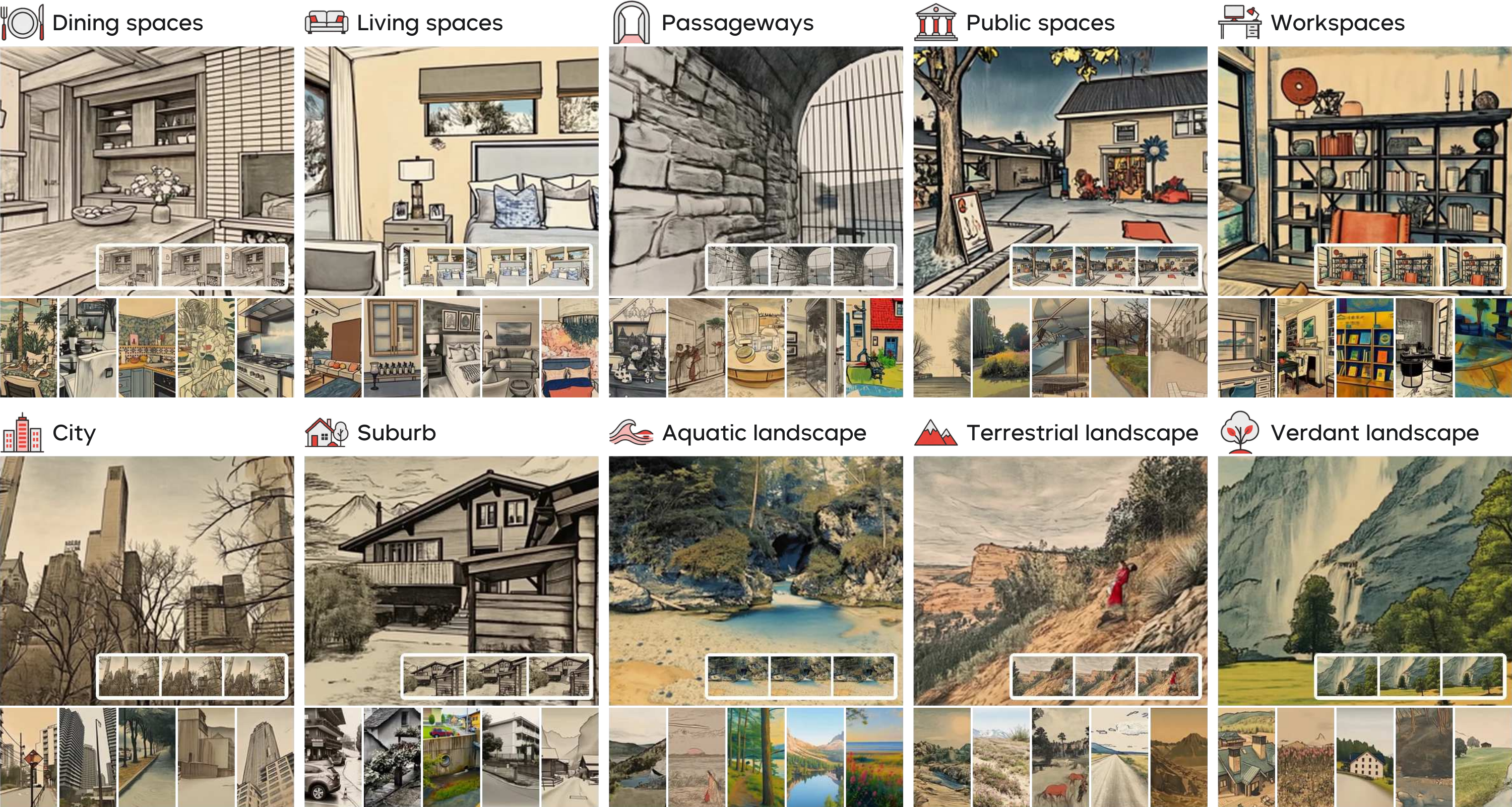}
    \caption{\textbf{Stylized static-world reference videos.}
Indoor and outdoor examples across ten scene categories. Insets show sampled frames.}
    \label{fig:stylized-static-dynamic-world-videos}
\end{figure}

\begin{figure}[H]
    \centering
    \includegraphics[width=0.80\linewidth]{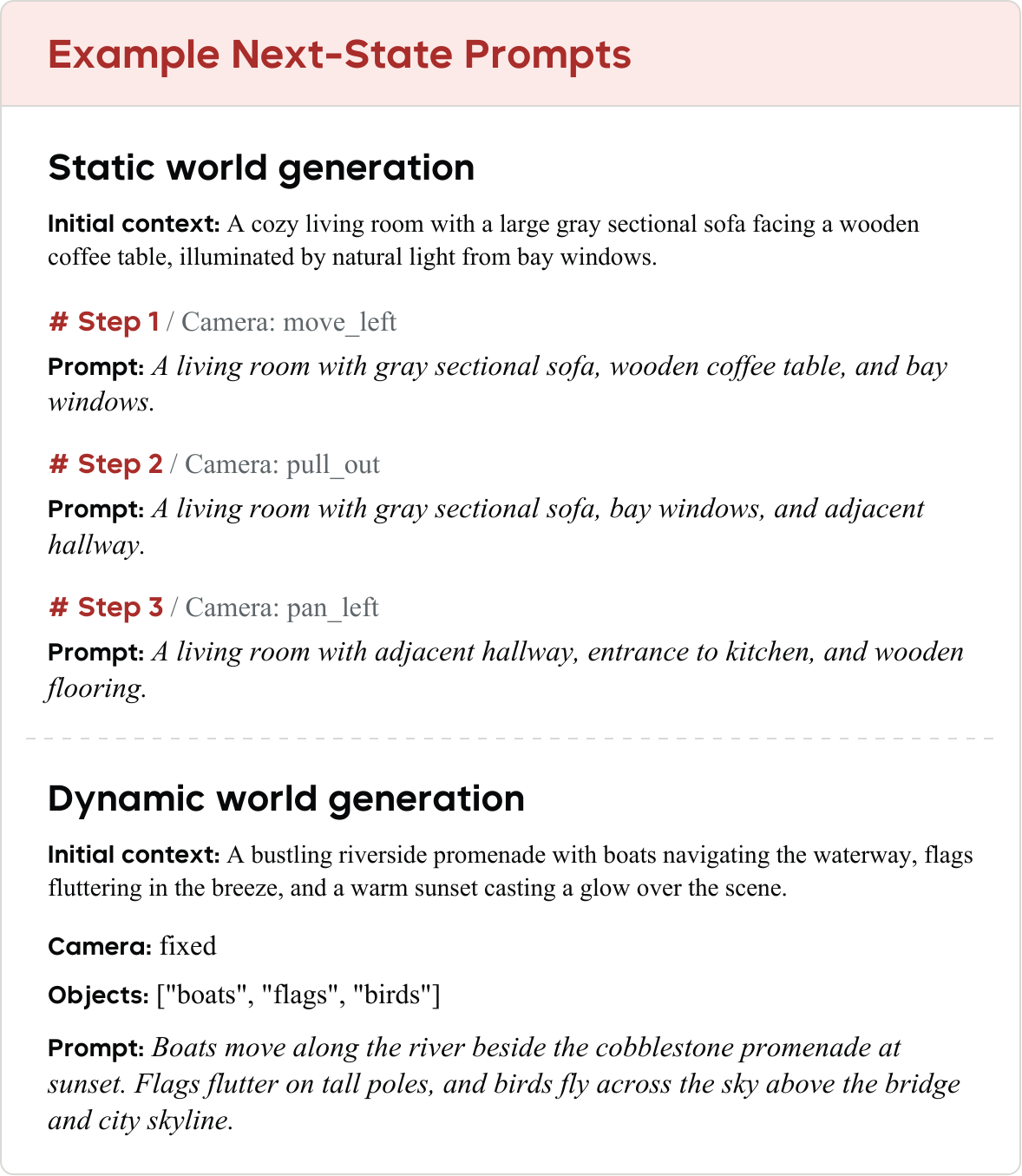}
    \caption{\textbf{Examples of curated next-state prompts.}
    \textit{Top:} The static-world sequence extends a living room toward an adjacent hallway and kitchen entrance under successive camera movements.
    \textit{Bottom:} The dynamic-world example specifies boat motion, fluttering flags, and flying birds with a fixed camera.}
    \label{fig:next-state-prompt-examples}
\end{figure}

Figures~\ref{fig:static-world-images}--\ref{fig:stylized-static-world-images} show representative image-conditioned observations across static photorealistic, dynamic, and stylized settings; Figures~\ref{fig:photorealistic-static-world-videos}--\ref{fig:stylized-static-dynamic-world-videos} show evaluator-side reference videos across the corresponding regimes; and Figure~\ref{fig:next-state-prompt-examples} illustrates curated next-state prompts.

\section{Additional Details on Evaluation}
\label{app:evaluation}
\label{app:metrics}
This section complements the metric definitions in Section~\ref{subsec:arena_eval} by specifying how raw measurements become comparable leaderboard scores and how those scores should be validated and interpreted. We distinguish the bounds used for calibration, the mapping and aggregation rules, the protocol for comparison with human preferences, and the diagnostic information exposed by further visualizations. The same numerical scale does not make different metrics interchangeable: each score remains tied to its measurement unit, evaluation support, and task requirements.

\subsection{Empirical Bounds}
\label{app:empirical-bounds}
\paragraph{Meaning of a bound.}
WorldAtlas combines probabilities, feature similarities, geometric errors, learned rewards, distributional distances, and temporal statistics. Their native units and ranges differ substantially. A fixed normalization interval specifies the region over which a raw measurement contributes to the reported score; it is not, in general, the mathematical range of the metric or a threshold separating valid from invalid worlds. For example, the MEt3R distance has an analytical range of $[0,2]$, whereas the style-distance bound of $0.007$ is an empirical scale. Similarly, the $60$-second reference for memory half-life defines a reporting scale, rather than an upper limit on memory duration. A normalized score of $100$ can therefore indicate saturation of a mapping and does not certify perfect generation.

\paragraph{Fixed calibration references.}
Table~\ref{tab:evaluation-bounds} collects the numerical references used by the mappings in the main text and below. These values are shared across the models compared under a given protocol. They are not recomputed from the minimum and maximum scores of the currently displayed models: otherwise, adding a model could change every existing score without changing any generated output. The HPSv3 anchors are the fixed lower and upper percentile references, $p_1=5.21$ and $p_{99}=8.66$, rather than per-model percentiles. For distance metrics, the raw value is retained alongside its mapped score so that saturation remains distinguishable from equality of the underlying measurements.

\begin{table}[H]
    \centering
    \caption{\textbf{Normalization references.} Constants specify the published score scale. Analytical ranges, empirical scales, and reference durations have different interpretations; none is a confidence bound on model performance.}
    \label{tab:evaluation-bounds}
    \begingroup
    \small
    \setlength{\tabcolsep}{4pt}
    \renewcommand{\arraystretch}{1.12}
    \arrayrulecolor{oeline}
    \begin{tabularx}{\linewidth}{@{}l l X@{}}
        \toprule
        \textbf{Measurement} & \textbf{Reference} & \textbf{Interpretation} \\
        \midrule
        MEt3R distance & $b=2$ & Analytical distance range induced by cosine similarity. \\
        Style distance & $b=0.007$ & Fixed empirical scale for the specified VGG preprocessing. \\
        Epipolar residual & $b=5$ & Pixel-residual scale for the specified matching protocol. \\
        Reprojection error & $b=1.0719$ & Fixed scale for the reconstruction backend's residual. \\
        Optical-flow AEPE & $b=1.192$ & Fixed scale for the forward--backward flow residual. \\
        Motion smoothness (MSE) & $b=82.4014$ & Lower-is-better linear anchor for interpolation MSE. \\
        Motion smoothness (SSIM) & $[0.9224,1]$ & Higher-is-better linear anchor for interpolation SSIM. \\
        Motion smoothness (LPIPS) & $b=0.0228$ & Lower-is-better linear anchor for interpolation LPIPS. \\
        Sharpness BRISQUE gate & $[30,80]$ & Linear distortion-gate anchors $[n_{\mathrm{good}},n_{\mathrm{bad}}]$. \\
        HPSv3 mean reward & $[5.21,8.66]$ & Fixed percentile anchors, applied after frame averaging. \\
        HPSv3 display stretch & $[-0.20,0.55]$ & Frozen suite-mean linear stretch before $\times 100$ display (Section~\ref{sec:quality}). \\
        Physical FPS error & $b=30$ FPS & Absolute timing-error scale. \\
        Relative FPS error / variation & $b=1$ & Dimensionless error and coefficient-of-variation scales. \\
        JEDi distance & $b=100$ & Scale for $100\widehat{\operatorname{MMD}}^2$. \\
        FVMD & $B=10{,}000$, $p=0.05$ & Reference scale and transition point of the soft-tail mapping. \\
        Memory half-life & $60\,\mathrm{s}$ & Reference duration for the fitted half-life score. \\
        \bottomrule
    \end{tabularx}
    \endgroup
\end{table}

\paragraph{Dependence on the measurement protocol.}
An empirical bound is meaningful only together with the estimator, preprocessing, coordinate units, temporal sampling, and reduction that produced its raw statistic. A pixel-space error changes meaning when the evaluation resolution changes, and a flow magnitude depends on both spatial scale and the interval between frames. Bounds therefore accompany a fixed protocol version, and any change to an underlying residual estimator requires versioned recalibration rather than reusing prior constants (see Section~\ref{app:human-format-robustness} for our cross-format analysis of resolution and aspect ratio).

\paragraph{Calibration and evaluation separation.}
When estimating or revising a data-dependent bound, the calibration specifications must be separated from those used to report human-preference agreement. The calibration record should identify the source population, visual domains, task regimes, estimator version, raw-score distribution, and rule used to select each anchor. The resulting parameters are then frozen across compared models. Clipping fractions at both endpoints and the distribution of raw scores provide useful diagnostics: frequent saturation can conceal meaningful differences, while an excessively broad interval can compress most outputs into a narrow score range. Such diagnostics motivate a versioned recalibration, rather than model-specific rescaling or a post hoc adjustment to improve the leaderboard ordering.

\subsection{Score Normalization and Mapping}
\label{app:normalization}
\paragraph{Orientation and common scale.}
Let $x_j$ denote the native measurement of metric $j$, and let $\mathcal{N}_j(x_j)\in[0,1]$ be its normalized score, with larger values indicating better performance according to that metric. For metrics with a linear mapping and fixed anchors $a_j<b_j$, we follow WorldScore~\citep[App.~C.9]{duan2025worldscore}:
\[
    \mathcal{N}_j(x)=
    \begin{cases}
        \operatorname{clip}_{[0,1]}\!\left(\dfrac{x-a_j}{b_j-a_j}\right),
        & \text{higher-is-better measurement},\\[6pt]
        \operatorname{clip}_{[0,1]}\!\left(\dfrac{b_j-x}{b_j-a_j}\right),
        & \text{lower-is-better measurement}.
    \end{cases}
    \label{eq:evaluation-linear-mapping}
\]
For an error with lower anchor zero, the second expression reduces to $\mathcal{R}_b(e)=\operatorname{clip}_{[0,1]}(1-e/b)$. This covers the style, epipolar, reprojection, flow, motion-smoothness MSE/LPIPS, and Physical FPS error mappings in Table~\ref{tab:evaluation-bounds}, while motion-smoothness SSIM, sharpness BRISQUE gating, and HPSv3 use their stated two-sided anchors. Natively bounded rates and Jaccard scores retain their defined scale. MUSIQ and LAION aesthetic predictions are divided by $100$ and $10$, respectively, before clipping; cosine-based metrics retain the particular transformation specified in their definitions. Leaderboard values multiply the resulting normalized scores by $100$ (with HPSv3-Norm applying the frozen $[-0.20,0.55]$ suite-mean display stretch defined in Section~\ref{sec:quality}).

\paragraph{Metric-specific nonlinear mappings.}
A universal linear transformation would change the intended meaning of several metrics. Geometric consistency uses $1/(1+e)$ for the mean relative-depth error, while photometric consistency uses $1-10^{-P/20}$ for reconstruction PSNR $P$. Brightness, color, and sharpness scores retain their defined component transformations and pooling rules. For FVMD, the display mapping preserves differences among large distances through a decreasing positive tail:
\[
    u=1-\frac{D_{\mathrm{FVMD}}}{B},\qquad
    S_{\mathrm{FVMD}}=
    \begin{cases}
        u, & u\geq p,\\[2pt]
        \dfrac{p^2}{2p-u}, & u<p,
    \end{cases}
    \qquad B=10{,}000,\quad p=0.05.
    \label{eq:evaluation-fvmd-mapping}
\]
The branches agree in value and slope at $u=p$, and the score approaches zero as the distance increases. Thus a raw FVMD of $10{,}000$ displays as $2.5$, rather than being clipped to zero. The transition point is a display convention, not an empirical boundary of physically plausible motion.

Motion magnitude and motion accuracy instead use the z-score rescaling of WorldScore~\citep[App.~C.8]{duan2025worldscore} to standardize their raw statistics and map two calibration anchors to $0.25$ and $0.75$:
\[
    z=\frac{x-\mu}{\sigma},\qquad
    \mathcal{N}_{\mathrm{motion}}(x)
    =\operatorname{clip}_{[0,1]}\!\left(
        0.25+\frac{0.5(z-z_-)}{z_+-z_-}\right).
    \label{eq:evaluation-motion-mapping}
\]
The fixed calibration parameters are
\[
    \begin{aligned}
        (\mu,\sigma,z_-,z_+)_{\mathrm{magnitude}}
        &=(3.2425,\,3.4505,\,-0.8638,\,2.7498),\\
        (\mu,\sigma,z_-,z_+)_{\mathrm{accuracy}}
        &=(-0.1965,\,2.3687,\,-1.6147,\,1.5180).
    \end{aligned}
\]
The first statistic measures motion strength, whereas the second measures foreground--background motion contrast. A larger mapped score does not independently establish correct motion direction, speed, or physical validity; these quantities must be read with the corresponding control and coherence measures.

\paragraph{Order of operations and reporting units.}
Normalization follows the evaluation unit defined for each metric. MUSIQ and the perceptual-quality components are normalized per sampled frame and then averaged. HPSv3 first averages the native rewards within a video and then maps that mean using its fixed percentile anchors. Style distance, MEt3R, and optical-flow AEPE first reduce their within-video measurements according to their definitions, then map the resulting video statistic. These operations cannot generally be exchanged, since clipping and nonlinear mappings imply $\mathcal{N}(\mathbb{E}[x])\neq\mathbb{E}[\mathcal{N}(x)]$. FVMD and JEDi are computed once from the complete generated and reference clip sets for a model and suite; averaging distances computed on individual videos or separate shards does not reproduce the distribution-level measurement.

Scores must also be interpreted in their published units. A displayed relative Physical FPS score is the mapped agreement score, not the raw percentage error. For an individual valid half-life fit below the clipping threshold, a score of $50$ corresponds to $t_{1/2}=30$ seconds under the $60$-second reference scale. A model-level mean, however, cannot generally be inverted into a mean lifetime because individual fits may saturate or be unavailable. Aesthetic and imaging drift columns publish retention scores, and the translation and rotation trajectory columns publish adherence scores. In each case, the displayed orientation is higher-is-better.

\paragraph{Composition and aggregation.}
\label{app:aggregation}
Let $\mathcal{S}$ be the published atomic metric set of a suite, $\mathcal{S}_d$ its subset for dimension $d$, and $\mathcal{S}^{(m)}$ the metrics available for model $m$. Let $s_j^{(m)}\in[0,100]$ denote the published metric score after its prescribed reduction and display mapping. Per-instance metrics average the normalized scores over measurable instances, while set-level metrics map the statistic of the full output set. For nonempty denominators, the dimension and Overall means are
\[
    D_d^{(m)}=\frac{\sum_{j\in\mathcal{S}_d\cap\mathcal{S}^{(m)}}s_j^{(m)}}
                         {|\mathcal{S}_d\cap\mathcal{S}^{(m)}|},
    \qquad
    O^{(m)}=\frac{\sum_{j\in\mathcal{S}^{(m)}}s_j^{(m)}}{|\mathcal{S}^{(m)}|}.
    \label{eq:evaluation-aggregation}
\]
Overall averages atomic metrics directly. With complete metric coverage, this is equivalent to weighting dimension means by their metric counts, not giving each dimension equal weight. Table~\ref{tab:metric-composition} records the suite-specific composition: $20$ static, $19$ dynamic, and $17$ long-sequence metrics. Quality and consistency together contribute $90\%$ of the static Overall score; dynamic physics contributes $6/19$ and control $1/19$. Consequently, a similar Overall score can conceal substantially different capability profiles, and rankings are interpreted within a suite together with the dimension and atomic scores.

\input{tables/leaderboard_new/metric_composition}

\paragraph{Missing measurements and ranking eligibility.}
\label{app:unavailable}
A valid low score records a measured failure; an unavailable value records insufficient evidence to compute the metric reliably, such as failed pose recovery, empty masks, insufficient matches, or an unsupported half-life fit. Unavailable instances are excluded from that metric's available-instance mean, and their count remains part of its coverage report. At model level, tables report $k/K$ available metric types and apply the published suite-specific eligibility rules. Static Overall requires camera control and reprojection; the three dynamic entries without consistency scores are excluded from the dynamic Overall ranking. Other missing metric values are skipped rather than replaced by zero. Thus $17/17$ in a long-sequence table indicates available metric types, not that every metric was measurable on all $480$ instances.

For a bounded per-task score $s_n\in[0,1]$ measured on $\mathcal{M}$ of $N$ tasks, incomplete coverage also permits the following sensitivity interval for the unknown full-task mean:
\[
    \left[
        \frac{\sum_{n\in\mathcal{M}}s_n}{N},\;
        \frac{\sum_{n\in\mathcal{M}}s_n+N-|\mathcal{M}|}{N}
    \right].
    \label{eq:evaluation-missing-bounds}
\]
Its endpoints assign all missing tasks scores of zero and one, respectively. This is a worst-case coverage bound, not a statistical confidence interval, and it does not replace the available-instance means in the published tables. In particular, the published scene F1 averages valid cloud-overlap measurements, including measurable cases that fail the return gate; it is not multiplied by the gate. Return success is reported separately. High overlap therefore cannot, by itself, establish successful departure and recovery of the scene.

\FloatBarrier
\subsection{Validation with Human Preference and Format Robustness}
\label{sec:human-preference-validation}
Following WorldScore~\citep[App.~D]{duan2025worldscore}, we validate WorldAtlas through two compact checks:
(i)~a blinded human preference study with $200$ domain annotators ($30$ senior experts together with $170$ PhD, master's, and undergraduate students in related fields) measuring alignment between our capability scores and human judgments across all five benchmark dimensions; and
(ii)~a cross-format comparability analysis documenting metric-level scale normalization, prior controlled format-perturbation evidence, and empirical rank correlations between native output formats and published WorldAtlas scores.
For the equal-weight perceptual-quality combination (CLIP-IQA+ and LAION Aesthetic, Section~\ref{sec:quality}), we adopt the predictor selection already validated in WorldScore~\citep[Table~S5]{duan2025worldscore} and focus our human study on validating the five capability dimensions of WorldAtlas.

\subsubsection{Human Preference Study}
\label{app:human-study}

\paragraph{Setup and blinded 2AFC protocol.}
We recruited $200$ annotators with backgrounds in computer vision, graphics, or video generation, comprising the core panel of $30$ senior expert annotators together with $170$ PhD, master's, and undergraduate students in related fields. Because individual ratings were anonymized and pooled across the full $200$-annotator cohort prior to analysis, all agreement statistics below are reported over the complete pool.
Across the benchmark suites, we drew a stratified sample of $158$ world specifications covering all scene categories, motion types, visual styles, and closed-loop trajectories ($60$ static: $3$ per category--domain stratum; $50$ dynamic: $5$ per motion--domain stratum; and $48$ long-sequence: $4$ per loop--duration stratum).
Paired outputs were sampled from $12$ representative systems spanning all four model paradigms and performance tiers:
video foundation models (Wan~2.2 TI2V-5B, Cosmos3-Nano, LingBot-Video-Dense-1.3B),
camera- and geometry-conditioned video models (SANA-WM, AC3D),
explicit 3D scene generators (FlashWorld, Lyra~2.0), and
interactive world models (SolarWM-H3, Infinite-World, Echo-WM, Matrix-Game~2.0, ABot-World).
For each suite and capability, pairs are sampled exclusively from the subset of these $12$ systems evaluated and eligible for that capability (e.g., explicit 3D generators appear only in static comparisons, long-sequence comparisons draw from the $6$ systems supporting $30\,\mathrm{s}$/$60\,\mathrm{s}$ rollouts, and Matrix-Game~2.0 is excluded from dynamic spatiotemporal consistency pairs where its consistency score is unavailable).
Each trial presents a pair of outputs $(A_i, B_i)$ generated by two distinct models for the same world specification $\omega_i$ and evaluation suite (and matched rollout horizon for long-sequence tasks), together with the conditioning observation $I_i$, next-state prompt $\mathcal{N}_i$, and camera or action controls $\mathcal{L}_i$.
In a two-alternative forced-choice (2AFC) interface, annotators select the better output for a single target capability with model identities and scores concealed, left--right order randomized, and playback fixed to each video's declared temporal scale.
In total, we collected $7{,}500$ valid ratings over $500$ unique video pairs ($100$ pairs per capability; $15$ independent annotations per pair, averaging $37.5$ trials per annotator).

\paragraph{Capability-specific criteria.}
Each trial targets one capability so that frame aesthetics cannot substitute for dynamics, control, or memory:
\emph{generative quality} ($50$ static + $50$ dynamic pairs) judges clarity, artifacts, temporal stability, and aesthetics;
\emph{spatiotemporal consistency} ($50$ static + $50$ dynamic pairs) judges persistence of identities, 3D geometry, and correspondences;
\emph{physical plausibility} ($100$ dynamic pairs) judges coherence of motion, interactions, and apparent timing;
\emph{controllability} ($50$ static + $50$ long-sequence pairs) judges execution of the prompt, camera trajectory, or keystroke sequence; and
\emph{memory} ($100$ long-sequence pairs, split evenly between $30\,\mathrm{s}$ and $60\,\mathrm{s}$) judges recovery of previously observed scene content after completing the prescribed closed-loop excursion (a static video that fails to depart does not satisfy memory).

\paragraph{Probabilistic agreement metric.}
Following WorldScore~\citep[App.~D]{duan2025worldscore}, let $p_i\in[0,1]$ be the fraction of valid annotators preferring $A_i$ over $B_i$ on pair $i$.
For an automated score $s_j$ (before display rounding, higher is better), pair-level and overall agreement over measurable pairs $\mathcal{P}_j$ are
\begin{equation}
    a_j^{(i)}=
    \begin{cases}
        p_i, & s_j(A_i)>s_j(B_i),\\
        1-p_i, & s_j(A_i)<s_j(B_i),\\
        \tfrac{1}{2}, & s_j(A_i)=s_j(B_i),
    \end{cases}
    \qquad
    \operatorname{Agreement}(j)
    =\frac{1}{|\mathcal{P}_j|}\sum_{i\in\mathcal{P}_j}a_j^{(i)}.
    \label{eq:human-preference-agreement}
\end{equation}
Random chance is $0.500$, and the descriptive upper bound $\operatorname{UB}=|\mathcal{P}_j|^{-1}\sum_{i\in\mathcal{P}_j}\max(p_i,1-p_i)$ gives the highest agreement achievable by always matching the majority vote on each pair.

\paragraph{Results.}
Table~\ref{tab:human-preference-agreement} reports human preference agreement across all five capabilities.
Every dimension substantially exceeds chance ($0.500$) and tracks the majority-vote ceiling closely, with agreement ranging from $0.643$ to $0.827$ (mean $0.745$ vs.\ mean upper bound $0.847$), confirming that WorldAtlas capability scores align well with human judgment.

\begin{table}[H]
\centering
\caption{\textbf{Human preference agreement across WorldAtlas capabilities.} Probabilistic 2AFC agreement (Section~\ref{app:human-study}) from $200$ domain annotators ($30$ senior experts and $170$ PhD, master's, and undergraduate students; $500$ unique pairs, $15$ ratings per pair, $7{,}500$ valid ratings in total). Chance is $0.500$; the upper bound is the majority-vote ceiling on the rated pairs.}
\label{tab:human-preference-agreement}
\begingroup
\fontsize{8.5}{10.1}\selectfont
\setlength{\tabcolsep}{6pt}
\renewcommand{\arraystretch}{1.08}
\arrayrulecolor{oeline}
\begin{tabularx}{\textwidth}{@{}>{\raggedright\arraybackslash}Xcccc@{}}
\toprule
\rowcolor{oeaccent}\textbf{Capability dimension} & \textbf{Evaluated suite(s)} & \textbf{Agreement} ($\uparrow$) & \textbf{Upper bound} & \textbf{Pairs ($|\mathcal{P}_j|$)} \\
\midrule
Generative Quality & Static ($50$) + Dynamic ($50$) & 0.643 & 0.787 & 100 \\
\rowcolor{tabalt}Spatiotemporal Consistency & Static ($50$) + Dynamic ($50$) & 0.810 & 0.877 & 100 \\
Physical Plausibility & Dynamic ($100$) & 0.663 & 0.797 & 100 \\
\rowcolor{tabalt}Controllability & Static ($50$) + Long ($50$) & 0.827 & 0.893 & 100 \\
Memory & Long $30\,\mathrm{s}$ ($50$) + $60\,\mathrm{s}$ ($50$) & 0.783 & 0.880 & 100 \\
\midrule
\rowcolor{tabalt}\textbf{Mean / total} & \textemdash & \textbf{0.745} & \textbf{0.847} & \textbf{500} \\
\bottomrule
\end{tabularx}
\endgroup
\vspace{3pt}
\begin{minipage}{\textwidth}
\fontsize{7.4}{9.2}\selectfont\color{oemuted}
Each dimension score is evaluated before display rounding on matched model pairs sharing identical world specifications. Distributional metrics (JEDi, FVMD) are set-level and excluded from single-pair comparisons. Agreement and upper bound are computed over all $15$ pooled annotations per pair.
\end{minipage}
\end{table}

\paragraph{Ethics and participant consent.}
The study involved only viewing synthetic videos generated from benchmark scenes and contained no personally identifiable or sensitive content. All 200 participants (30 senior experts and 170 PhD, master's, and undergraduate students) took part voluntarily with informed consent, received fair compensation, and had all ratings anonymized prior to analysis in accordance with institutional ethics guidelines.

\subsubsection{Robustness to Output Resolution and Aspect Ratio}
\label{app:human-format-robustness}

\paragraph{Scale normalization and inherited perturbation validation.}
Evaluated models output videos across varying native resolutions (from $640\times352$ and $512\times512$ up to $1360\times768$) and aspect ratios ($1{:}1$ through $3{:}2$-like $1.47$--$1.50$ to widescreen $16{:}9$-like $1.67$--$1.82$; Table~\ref{tab:world-generation-model-details}).
Two design properties limit format-induced score bias.
First, conditioning observations are center-cropped to each model's native aspect ratio prior to resizing to avoid anisotropic distortion (Section~\ref{app:world-spec}), and most WorldAtlas evaluators internally standardize spatial scale rather than rewarding higher native pixel counts: JEDi operates at $224\times224$, TRAJAN at $256\times256$, style consistency at $512\times512$, long-sequence imaging quality with the longer side resized to $512$ pixels, CLIP/LAION/DINOv2 backbones at fixed encoder resolutions, and long-sequence dynamic degree scales its optical-flow threshold proportionally to $\min(H_\ell, W_\ell)/256$ (Section~\ref{subsec:arena_eval}).
Second, for metrics inherited from WorldScore (reprojection error, optical-flow AEPE, motion smoothness, motion magnitude/accuracy, perceptual and image quality, and style consistency), WorldScore~\citep[Table~S7]{duan2025worldscore} has already verified via controlled center-cropping and resizing perturbations that scores and rankings remain stable across resolution and aspect-ratio changes.

\paragraph{Cross-format check on published WorldAtlas leaderboards.}
To check whether the published WorldAtlas rankings exhibit a systematic advantage for higher-resolution or widescreen generators, Table~\ref{tab:human-format-robustness} computes Spearman rank correlations ($\rho$) between each model's representative native pixel count ($W\times H$) or aspect ratio ($W/H$) from Table~\ref{tab:world-generation-model-details} and its published Overall and dimension scores across all four benchmark suites.
Across every suite and capability dimension, native pixel count shows no statistically significant positive correlation with score (all $|\rho|\le 0.34$, two-sided $p\ge 0.16$; Overall $\rho=-0.10$ on Static, $+0.03$ on Dynamic, $-0.32$ on $30\,\mathrm{s}$, and $-0.21$ on $60\,\mathrm{s}$): compact-resolution systems such as FlashWorld ($704\times480$, Static \#1), Infinite-World ($768\times512$, Dynamic \#3 and $30\,\mathrm{s}$ \#1), and Helios-Distilled ($640\times384$, Static \#5) consistently outperform higher-resolution generators such as CogVideo-X1.5 5B ($1360\times768$, Static \#32 and Dynamic \#19) across suites, and surpass MiniMax-H3-FL2VA ($1344\times768$, Static \#19) on the static leaderboard.
Modest negative correlations between aspect ratio and static/dynamic Overall scores ($\rho=-0.32$, $p=0.045$ on Static; $\rho=-0.34$, $p=0.06$ on Dynamic) paired with positive correlations for static and $60\,\mathrm{s}$ controllability ($\rho=+0.34$ and $+0.43$) reflect model-paradigm clustering rather than a widescreen scoring bias: interactive world models predominantly adopt widescreen $1280\times704$ ($W/H=1.82$) outputs with strong camera and action control, whereas several top static and dynamic leaders operate at $3{:}2$-like aspect ratios ($704\times480$, $768\times512$, $1152\times768$).
Because cross-model correlations are observational and can conflate format with architecture and training data, we note this as a descriptive cross-format diagnostic alongside WorldScore's controlled perturbation evidence~\citep[Table~S7]{duan2025worldscore}, and include a deterministic center-crop/resize ($512\times512$, $1{:}1$) format-perturbation script in the released evaluation harness for per-model auditing.

\begin{table}[H]
\centering
\caption{\textbf{Cross-format diagnostic across published WorldAtlas leaderboards.} Spearman rank correlation ($\rho$) between each ranked model's representative native pixel count ($W\times H$, Panel~A) or aspect ratio ($W/H$, Panel~B) from Table~\ref{tab:world-generation-model-details} and its published scores in Tables~\ref{tab:leaderboard-image-static}, \ref{tab:leaderboard-image-dynamic}, \ref{tab:leaderboard-long-sequence-30s}, and~\ref{tab:leaderboard-long-sequence}.}
\label{tab:human-format-robustness}
\begingroup
\fontsize{8.4}{10.0}\selectfont
\setlength{\tabcolsep}{5pt}
\renewcommand{\arraystretch}{1.08}
\arrayrulecolor{oeline}
\begin{tabularx}{\textwidth}{@{}>{\raggedright\arraybackslash}Xcccccc@{}}
\toprule
\rowcolor{oeaccent}\multicolumn{7}{@{}l@{}}{\textbf{A\quad Spearman $\rho$ with native pixel count ($W\times H$)}} \\
\textbf{Suite (ranked models $n$)} & \textbf{Overall} & \textbf{Quality} & \textbf{Consistency} & \textbf{Physics} & \textbf{Control} & \textbf{Memory} \\
\midrule
Image Static ($n=41$) & $-0.10$ & $-0.15$ & $+0.01$ & \textemdash & $-0.01$ & \textemdash \\
\rowcolor{tabalt}Image Dynamic ($n=30$) & $+0.03$ & $-0.01$ & $+0.02$ & $+0.11$ & $-0.16$ & \textemdash \\
Long Sequence $30\,\mathrm{s}$ ($n=19$) & $-0.32$ & $-0.34$ & \textemdash & \textemdash & $-0.09$ & $-0.17$ \\
\rowcolor{tabalt}Long Sequence $60\,\mathrm{s}$ ($n=20$) & $-0.21$ & $-0.13$ & \textemdash & \textemdash & $+0.06$ & $-0.15$ \\
\midrule
\rowcolor{oeaccent}\multicolumn{7}{@{}l@{}}{\textbf{B\quad Spearman $\rho$ with native aspect ratio ($W/H$)}} \\
Image Static ($n=41$) & $-0.32$ & $-0.37$ & $-0.32$ & \textemdash & $+0.34$ & \textemdash \\
\rowcolor{tabalt}Image Dynamic ($n=30$) & $-0.34$ & $-0.20$ & $-0.01$ & $-0.18$ & $-0.40$ & \textemdash \\
Long Sequence $30\,\mathrm{s}$ ($n=19$) & $+0.04$ & $-0.25$ & \textemdash & \textemdash & $+0.31$ & $-0.18$ \\
\rowcolor{tabalt}Long Sequence $60\,\mathrm{s}$ ($n=20$) & $+0.18$ & $+0.13$ & \textemdash & \textemdash & $+0.43$ & $-0.15$ \\
\bottomrule
\end{tabularx}
\endgroup
\vspace{3pt}
\begin{minipage}{\textwidth}
\fontsize{7.4}{9.2}\selectfont\color{oemuted}
All correlations with native pixel count (Panel~A) are statistically non-significant (two-sided $p\ge 0.16$), indicating no systematic leaderboard advantage for higher-resolution outputs. An em dash denotes a dimension not published for that suite; the three dynamic models ineligible for Overall ranking (Table~\ref{tab:leaderboard-image-dynamic}) are excluded from the $n=30$ dynamic row.
\end{minipage}
\end{table}

\subsection{Model Configuration Details}
\label{app:model-details}
Table~\ref{tab:world-generation-model-details} reports one representative configuration for each of the 44 models and variants listed in Table~\ref{tab:model-roster}, taken from the suite indicated in its Suite column; short-clip durations do not describe the 30- and 60-second rollouts. Results reflect each model's interface under the adapters in Section~\ref{app:world-spec}, not architecture alone.

\input{tables/leaderboard_new/model_details}

\FloatBarrier
\subsection{Long-Sequence Diagnostics}
\label{app:further-visualization}

\begin{figure}[H]
    \centering
    \includegraphics[width=\linewidth]{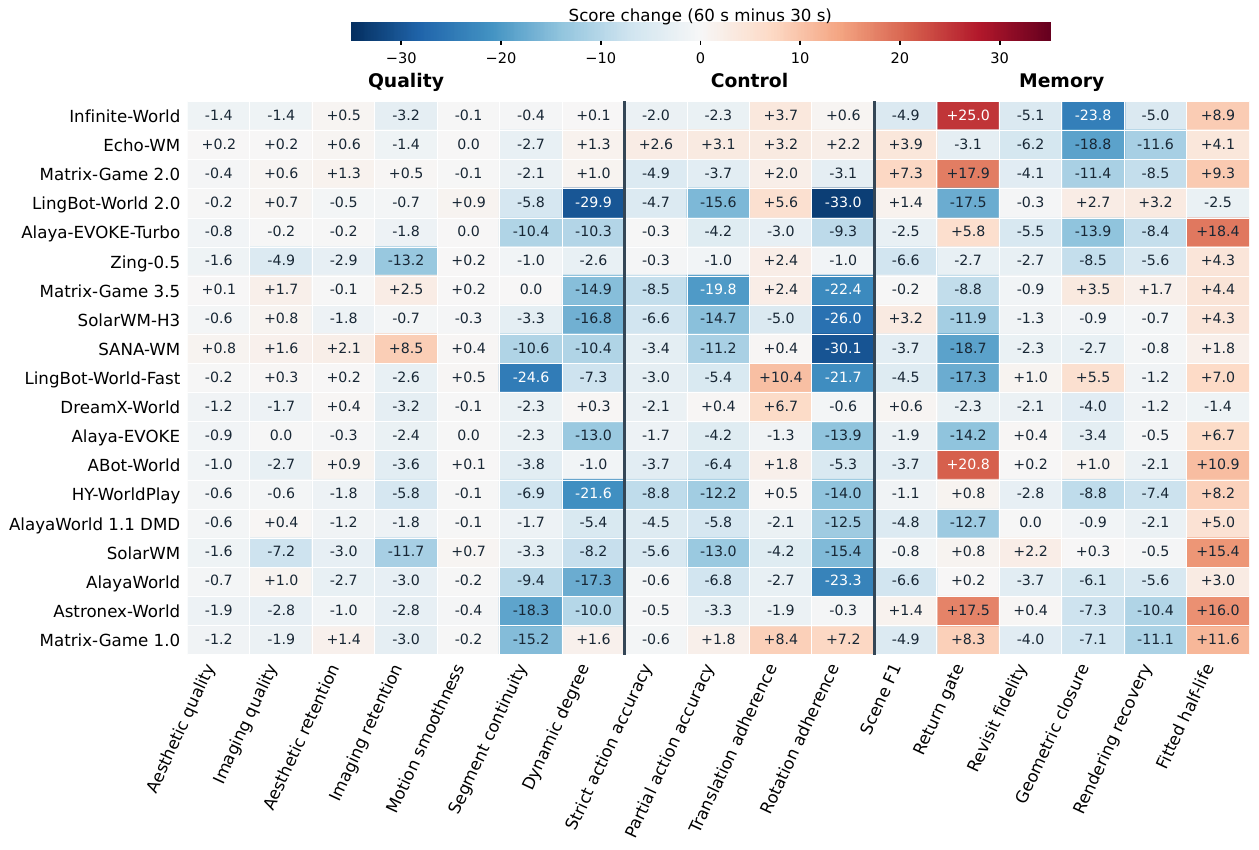}
    \caption{\textbf{Atomic-score changes from 30- to 60-second rollouts.}
    Each cell shows the 60-second score minus the 30-second score, computed from the two-decimal values in Tables~\ref{tab:leaderboard-long-sequence-30s} and~\ref{tab:leaderboard-long-sequence} and rounded to one decimal. Red indicates a higher score at 60\,s and blue a lower one; all metrics, including retention and trajectory adherence, are oriented so that higher is better. Half-life is a normalized score, not a duration in seconds. Models are ordered by 30-second Overall score. The two durations use separate input sets, so differences are not scene-paired; task coverage and the number of valid half-life fits are not matched across durations.}
    \label{fig:heatmap}
\end{figure}

\paragraph{Changes from 30 to 60 seconds.}
Figure~\ref{fig:heatmap} reports $\Delta s_j^{(m)}=s_{j,60\mathrm{s}}^{(m)}-s_{j,30\mathrm{s}}^{(m)}$ for each of the 19 models evaluated at both durations and each of the 17 atomic metrics; Matrix-Game~3.0, evaluated only at 60\,s, is excluded. Models, not scenes, are matched across durations: each suite uses its own duration-specific input set (Table~\ref{tab:worldatlas-dataset-statistics}). The changes are therefore differences between model-level means rather than a controlled estimate of the effect of rollout length.

\paragraph{Half-life versus recovery.}
The half-life score increases for 17 of the 19 models, with a median change of $+6.66$ points across all 19. Among these 17 models, rendering recovery decreases for 16, geometric closure for 13, and revisit fidelity for 12, so a higher half-life score can coexist with weaker recovery of previously observed content. A longer rollout also changes the available revisit gaps and thus the support of the decay fit. The half-life score therefore summarizes a fitted decay curve rather than providing independent evidence of more persistent memory, and should be read together with the recovery scores, the return gate, and the fit criteria in Section~\ref{sec:memory}.

\paragraph{Gate failures and fallback pairs.}
The return gate tests whether the estimated camera trajectory departs from an earlier viewpoint and later revisits it. For each 480-instance suite, we report the gate pass rate together with the means of the other memory metrics. Instances that fail the gate still contribute to these means whenever pose recovery succeeds, through nearest-pose or temporal-segment fallback pairs. We adopt this rule because both alternatives introduce their own biases. Pass rates at 60\,s range from 13.3\% to 74.6\% across models, so restricting the means to gate-passing instances would compare subsets of very different sizes and possibly different difficulty. Assigning zero to gate failures would instead penalize the content metrics for failures caused by trajectory-control errors or by drift in ViPE's monocular pose estimates, rather than by lost content. The fallback rule is not bias-free either: fallback pairs may span shorter time intervals or smaller viewpoint changes than intended revisits and can therefore yield higher similarity or closure scores than genuine revisits would, consistent with the negative rank correlation between pass rate and both closure and recovery at 60\,s (Section~\ref{subsubsec:results-long-60s}). The memory scores in Tables~\ref{tab:leaderboard-long-sequence-30s} and~\ref{tab:leaderboard-long-sequence} should thus be read together with the gate pass rate.

\subsection{Qualitative Failure Cases}
\label{app:qualitative-failures}

\begin{figure}[H]
    \centering
    \includegraphics[width=\linewidth]{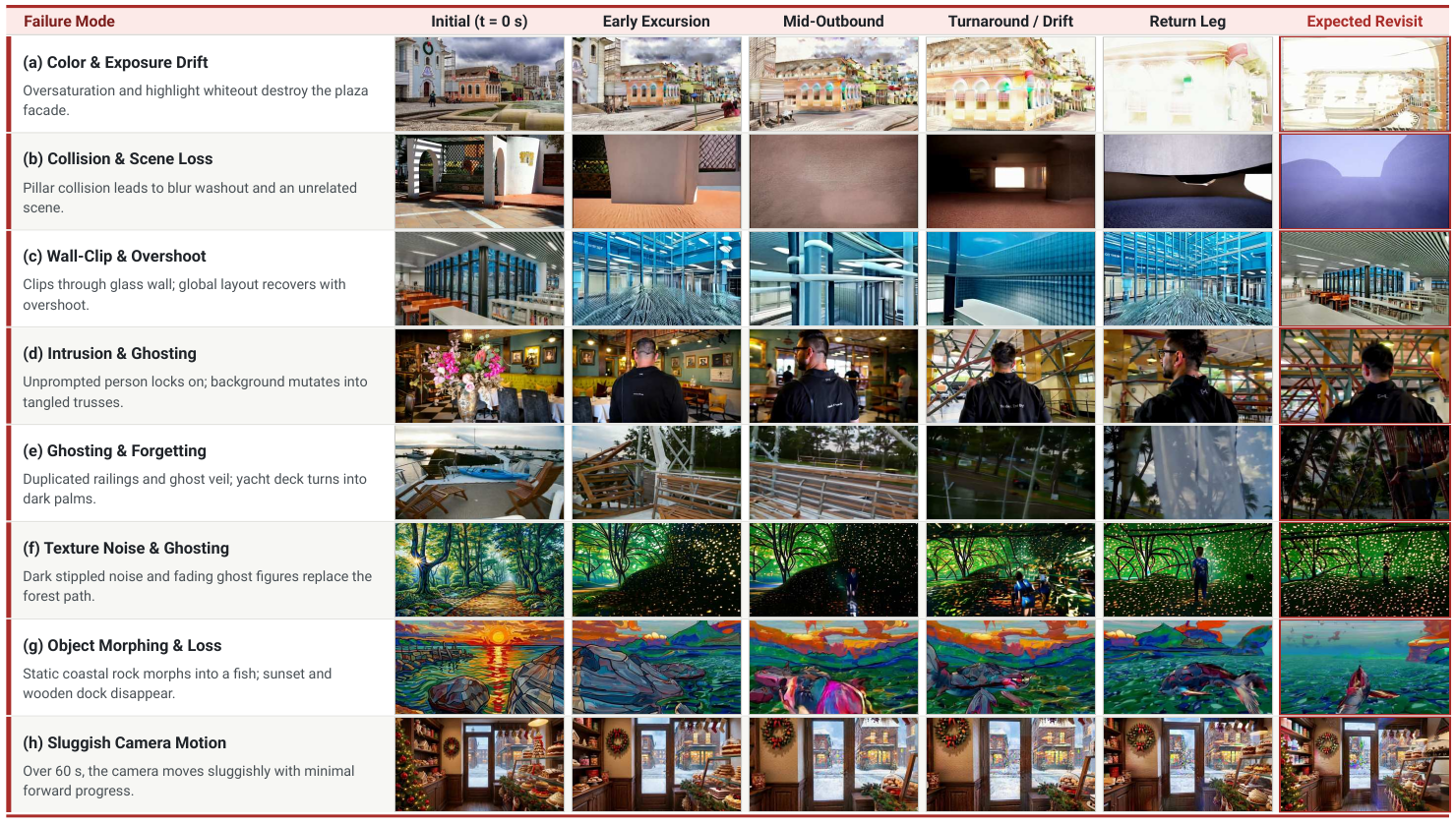}
    \caption{\textbf{Representative qualitative failure modes in long-sequence closed-loop rollouts.}
    Eight anonymized rollouts from the $30$- and $60$-second memory suites are shown from the initial view ($t=0.0\,\mathrm{s}$) through excursion to the expected revisit frame (highlighted on the right).
    \textbf{(a)}~Progressive color shift, oversaturation, and highlight whiteout destroy the plaza facade.
    \textbf{(b)}~Early pillar collision leads to blur washout and replacement by an unrelated scene.
    \textbf{(c)}~The rollout clips through the glass wall with mid-loop synthetic artifacts before recovering the global library layout with backward pose overshoot.
    \textbf{(d)}~An unprompted foreground person locks onto the camera with motion ghosting while the restaurant mutates into tangled trusses.
    \textbf{(e)}~Duplicated railings and a translucent ghosting veil culminate in complete replacement of the yacht deck by dark palms.
    \textbf{(f)}~Dark stippled noise and hallucinated, fading human silhouettes replace the illustrated forest path.
    \textbf{(g)}~Static coastal boulders morph into a hallucinated swimming fish-like entity, with the initial sunset and pier lost on revisit.
    \textbf{(h)}~Over $60\,\mathrm{s}$, camera movement remains sluggish, producing minimal forward excursion across the entire rollout.}
    \label{fig:qualitative-failures}
\end{figure}

To complement the quantitative diagnostics in Tables~\ref{tab:leaderboard-long-sequence-30s} and~\ref{tab:leaderboard-long-sequence} and illustrate the output artifacts noted in Section~\ref{subsubsec:results-long-60s}, Figure~\ref{fig:qualitative-failures} shows eight representative model rollouts from the $30$- and $60$-second closed-loop long-sequence suites. Each row displays six frames sampled from the initial conditioning observation ($t=0.0\,\mathrm{s}$) through the prescribed excursion to the expected revisit frame, with model identities withheld.

Across these rollouts, long-horizon failure takes several distinct observable forms.
First, appearance and photometric stability can degrade cumulatively: in~(a), progressive chromatic shifts, oversaturation, and highlight clipping escalate into severe whiteout, leaving a bleached and heavily distorted structure at expected revisit; in~(f), the illustrated sunlit forest path darkens into dense stippled texture noise while unprompted human figures materialize and fade into a ghosted silhouette.
Second, geometry and scene identity can break down mid-trajectory: in~(b), early camera collision with a foreground pillar induces uniform texture blur followed by replacement with an unrelated dark interior and misty terrain; in~(g), static coastal boulders morph into a hallucinated fish-like entity during camera rotation, and the initial sunset sky and wooden pier are absent at revisit.
Third, moving entities and repeated structures frequently introduce ghosting and scene drift: in~(d), an unprompted foreground person remains locked to the camera with visible head ghosting while the restaurant interior mutates into tangled trusses; in~(e), deck chairs and railings duplicate into overlapping lattices, pass through a translucent ghosting veil, and end in dark palms and scaffolding.
Fourth, trajectory execution can fail in opposite ways even when visual quality stays high: in~(h), camera motion over a full $60\,\mathrm{s}$ rollout remains sluggish with minimal forward displacement, reflecting the limited motion amplitude noted in Section~\ref{subsubsec:results-long-60s}; conversely, (c)~illustrates a partial failure at $30\,\mathrm{s}$ in which the rollout penetrates the solid glass partition and produces synthetic mid-loop tube artifacts, yet still recovers the overall library layout with backward pose overshoot relative to $t=0.0\,\mathrm{s}$, showing that coarse scene recovery can coexist with mid-trajectory physical violations and trajectory drift.

\subsection{Expanded Dimension- and Atomic-Level Findings}
\label{app:expanded-findings}
Building on the suite tables in Section~\ref{sec:analysis}, the atomic score tables below, the matched-duration diagnostics in Section~\ref{app:further-visualization}, and the qualitative failure cases in Section~\ref{app:qualitative-failures}, this section summarizes the main capability-level and atomic-level findings across all four suites.

\paragraph{Static world generation.}
Table~\ref{tab:leaderboard-image-static} and the atomic breakdowns in Tables~\ref{tab:leaderboard-image-static-quality}--\ref{tab:leaderboard-image-static-controllability} show that visual fidelity and viewpoint execution remain decoupled across current generators. Generative quality and spatiotemporal consistency co-vary strongly across the 41 models (Spearman $\rho=0.76$), led by SolarWM-H3 (quality $83.74$, top sharpness retention $95.59$), LingBot-World (quality $83.62$, top HPS $58.00$), and Helios-Distilled (consistency $90.27$, top flicker stability $95.53$). In contrast, consistency correlates negatively with camera control ($\rho=-0.33$): several of the strongest camera-following models---such as DreamX-World ($95.57$), Echo-WM ($94.53$), SANA-WM ($92.68$), and Matrix-Game~3.0 ($91.46$)---exhibit marked drops in dense reprojection ($62.85$--$76.87$), feature-match coverage ($19.89$--$29.05$), and optical-flow consistency ($33.8$--$73.4$), whereas text-driven models such as Helios-Distilled (camera control $50.63$) maintain higher correspondence support (match coverage $50.33$, reprojection $89.25$) largely under smaller viewpoint excursions.

Paradigms and post-training interventions act on distinct capability axes. Median camera control rises cleanly from text-conditioned video foundation models ($55.12$, $n=10$) to interactive ($78.74$, $n=23$), camera-conditioned ($81.87$, $n=5$), and explicit 3D generators ($88.38$, $n=3$), with the latter three paradigms occupying all top eight camera-control positions. FlashWorld is the only model combining camera control above $90$ ($90.05$) with consistency above $90$ ($90.28$), backed by the highest match coverage ($53.28$) and inlier rate ($97.32$); yet explicit 3D implementations still diverge sharply in rendering stability (Lyra~2.0 achieves $88.38$ camera control but drops to $64.3$ sharpness and $75.5$ flow, while text-driven LucidDreamer leads reprojection at $90.17$ yet scores $52.35$ in camera control and $79.44$ in flicker). Within model families, scaling (LingBot-Video-Dense-1.3B$\to$MoE-30B: sharpness $53.6\to 80.2$, quality $68.08\to 75.54$) and distillation (HY-WorldPlay~AR$\to$AR~Distilled: quality $75.81\to 82.47$, flow $70.6\to 92.7$) lift fidelity and consistency with only modest or negligible camera-control gains ($52.58\to 59.09$ and $52.41$ vs.\ $52.70$, respectively), whereas explicit action/camera conditioning (Matrix-Game~1.0$\to$2.0$\to$3.0: camera control $65.38\to 87.62\to 91.46$) elevates viewpoint adherence at a steep cost to reprojection ($83.5\to 64.6\to 62.9$), match coverage ($49.2\to 20.6\to 19.9$), and flow ($64.4\to 53.7\to 33.8$).

\paragraph{Dynamic world generation.}
Table~\ref{tab:leaderboard-image-dynamic} and Tables~\ref{tab:leaderboard-image-dynamic-quality}--\ref{tab:leaderboard-image-dynamic-physical-plausibility} reveal that generative quality is weakly correlated with physical plausibility ($\rho=0.16$), while temporal consistency and physical plausibility trade off sharply ($\rho=-0.43$ across the 30 models with complete consistency scores). Cosmos3-Nano illustrates the first split, leading quality ($85.51$, top HPS $58.01$) and scoring $88.96$ in consistency yet only $40.17$ in physics (FVMD $6.38$). Atomic diagnostics trace the consistency--physics conflict primarily to motion amplitude ($\rho=-0.84$ with consistency) and playback-rate calibration (Physical FPS abs/rel $\rho=-0.64$/$-0.51$), exposing two recurring failure patterns: \emph{motion suppression}, exemplified by AlayaWorld, which tops all three consistency atomics (flow $98.18$, smoothness $89.03$, TRAJAN $95.99$; domain $94.40$) while generating the lowest motion magnitude of all 33 models ($24.03$) and near-zero FVMD ($0.36$, physics $32.93$); and \emph{regular yet miscalibrated timing}, exemplified by Matrix-Game~2.0, which achieves $97.56$ intra-video FPS stability alongside collapsed absolute/relative FPS calibration ($0.47$/$0.08$) and FVMD ($0.34$; physics $29.05$).

Paradigm strengths invert completely relative to static generation. Explicit 3D scene generators do not model dynamics; among dynamic entries, video foundation models ($n=10$) attain the highest physical plausibility (median $53.48$, holding the top three individual scores, led by Wan~2.2~TI2V-5B at $60.55$ and CogVideo-X1.5~5B at $60.38$), far surpassing interactive ($44.09$) and camera-conditioned ($37.92$) models. The gap is widest on reference-based kinematics: video foundation models reach a median FVMD of $61.02$ (peaking at LTX~2.3 $79.88$ and LTX~2.5 $78.70$), versus $2.17$ for interactive and $1.08$ for camera-conditioned models. Across the 32 models shared with the static suite, generative quality ($\rho=0.66$) and consistency ($\rho=0.62$) transfer cleanly, whereas static camera control trades off against dynamic physics ($\rho=-0.32$) and FVMD ($\rho=-0.32$). Encouragingly, LingBot-World (quality $84.51$, physics $56.44$, FVMD $50.65$), Infinite-World (consistency $84.21$, physics $50.58$), and three highly controllable models---LingBot-World~2.0 ($87.53$ static camera / $55.83$ physics, top motion accuracy $66.89$), Echo-WM ($94.53$ / $52.79$), and SANA-WM ($92.68$ / $51.46$)---show that viewpoint control and plausible dynamics can be jointly improved.

\paragraph{Long-sequence world generation (30\,s and 60\,s).}
Tables~\ref{tab:leaderboard-long-sequence-30s} and~\ref{tab:leaderboard-long-sequence} expose a sharp divide between local action following and closed-loop spatial memory. Across both horizons ($19$ models at $30\,\mathrm{s}$, $20$ at $60\,\mathrm{s}$), controllability and memory are uncorrelated ($\rho=-0.08$ and $-0.03$), and step-level action accuracy translates only weakly into completed return loops ($\rho=0.27$ and $0.31$ with return-gate pass rate): at $30\,\mathrm{s}$, Matrix-Game~2.0 leads strict and partial action accuracy ($71.00$ and $85.90$) yet passes only $30.42\%$ of return gates, whereas Alaya-EVOKE-Turbo attains the highest pass rate ($60.21\%$) and memory ($62.04$) with strict accuracy of $19.62$. Within control, models follow translation far more accurately than rotation (median $s_t$ $80.14$/$80.72$ vs.\ $s_r$ $65.79$/$49.41$, led on $s_t$ by Infinite-World at $90.51$/$94.18$). Even when excursions close, fine scene recovery remains fragile: at $60\,\mathrm{s}$, Matrix-Game~3.0 achieves the highest return-gate pass rate ($74.58\%$) and strong imaging retention ($89.0$), yet still leaves a quarter of loops incomplete and posts weak geometric closure ($23.70$) and modest rendering recovery ($60.21$). Extensive visual inspection across rollouts (Section~\ref{app:qualitative-failures}, Figure~\ref{fig:qualitative-failures}) reinforces this bottleneck: while models can occasionally recover coarse scene layout under simple back-and-forth translations, spatial memory degrades sharply once trajectories become even moderately complex---such as wide-angle rotations, multi-turn loops, or paths with heavy viewpoint occlusion---where revisited views rarely preserve original geometry or landmarks.

Doubling rollout length from $30\,\mathrm{s}$ to $60\,\mathrm{s}$ across the 19 matched models (Figure~\ref{fig:heatmap}) reveals where long-horizon degradation concentrates and separates models sharply by control interface. The steepest declines occur in rotation adherence $s_r$ (median $-12.50$), dynamic degree ($-8.20$), partial and strict action accuracy ($-5.43$ and $-3.04$), geometric closure ($-3.98$), segment continuity ($-3.33$, falling for 18 models), imaging retention ($-2.56$), and rendering recovery ($-2.10$, falling for 17). By contrast, motion smoothness barely moves (median $-0.02$) while correlating negatively with dynamic degree ($\rho=-0.49$ at $30\,\mathrm{s}$, $-0.35$ at $60\,\mathrm{s}$), confirming that temporal smoothness is partly preserved by diminishing motion. Notably, \emph{discrete-action models are substantially more horizon-robust than continuous-camera models}: the 6 action-conditioned models (Infinite-World, Echo-WM, Matrix-Game~2.0, Zing-0.5, ABot-World, and Matrix-Game~1.0) sustain controllability and rotation tracking across the horizon doubling (median $\Delta\text{Control}=0.00$, $\Delta s_r=-0.22$; Infinite-World holds $s_r$ at $73.3\to 73.9$ and Echo-WM at $72.8\to 74.9$), whereas the 13 camera-pose models deteriorate sharply (median $\Delta\text{Control}=-8.36$, $\Delta s_r=-15.36$, with $s_r$ dropping from $80.1\to 47.0$ on LingBot-World~2.0, $75.4\to 45.3$ on SANA-WM, and $80.8\to 54.8$ on SolarWM-H3).

Cross-suite comparisons further demonstrate that short-clip geometry does not guarantee long-horizon persistence. Across shared models ($n=17$ at $30\,\mathrm{s}$, $n=18$ at $60\,\mathrm{s}$), static multi-view consistency fails to predict long-sequence memory ($\rho=+0.19$ at $30\,\mathrm{s}$, $+0.09$ at $60\,\mathrm{s}$); while static camera control transfers moderately to long-sequence action control ($\rho=+0.48$ at $60\,\mathrm{s}$), it does not predict $60\,\mathrm{s}$ loop completion (return gate $\rho=+0.07$). Thus Matrix-Game~3.0 exhibits low short-clip consistency ($74.55$, match coverage $19.9$) yet leads $60\,\mathrm{s}$ loop completion ($74.58\%$), whereas AlayaWorld achieves $89.70$ static consistency yet collapses in $60\,\mathrm{s}$ motion (dynamic degree $11.55$) and rotation adherence ($s_r=6.38$).

\subsection{Atomic Metric Tables}
\label{app:per-dimension}
The following tables give the atomic scores underlying the static and dynamic dimension summaries; the long-sequence tables in the main text (Tables~\ref{tab:leaderboard-long-sequence-30s} and~\ref{tab:leaderboard-long-sequence}) already report all $17$ metrics. Dynamic controllability consists of a single metric, prompt alignment, reported in the Control column of Table~\ref{tab:leaderboard-image-dynamic}.

\input{tables/leaderboard_new/image_static_quality}
\input{tables/leaderboard_new/image_static_spatiotemporal_consistency}
\input{tables/leaderboard_new/image_static_controllability}

\input{tables/leaderboard_new/image_dynamic_quality}
\input{tables/leaderboard_new/image_dynamic_spatiotemporal_consistency}
\input{tables/leaderboard_new/image_dynamic_physical_plausibility}

%% file: tables/leaderboard_new/source_datasets.tex
\begin{table}[H]
\centering
\caption{\textbf{Scene datasets and collection channels.}
Published image counts and resolutions for public datasets consulted during WorldAtlas curation.}
\label{tab:worldatlas-source-datasets}
\begingroup
\fontsize{9}{11}\selectfont
\setlength{\tabcolsep}{6pt}
\renewcommand{\arraystretch}{1.35}
\arrayrulecolor{oeline}
\begin{tabularx}{\linewidth}{@{}>{\raggedright\arraybackslash}p{.13\linewidth}
  >{\raggedright\arraybackslash}X
  >{\raggedright\arraybackslash}p{.16\linewidth}
  >{\raggedleft\arraybackslash}p{.18\linewidth}r@{}}
\toprule
\rowcolor{oeaccent}
\textbf{Scene type} & \textbf{Dataset / source} & \textbf{Data type} & \textbf{Resolution}
& \makecell{\textbf{Published size}\\\textbf{(\# images)}} \\
\midrule
Indoor & InteriorVerse~\citep{zhu2022interiorverse} & Synthetic & $640\!\times\!480$ & 50,000+ \\
\rowcolor{tabalt}
 & Hypersim~\citep{roberts2021hypersim} & Synthetic & $1024\!\times\!768$ & 74,619 \\
 & SUN-RGBD~\citep{song2015sunrgbd} & Real & Variable & 10,335 \\
\rowcolor{tabalt}
 & Matterport3D~\citep{chang2017matterport3d} & Real & $1280\!\times\!1024$ & 194,400 \\
 & DIODE-indoor\textsuperscript{a}~\citep{vasiljevic2019diode} & Real & $1024\!\times\!768$ & 8,899 \\
\rowcolor{tabalt}
 & ETH3D-indoor\textsuperscript{b}~\citep{schops2017eth3d} & Real & $6048\!\times\!4032$ & 597 \\
\midrule
Outdoor & LHQ-1024~\citep{skorokhodov2021lhq} & Real & $1024\!\times\!1024$ & 90,000 \\
\rowcolor{tabalt}
 & EDEN~\citep{le2021eden} & Synthetic & $640\!\times\!480$ & $>$300,000 \\
 & Argoverse-HD\textsuperscript{a}~\citep{li2020argoversehd} & Real & $1920\!\times\!1200$ & 54,446 \\
\rowcolor{tabalt}
 & DIODE-outdoor\textsuperscript{a}~\citep{vasiljevic2019diode} & Real & $1024\!\times\!768$ & 17,330 \\
 & ETH3D-outdoor\textsuperscript{b}~\citep{schops2017eth3d} & Real & $6048\!\times\!4032$ & 301 \\
\midrule
\rowcolor{oeaccent}
\multicolumn{5}{@{}l@{}}{\textbf{Additional collection channels}} \\
Mixed & Unsplash API~\citep{unsplash_api} & Real photos & Variable & --- \\
\rowcolor{tabalt}
Mixed & Pexels API~\citep{pexels_api} & Photos / videos & Variable & --- \\
Mixed & Pixabay API~\citep{pixabay_api} & Photos / illustrations & Variable & --- \\
\rowcolor{tabalt}
Mixed & Internet search & Images / videos & Variable & --- \\
--- & Private datasets & --- & --- & --- \\
\bottomrule
\end{tabularx}
\endgroup
\vspace{5pt}
\begin{minipage}{\linewidth}
\fontsize{7.4}{9.2}\selectfont\color{oemuted}
Counts describe the published reference pools and the indicated subsets;
WorldAtlas retained-instance statistics are reported separately in
Table~\ref{tab:worldatlas-dataset-statistics}.
Hypersim uses the public release; SUN-RGBD has sensor-dependent resolutions;
LHQ-1024 denotes the fixed-resolution release.
An em dash denotes source-specific metadata or a finite corpus size that has not been reported.\par\vspace{2pt}
\textsuperscript{a}\,DIODE and Argoverse-HD include the publicly released training and validation images.\quad
\textsuperscript{b}\,ETH3D image counts follow the indoor/outdoor pools reported in
WorldScore~\citep[Table~S2]{duan2025worldscore}; resolutions are native DSLR capture sizes.
\end{minipage}
\end{table}

%% file: tables/leaderboard_new/dataset_statistics.tex
\begin{table}[H]
\centering
\caption{\textbf{Dataset Statistics.}
Composition of image inputs and evaluator-side reference videos by task and scene category,
following the hierarchy in Figure~\ref{fig:worldatlas-composition-vocabulary}.}
\label{tab:worldatlas-dataset-statistics}
\begingroup
\fontsize{8.3}{10}\selectfont
\setlength{\tabcolsep}{5pt}
\renewcommand{\arraystretch}{1.09}
\arrayrulecolor{oeline}
\begin{tabularx}{\linewidth}{@{}>{\raggedright\arraybackslash}Xrrrr@{}}
\toprule
\rowcolor{oeaccent}
\textbf{Category} & \multicolumn{3}{c}{\textbf{Image / input entries}} & \makecell{\textbf{Reference}\\\textbf{videos}} \\
\rowcolor{oeaccent}
 & \textbf{Photorealistic} & \textbf{Stylized} & \textbf{Total} & \textbf{Total} \\
\midrule
\rowcolor{oeaccent}\multicolumn{5}{l}{\textbf{Static worlds / Indoor}} \\
Dining spaces & 169 & 169 & 338 & 400 \\
\rowcolor{tabalt}Living spaces & 169 & 169 & 338 & 400 \\
Passageways & 168 & 168 & 336 & 400 \\
\rowcolor{tabalt}Public spaces & 169 & 169 & 338 & \textemdash \\
Workspaces & 169 & 169 & 338 & 400 \\
\textbf{Indoor subtotal} & \textbf{844} & \textbf{844} & \textbf{1,688} & \textbf{1,600} \\
\addlinespace[3pt]
\rowcolor{oeaccent}\multicolumn{5}{l}{\textbf{Static worlds / Outdoor}} \\
\rowcolor{tabalt}Public spaces & \textemdash & \textemdash & \textemdash & 400 \\
Aquatic landscape & 169 & 169 & 338 & 400 \\
\rowcolor{tabalt}City & 169 & 168 & 337 & 400 \\
Suburb & 165 & 168 & 333 & 400 \\
\rowcolor{tabalt}Terrestrial landscape & 169 & 169 & 338 & 400 \\
Verdant landscape & 169 & 169 & 338 & 400 \\
\textbf{Outdoor subtotal} & \textbf{841} & \textbf{843} & \textbf{1,684} & \textbf{2,400} \\
\textbf{Static total} & \textbf{1,685} & \textbf{1,687} & \textbf{3,372} & \textbf{4,000} \\
\addlinespace[3pt]
\rowcolor{oeaccent}\multicolumn{5}{l}{\textbf{Dynamic worlds}} \\
\rowcolor{tabalt}Articulated & 169 & 169 & 338 & 444 \\
Deformable & 169 & 169 & 338 & 82 \\
\rowcolor{tabalt}Fluid & 169 & 169 & 338 & 195 \\
Multi-motion & 168 & 169 & 337 & 53 \\
\rowcolor{tabalt}Rigid & 108 & 169 & 277 & 187 \\
\textbf{Dynamic total} & \textbf{783} & \textbf{845} & \textbf{1,628} & \textbf{961} \\
\addlinespace[3pt]
\rowcolor{oeaccent}\multicolumn{5}{l}{\textbf{Memory / Long-sequence evaluation}} \\
30\,s & 388 & 92 & 480 & \textemdash \\
60\,s & 407 & 73 & 480 & \textemdash \\
\textbf{Memory total} & \textbf{795} & \textbf{165} & \textbf{960} & \textemdash \\
\midrule
\rowcolor{oeaccent}
\textbf{All listed entries} & \textbf{3,263} & \textbf{2,697} & \textbf{5,960} & \textbf{4,961} \\
\bottomrule
\end{tabularx}
\endgroup
\vspace{4pt}
\begin{minipage}{\linewidth}
\fontsize{7.4}{9.2}\selectfont\color{oemuted}
The 5,960 image/input entries comprise 5,000 core specifications (3,372 static, 1,628 dynamic) and 960 memory inputs (480 per duration); with the 4,961 evaluator-side reference videos, which are not generation tasks, they total 10,921 asset entries. The 961 dynamic reference videos include both photorealistic and stylized clips (Figure~\ref{fig:photorealistic-dynamic-world-videos}) and are reported as unsplit totals in the summary inventory. Entries linked by stylization or duration may share scene content, so counts do not measure independent worlds. Public spaces is indoor for images and outdoor for videos. An em dash denotes an absent category; masks and annotations are not counted.
\end{minipage}
\end{table}

%% file: tables/leaderboard_new/metric_composition.tex
\begin{table}[!htbp]
\centering
\caption{\textbf{Published metric composition.} Metric counts and the resulting dimension weights in Overall when all metrics are available.}
\label{tab:metric-composition}
\begingroup
\fontsize{8.2}{9.8}\selectfont
\setlength{\tabcolsep}{3pt}
\renewcommand{\arraystretch}{1.05}
\arrayrulecolor{oeline}
\begin{tabularx}{\textwidth}{@{}>{\raggedright\arraybackslash}Xrrrrrr@{}}
\toprule
\rowcolor{oeaccent} \textbf{Suite} & \textbf{Quality} & \textbf{Consistency} & \textbf{Physics} & \textbf{Control} & \textbf{Memory} & \textbf{Total} \\
\midrule
Image Static & 9 (45.0\%) & 9 (45.0\%) & \textemdash & 2 (10.0\%) & \textemdash & 20 \\
\rowcolor{tabalt}Image Dynamic & 9 (47.4\%) & 3 (15.8\%) & 6 (31.6\%) & 1 (5.3\%) & \textemdash & 19 \\
Long Sequence (30s) & 7 (41.2\%) & \textemdash & \textemdash & 4 (23.5\%) & 6 (35.3\%) & 17 \\
\rowcolor{tabalt}Long Sequence (60s) & 7 (41.2\%) & \textemdash & \textemdash & 4 (23.5\%) & 6 (35.3\%) & 17 \\
\bottomrule
\end{tabularx}
\par\vspace{6pt}
\begin{minipage}{\textwidth}
\fontsize{7.4}{9.2}\selectfont\color{oemuted}
Each atomic metric has equal weight. An em dash denotes a dimension not published for that suite.

\end{minipage}
\endgroup
\end{table}

%% file: tables/leaderboard_new/model_details.tex
\begingroup
\fontsize{8.2}{10.4}\selectfont
\setlength{\tabcolsep}{2.4pt}
\renewcommand{\arraystretch}{1.12}
\setlength{\LTleft}{\fill}
\setlength{\LTright}{\fill}
\arrayrulecolor{oeline}
\begin{longtable}{@{}>{\raggedright\arraybackslash}p{.342\textwidth}>{\raggedleft\arraybackslash}p{.095\textwidth}>{\centering\arraybackslash}p{.05\textwidth}>{\raggedleft\arraybackslash}p{.06\textwidth}>{\centering\arraybackslash}p{.07\textwidth}>{\centering\arraybackslash}p{.045\textwidth}>{\raggedleft\arraybackslash}p{.14\textwidth}>{\raggedleft\arraybackslash}p{.08\textwidth}>{\raggedleft\arraybackslash}p{.04\textwidth}@{}}
\caption{\textbf{Further details of the world generation models in our benchmark.}}
\label{tab:world-generation-model-details}\\
\toprule
\rowcolor{oeaccent}
\textbf{Model / variant} & \textbf{Params.} & \textbf{Mode} & \textbf{Steps} & \textbf{Control} & \textbf{Suite} & \textbf{Resolution} & \makecell{\textbf{Length}\\\textbf{(s)}} & \textbf{FPS} \\
\midrule
\endfirsthead
\caption[]{\textbf{Further details of the world generation models, continued.}}\\
\toprule
\rowcolor{oeaccent}
\textbf{Model / variant} & \textbf{Params.} & \textbf{Mode} & \textbf{Steps} & \textbf{Control} & \textbf{Suite} & \textbf{Resolution} & \makecell{\textbf{Length}\\\textbf{(s)}} & \textbf{FPS} \\
\midrule
\endhead
\midrule
\multicolumn{9}{r@{}}{\small\itshape Continued on the next page.}\\
\endfoot
\bottomrule
\multicolumn{9}{@{}p{\textwidth}@{}}{\vspace{3pt}\fontsize{7.4}{9.2}\selectfont\color{oemuted}\textbf{Suite} identifies the representative output profile reported here among each entry's available suites (IS, image static; ID, image dynamic; 30, 30\,s; 60, 60\,s); resolution, length, and FPS describe the published outputs in that suite. \textbf{Mode:} Bi, bidirectional; AR, autoregressive; 3D, scene rendering. \textbf{Steps} are per inference window. \textbf{Params.} are billions of generator parameters; A denotes active parameters, and N/A denotes a multi-component 3D pipeline. \textbf{Control} records the benchmark input interface.}\\
\endlastfoot
\rowcolor{oeaccent}\multicolumn{9}{@{}l@{}}{\textbf{Video foundation models}} \\*
CogVideo-\allowbreak X1.5 5B & 5B & Bi & 50 & Text & IS & $1360\!\times\!768$ & 5.06 & 16 \\
\rowcolor{tabalt}Cosmos3-\allowbreak Nano & 16B & Bi & 35 & Text & IS & $1280\!\times\!720$ & 7.88 & 24 \\
Helios-\allowbreak Distilled & 14B & AR & 6 & Text & IS & $640\!\times\!384$ & 5.00 & 24 \\
\rowcolor{tabalt}LingBot-\allowbreak Video-\allowbreak Dense-\allowbreak 1.3B & 1.3B & Bi & 40 & Text & IS & $832\!\times\!480$ & 5.04 & 24 \\
LingBot-\allowbreak Video-\allowbreak MoE-\allowbreak 30B & \makecell[r]{30B\\A3B} & Bi & 40 & Text & IS & $832\!\times\!480$ & 5.04 & 24 \\
\rowcolor{tabalt}LongCat-\allowbreak Video & 13.6B & Bi & 50 & Text & IS & $1080\!\times\!720$ & 6.20 & 15 \\
LTX 2.3 & 22B & Bi & 8+3 & Text & IS & $768\!\times\!512$ & 4.84 & 25 \\
\rowcolor{tabalt}LTX 2.5 & 22B & Bi & 8+3 & Text & IS & $768\!\times\!512$ & 5.04 & 24 \\
MiniMax-\allowbreak H3-\allowbreak FL2VA & 33B & Bi & 50 & Text & IS & $1344\!\times\!768$ & 5.17 & 24 \\
\rowcolor{tabalt}Wan 2.2 TI2V-\allowbreak 5B & 5B & Bi & 50 & Text & IS & $1152\!\times\!768$ & 5.04 & 24 \\
\rowcolor{oeaccent}\multicolumn{9}{@{}l@{}}{\textbf{Camera- and geometry-conditioned video models}} \\*
AC3D & 5B & Bi & 50 & Camera & IS & $720\!\times\!480$ & 6.12 & 8 \\
\rowcolor{tabalt}GEN3C & 7B & Bi & 35 & Camera & IS & $1280\!\times\!704$ & 5.04 & 24 \\
RealCam-\allowbreak I2V & 5B & Bi & 25 & Camera & ID & $896\!\times\!512$ & 5.06 & 16 \\
\rowcolor{tabalt}SANA-\allowbreak WM & 1.6B & Bi & 60 & Camera & IS & $1280\!\times\!704$ & 10.00 & 16 \\
Stable Virtual Camera & 1.3B & Bi & 50 & Camera & IS & $576\!\times\!576$ & 6.08 & 12 \\
\rowcolor{tabalt}Warp-\allowbreak as-\allowbreak History & 14B & AR & 6 & Camera & IS & $640\!\times\!384$ & 6.06 & 16 \\
\rowcolor{oeaccent}\multicolumn{9}{@{}l@{}}{\textbf{Explicit 3D scene generators}} \\*
FlashWorld & 5B & Bi & 4 & Camera & IS & $704\!\times\!480$ & 5.00 & 24 \\
\rowcolor{tabalt}LucidDreamer & N/A & 3D & 50 & Text & IS & $512\!\times\!512$ & 6.67 & 60 \\
Lyra 2.0 & 14B & Bi & 35 & Camera & IS & $832\!\times\!480$ & 5.06 & 16 \\
\rowcolor{oeaccent}\multicolumn{9}{@{}l@{}}{\textbf{Interactive video world models}} \\*
\rowcolor{tabalt}ABot-\allowbreak World & 5B & AR & 4 & Action & IS & $1280\!\times\!704$ & 4.75 & 12 \\
Alaya-\allowbreak EVOKE & 14.3B & AR & 3 & Camera & IS & $640\!\times\!384$ & 10.38 & 24 \\
\rowcolor{tabalt}Alaya-\allowbreak EVOKE-\allowbreak Turbo & 14.3B & AR & 3 & Camera & IS & $640\!\times\!384$ & 10.38 & 24 \\
AlayaWorld 1.1 DMD & 22B & AR & 4 & Camera & IS & $960\!\times\!544$ & 5.38 & 24 \\
\rowcolor{tabalt}AlayaWorld & 15B & AR & 4 & Camera & IS & $960\!\times\!544$ & 5.33 & 24 \\
Astra & 1.3B & AR & 50 & Camera & IS & $832\!\times\!480$ & 4.85 & 20 \\
\rowcolor{tabalt}Astronex-\allowbreak World & 5B & AR & 8 & Camera & IS & $832\!\times\!480$ & 5.21 & 24 \\
DreamX-\allowbreak World & 5B & Bi & 50 & Camera & IS & $1280\!\times\!704$ & 5.04 & 24 \\
\rowcolor{tabalt}Echo-\allowbreak WM & 22B & Bi & 30 & Action & IS & $1280\!\times\!704$ & 10.04 & 24 \\
HY-\allowbreak WorldPlay & 8B & AR & 4 & Camera & 30 & $832\!\times\!480$ & 30.54 & 24 \\
\rowcolor{tabalt}HY-\allowbreak WorldPlay AR & 8B & AR & 4 & Camera & IS & $832\!\times\!480$ & 5.21 & 24 \\
HY-\allowbreak WorldPlay AR Distilled & 8B & AR & 4 & Camera & IS & $832\!\times\!480$ & 5.21 & 24 \\
\rowcolor{tabalt}HY-\allowbreak WorldPlay AR-\allowbreak RL & 8B & AR & 4 & Camera & IS & $832\!\times\!480$ & 5.21 & 24 \\
Infinite-\allowbreak World & 1.3B & AR & 30 & Action & IS & $768\!\times\!512$ & 5.00 & 30 \\
\rowcolor{tabalt}LingBot-\allowbreak World & A14B & Bi & 70 & Camera & IS & $768\!\times\!512$ & 5.06 & 16 \\
LingBot-\allowbreak World-\allowbreak Fast & A14B & AR & 4 & Camera & 30 & $768\!\times\!512$ & 29.81 & 16 \\
\rowcolor{tabalt}LingBot-\allowbreak World 2.0 & 14B & AR & 4 & Camera & IS & $832\!\times\!464$ & 5.06 & 16 \\
Matrix-Game 1.0 & 17B & AR & 20 & Action & 30 & $1280\!\times\!720$ & 30.06 & 16 \\
\rowcolor{tabalt}Matrix-Game 2.0 & 1.8B & AR & 3 & Action & IS & $640\!\times\!352$ & 5.00 & 12 \\
Matrix-Game 3.0 & 5B & AR & 3 & Action & ID & $1280\!\times\!704$ & 5.00 & 17 \\
\rowcolor{tabalt}Matrix-Game 3.5 & 5B & Bi & 25 & Camera & IS & $1280\!\times\!704$ & 5.31 & 16 \\
SolarWM & 5B & AR & 4 & Camera & IS & $864\!\times\!480$ & 5.06 & 16 \\
\rowcolor{tabalt}SolarWM-\allowbreak H3 & 33B & AR & 4 & Camera & IS & $1344\!\times\!768$ & 5.00 & 24 \\
YUME & 5B & Bi & 4 & Text & IS & $1280\!\times\!704$ & 5.00 & 16 \\
\rowcolor{tabalt}Zing-\allowbreak 0.5 & 5B & AR & 4 & Action & IS & $832\!\times\!480$ & 5.04 & 24 \\
\end{longtable}
\endgroup

%% file: tables/leaderboard_new/image_static_quality.tex
\begin{table}[!htbp]
\centering
\caption{\textbf{Image Static: Generative quality.} 41 models ranked by the mean of the 9 published metrics.}
\label{tab:leaderboard-image-static-quality}
\begingroup
\fontsize{8.3}{9.9}\selectfont
\setlength{\tabcolsep}{3pt}
\renewcommand{\arraystretch}{1.05}
\arrayrulecolor{oeline}
\begin{tabularx}{\textwidth}{@{}r>{\raggedright\arraybackslash}Xrrrrrrrrrr@{}}
\toprule
\rowcolor{oeaccent} \textbf{\#} & \textbf{Model} & \textbf{Domain} & \multicolumn{9}{c}{\textbf{Individual metrics} $\uparrow$} \\
\cmidrule(lr){4-12}
 & & $\uparrow$ & IQ & PQ & HPS & Style & Sharp & Bright & Temp & Flicker & JEDi \\
\midrule
1 & SolarWM-\allowbreak H3 & \LBbest{83.74} & \LBsecond{74.93} & 55.79 & 45.60 & 94.70 & \LBbest{95.59} & 98.13 & \LBbest{98.78} & 91.32 & 98.77 \\
\rowcolor{tabalt}2 & LingBot-\allowbreak World & \LBsecond{83.62} & 74.08 & \LBbest{61.32} & \LBbest{58.00} & 87.73 & 92.60 & 94.81 & 94.63 & 90.63 & 98.75 \\
3 & FlashWorld & 82.61 & 73.49 & 57.84 & 39.46 & 95.97 & 92.23 & 97.79 & 98.35 & 89.88 & 98.49 \\
\rowcolor{tabalt}4 & HY-\allowbreak WorldPlay AR Distilled & 82.47 & 73.75 & 56.41 & 40.59 & \LBsecond{96.28} & 88.03 & \LBsecond{98.39} & 98.30 & 91.31 & 99.17 \\
5 & Helios-\allowbreak Distilled & 82.40 & 71.36 & 55.72 & 39.05 & 92.19 & \LBsecond{94.09} & 97.86 & 97.73 & \LBbest{95.53} & 98.09 \\
\rowcolor{tabalt}6 & Wan 2.2 TI2V-\allowbreak 5B & 82.20 & 73.98 & 58.58 & 50.64 & 88.16 & 89.03 & 94.34 & 94.19 & 92.45 & 98.42 \\
7 & Astronex-\allowbreak World & 81.47 & 71.02 & 56.47 & 38.94 & 91.37 & 90.56 & 96.64 & 96.75 & 92.77 & 98.67 \\
\rowcolor{tabalt}8 & Cosmos3-\allowbreak Nano & 81.00 & 74.13 & 57.97 & 55.51 & 87.64 & 82.20 & 92.33 & 92.80 & 87.64 & 98.77 \\
9 & AlayaWorld 1.1 DMD & 80.77 & 74.78 & 56.89 & 35.51 & 85.04 & 87.82 & \LBbest{98.41} & \LBsecond{98.63} & 91.43 & 98.38 \\
\rowcolor{tabalt}10 & Warp-\allowbreak as-\allowbreak History & 80.60 & 73.24 & 56.77 & 36.09 & 92.48 & 90.79 & 93.55 & 94.85 & 89.06 & 98.57 \\
11 & LongCat-\allowbreak Video & 80.47 & 74.73 & 56.27 & \LBsecond{55.79} & 86.81 & 77.00 & 91.69 & 93.64 & 88.88 & 99.40 \\
\rowcolor{tabalt}12 & AlayaWorld & 80.01 & 72.30 & 51.19 & 30.61 & \LBbest{96.58} & 82.17 & 97.83 & 98.59 & 93.51 & 97.28 \\
13 & Zing-\allowbreak 0.5 & 79.93 & 72.59 & 53.72 & 35.09 & 93.18 & 81.33 & 96.47 & 97.44 & 90.78 & 98.77 \\
\rowcolor{tabalt}14 & Alaya-\allowbreak EVOKE-\allowbreak Turbo & 79.87 & 72.46 & 58.99 & 37.59 & 88.49 & 90.96 & 93.32 & 93.07 & 85.31 & 98.67 \\
15 & LingBot-\allowbreak World 2.0 & 79.39 & 73.85 & 58.64 & 43.88 & 87.78 & 90.11 & 89.23 & 85.82 & 86.29 & 98.95 \\
\rowcolor{tabalt}16 & HY-\allowbreak WorldPlay AR-\allowbreak RL & 79.08 & 74.86 & 55.55 & 35.16 & 89.81 & 85.24 & 92.31 & 92.55 & 87.02 & 99.23 \\
17 & LTX 2.5 & 78.97 & 70.48 & 54.20 & 37.27 & 82.89 & 82.97 & 96.37 & 97.41 & 89.83 & 99.33 \\
\rowcolor{tabalt}18 & Alaya-\allowbreak EVOKE & 78.87 & 72.98 & 58.49 & 39.46 & 88.74 & 89.87 & 89.09 & 86.40 & 86.00 & 98.75 \\
19 & GEN3C & 78.78 & 73.28 & 50.94 & 35.41 & 94.01 & 72.10 & 97.38 & 97.00 & 90.09 & 98.81 \\
\rowcolor{tabalt}20 & SolarWM & 78.70 & 73.22 & 56.47 & 32.97 & 87.23 & 83.39 & 93.74 & 94.54 & 87.73 & 98.98 \\
21 & MiniMax-\allowbreak H3-\allowbreak FL2VA & 78.62 & 74.01 & 52.76 & 37.74 & 83.45 & 79.51 & 95.84 & 96.56 & 88.92 & 98.80 \\
\rowcolor{tabalt}22 & Stable Virtual Camera & 78.21 & 67.86 & 55.63 & 31.32 & 90.02 & 82.72 & 93.34 & 95.56 & 89.41 & 98.07 \\
23 & Matrix-Game 3.5 & 77.90 & 74.57 & 51.47 & 33.68 & 93.77 & 76.20 & 92.96 & 89.62 & 90.03 & 98.77 \\
\rowcolor{tabalt}24 & Matrix-Game 1.0 & 76.95 & 73.04 & 54.52 & 41.48 & 81.53 & 70.14 & 90.58 & 90.86 & 92.12 & 98.27 \\
25 & Echo-\allowbreak WM & 76.80 & 74.35 & 51.51 & 29.85 & 82.59 & 81.98 & 92.18 & 94.27 & 85.59 & 98.89 \\
\rowcolor{tabalt}26 & LTX 2.3 & 76.57 & 71.04 & 53.94 & 37.03 & 76.76 & 74.91 & 93.09 & 94.71 & 88.35 & 99.27 \\
27 & LucidDreamer & 76.51 & 71.05 & 53.39 & 29.53 & 90.51 & 86.98 & 88.53 & 91.89 & 79.44 & 97.27 \\
\rowcolor{tabalt}28 & Infinite-\allowbreak World & 76.40 & 73.73 & \LBsecond{59.35} & 41.16 & 78.91 & 75.30 & 84.19 & 88.11 & 87.98 & 98.91 \\
29 & AC3D & 76.26 & 66.94 & 54.75 & 35.29 & 86.77 & 62.74 & 96.15 & 91.71 & \LBsecond{93.74} & 98.22 \\
\rowcolor{tabalt}30 & CogVideo-\allowbreak X1.5 5B & 76.03 & 74.83 & 54.96 & 49.68 & 74.02 & 54.32 & 92.31 & 92.91 & 92.35 & 98.93 \\
31 & SANA-\allowbreak WM & 75.89 & \LBbest{75.72} & 51.80 & 38.24 & 63.57 & 78.10 & 94.17 & 96.05 & 86.53 & 98.82 \\
\rowcolor{tabalt}32 & HY-\allowbreak WorldPlay AR & 75.81 & 69.47 & 53.52 & 33.76 & 85.46 & 67.03 & 91.64 & 92.90 & 88.96 & \LBbest{99.58} \\
33 & LingBot-\allowbreak Video-\allowbreak MoE-\allowbreak 30B & 75.54 & 71.77 & 51.33 & 28.97 & 85.36 & 80.17 & 89.10 & 89.97 & 84.49 & 98.70 \\
\rowcolor{tabalt}34 & YUME & 75.49 & 74.59 & 53.64 & 36.51 & 84.09 & 61.55 & 86.11 & 92.47 & 91.03 & \LBsecond{99.42} \\
35 & Matrix-Game 2.0 & 74.97 & 68.70 & 52.39 & 29.33 & 89.69 & 76.31 & 84.51 & 87.56 & 87.99 & 98.24 \\
\rowcolor{tabalt}36 & Lyra 2.0 & 74.65 & 73.26 & 53.92 & 31.92 & 85.01 & 64.32 & 84.50 & 91.52 & 88.62 & 98.79 \\
37 & Astra & 74.32 & 68.54 & 51.78 & 28.33 & 89.43 & 66.50 & 87.40 & 89.47 & 88.57 & 98.82 \\
\rowcolor{tabalt}38 & Matrix-Game 3.0 & 73.50 & 72.38 & 48.63 & 30.16 & 78.98 & 72.02 & 84.45 & 89.93 & 86.12 & 98.80 \\
39 & DreamX-\allowbreak World & 73.47 & 72.93 & 53.20 & 30.49 & 82.28 & 66.45 & 77.00 & 92.60 & 87.74 & 98.54 \\
\rowcolor{tabalt}40 & LingBot-\allowbreak Video-\allowbreak Dense-\allowbreak 1.3B & 68.08 & 65.97 & 47.50 & 27.67 & 75.09 & 53.64 & 74.93 & 81.98 & 86.74 & 99.15 \\
41 & ABot-\allowbreak World & 66.42 & 67.19 & 45.88 & 28.79 & 78.35 & 36.53 & 74.04 & 79.68 & 89.00 & 98.34 \\
\bottomrule
\end{tabularx}
\endgroup
\vspace{3pt}
\begin{minipage}{\textwidth}
\fontsize{7.2}{8.8}\selectfont\color{oemuted}
\LBlegend\ \textbf{Metrics:} IQ, image quality; PQ, perceptual quality; HPS, normalized HPSv3; Style, style consistency; Sharp, sharpness retention; Bright, brightness distribution consistency; Temp, color temperature consistency; Flicker, temporal flickering score; JEDi, JEDi score.
\end{minipage}
\end{table}

%% file: tables/leaderboard_new/image_static_spatiotemporal_consistency.tex
\begin{table}[!htbp]
\centering
\caption{\textbf{Image Static: Spatiotemporal consistency.} 41 models ranked by the mean of the 9 published metrics.}
\label{tab:leaderboard-image-static-spatiotemporal-consistency}
\begingroup
\fontsize{8.3}{9.9}\selectfont
\setlength{\tabcolsep}{3pt}
\renewcommand{\arraystretch}{1.05}
\arrayrulecolor{oeline}
\begin{tabularx}{\textwidth}{@{}r>{\raggedright\arraybackslash}Xrrrrrrrrrr@{}}
\toprule
\rowcolor{oeaccent} \textbf{\#} & \textbf{Model} & \textbf{Domain} & \multicolumn{9}{c}{\textbf{Individual metrics} $\uparrow$} \\
\cmidrule(lr){4-12}
 & & $\uparrow$ & Reproj. & MEt3R & Geom. & Photo. & Epi. & Inlier & Match & Flow & BG \\
\midrule
1 & FlashWorld & \LBbest{90.28} & 84.33 & 99.11 & 98.44 & 90.37 & \LBbest{98.69} & \LBbest{97.32} & \LBbest{53.28} & 92.93 & 98.07 \\
\rowcolor{tabalt}2 & Helios-\allowbreak Distilled & \LBsecond{90.27} & \LBsecond{89.25} & 99.18 & \LBbest{98.97} & \LBbest{92.03} & 97.78 & \LBsecond{96.78} & 50.33 & 89.41 & \LBbest{98.74} \\
3 & AlayaWorld & 89.70 & 87.12 & \LBbest{99.36} & \LBsecond{98.87} & \LBsecond{91.79} & 96.95 & 94.65 & 47.06 & \LBsecond{93.24} & 98.23 \\
\rowcolor{tabalt}4 & SolarWM-\allowbreak H3 & 89.23 & 86.43 & 99.19 & 98.85 & 89.60 & 97.56 & 96.40 & 46.35 & 90.35 & \LBsecond{98.33} \\
5 & Matrix-Game 3.5 & 89.18 & 83.73 & 98.89 & 98.70 & 89.59 & 97.60 & 95.84 & \LBsecond{53.24} & 87.23 & 97.82 \\
\rowcolor{tabalt}6 & AlayaWorld 1.1 DMD & 88.80 & 86.09 & \LBsecond{99.32} & 98.75 & 89.34 & 97.15 & 95.47 & 41.70 & 93.18 & 98.17 \\
7 & Wan 2.2 TI2V-\allowbreak 5B & 88.71 & 87.51 & 99.07 & 98.81 & 89.74 & 97.53 & 94.03 & 48.81 & 85.09 & 97.77 \\
\rowcolor{tabalt}8 & Warp-\allowbreak as-\allowbreak History & 88.44 & 86.65 & 98.59 & 98.72 & 89.63 & 96.50 & 93.71 & 41.08 & \LBbest{93.60} & 97.46 \\
9 & HY-\allowbreak WorldPlay AR Distilled & 88.33 & 83.15 & 99.23 & 98.65 & 89.70 & 96.91 & 93.81 & 42.75 & 92.71 & 98.10 \\
\rowcolor{tabalt}10 & GEN3C & 87.69 & 79.56 & 99.05 & 98.61 & 89.98 & 97.33 & 93.70 & 46.87 & 86.45 & 97.62 \\
11 & Cosmos3-\allowbreak Nano & 87.11 & 83.07 & 99.00 & 97.99 & 86.42 & 97.24 & 94.06 & 45.01 & 84.15 & 97.07 \\
\rowcolor{tabalt}12 & LTX 2.5 & 86.84 & 81.69 & 98.65 & 98.15 & 88.98 & 96.51 & 93.31 & 40.20 & 86.38 & 97.69 \\
13 & Infinite-\allowbreak World & 86.74 & 83.43 & 98.86 & 98.25 & 89.75 & 95.59 & 90.51 & 34.99 & 92.53 & 96.76 \\
\rowcolor{tabalt}14 & Zing-\allowbreak 0.5 & 86.57 & 80.95 & 98.93 & 97.94 & 89.34 & 96.62 & 94.20 & 36.47 & 87.16 & 97.54 \\
15 & LingBot-\allowbreak World & 86.53 & 84.71 & 98.79 & 98.64 & 89.81 & 96.91 & 91.39 & 41.79 & 78.78 & 97.97 \\
\rowcolor{tabalt}16 & LucidDreamer & 86.39 & \LBbest{90.17} & 98.85 & 98.20 & 87.20 & \LBsecond{97.83} & 92.55 & 30.61 & 89.35 & 92.79 \\
17 & Astronex-\allowbreak World & 86.28 & 76.63 & 98.88 & 97.82 & 88.54 & 97.06 & 94.36 & 43.65 & 82.01 & 97.61 \\
\rowcolor{tabalt}18 & CogVideo-\allowbreak X1.5 5B & 86.23 & 79.19 & 99.16 & 98.33 & 87.11 & 97.33 & 93.40 & 45.22 & 78.16 & 98.16 \\
19 & SolarWM & 86.04 & 80.63 & 98.43 & 98.34 & 87.59 & 96.72 & 93.01 & 40.99 & 81.59 & 97.03 \\
\rowcolor{tabalt}20 & LTX 2.3 & 85.63 & 81.44 & 98.49 & 98.08 & 88.45 & 96.47 & 90.46 & 39.93 & 80.73 & 96.59 \\
21 & Matrix-Game 1.0 & 85.54 & 83.53 & 98.47 & 98.41 & 88.71 & 97.48 & 92.28 & 49.18 & 64.40 & 97.39 \\
\rowcolor{tabalt}22 & MiniMax-\allowbreak H3-\allowbreak FL2VA & 85.02 & 80.25 & 98.68 & 97.80 & 86.12 & 97.60 & 95.04 & 43.77 & 68.39 & 97.52 \\
23 & LongCat-\allowbreak Video & 84.92 & 80.16 & 98.79 & 98.28 & 86.77 & 96.85 & 91.64 & 41.24 & 72.76 & 97.76 \\
\rowcolor{tabalt}24 & Stable Virtual Camera & 84.89 & 85.08 & 98.50 & 98.65 & 89.24 & 95.19 & 87.19 & 25.79 & 86.80 & 97.58 \\
25 & HY-\allowbreak WorldPlay AR-\allowbreak RL & 84.61 & 77.19 & 98.62 & 98.03 & 86.00 & 96.10 & 90.54 & 32.98 & 85.46 & 96.60 \\
\rowcolor{tabalt}26 & AC3D & 84.22 & 77.61 & 98.68 & 97.91 & 89.76 & 95.96 & 87.47 & 34.54 & 78.46 & 97.56 \\
27 & Lyra 2.0 & 84.06 & 79.85 & 98.40 & 97.74 & 86.91 & 96.39 & 90.28 & 35.11 & 75.50 & 96.36 \\
\rowcolor{tabalt}28 & YUME & 83.61 & 75.22 & 98.68 & 97.36 & 88.00 & 96.44 & 91.50 & 39.50 & 68.32 & 97.47 \\
29 & HY-\allowbreak WorldPlay AR & 82.88 & 76.02 & 98.21 & 97.56 & 87.68 & 96.48 & 88.76 & 34.55 & 70.60 & 96.07 \\
\rowcolor{tabalt}30 & SANA-\allowbreak WM & 82.36 & 76.87 & 98.54 & 97.25 & 85.19 & 96.27 & 90.41 & 26.77 & 73.38 & 96.56 \\
31 & Alaya-\allowbreak EVOKE & 82.26 & 77.03 & 98.99 & 97.35 & 85.70 & 95.20 & 84.44 & 18.35 & 87.75 & 95.55 \\
\rowcolor{tabalt}32 & Alaya-\allowbreak EVOKE-\allowbreak Turbo & 82.24 & 78.43 & 98.81 & 97.12 & 84.21 & 95.50 & 86.84 & 19.11 & 85.15 & 95.03 \\
33 & Astra & 82.00 & 71.39 & 98.04 & 97.15 & 88.27 & 95.51 & 86.74 & 29.57 & 76.02 & 95.31 \\
\rowcolor{tabalt}34 & LingBot-\allowbreak World 2.0 & 81.84 & 79.24 & 97.98 & 97.54 & 86.20 & 96.33 & 89.48 & 30.21 & 63.02 & 96.53 \\
35 & DreamX-\allowbreak World & 81.34 & 75.77 & 98.36 & 97.19 & 85.90 & 96.31 & 89.02 & 29.05 & 63.99 & 96.45 \\
\rowcolor{tabalt}36 & Echo-\allowbreak WM & 80.43 & 73.29 & 98.27 & 96.76 & 85.33 & 96.40 & 89.55 & 22.58 & 66.17 & 95.50 \\
37 & LingBot-\allowbreak Video-\allowbreak MoE-\allowbreak 30B & 79.62 & 73.00 & 97.63 & 96.98 & 82.85 & 95.15 & 81.78 & 24.98 & 69.00 & 95.25 \\
\rowcolor{tabalt}38 & LingBot-\allowbreak Video-\allowbreak Dense-\allowbreak 1.3B & 78.37 & 66.21 & 97.62 & 96.23 & 84.43 & 95.20 & 81.59 & 27.86 & 61.89 & 94.33 \\
39 & Matrix-Game 2.0 & 76.63 & 64.56 & 97.05 & 96.96 & 86.46 & 94.82 & 80.08 & 20.58 & 53.66 & 95.49 \\
\rowcolor{tabalt}40 & Matrix-Game 3.0 & 74.55 & 62.85 & 96.73 & 96.70 & 84.95 & 95.77 & 85.13 & 19.89 & 33.77 & 95.17 \\
41 & ABot-\allowbreak World & 71.75 & 71.74 & 95.41 & 96.26 & 86.99 & 95.23 & 75.91 & 14.12 & 16.20 & 93.84 \\
\bottomrule
\end{tabularx}
\endgroup
\vspace{3pt}
\begin{minipage}{\textwidth}
\fontsize{7.2}{8.8}\selectfont\color{oemuted}
\LBlegend\ \textbf{Metrics:} Reproj., reprojection score; MEt3R, MEt3R consistency; Geom., geometric consistency; Photo., photometric consistency; Epi., epipolar geometry score; Inlier, epipolar inlier rate; Match, feature-match coverage; Flow, optical-flow consistency; BG, background consistency.
\end{minipage}
\end{table}

%% file: tables/leaderboard_new/image_static_controllability.tex
\begin{table}[!htbp]
\centering
\caption{\textbf{Image Static: Controllability.} 41 models ranked by the mean of the 2 published metrics.}
\label{tab:leaderboard-image-static-controllability}
\begingroup
\fontsize{8.8}{10.4}\selectfont
\setlength{\tabcolsep}{3pt}
\renewcommand{\arraystretch}{1.05}
\arrayrulecolor{oeline}
\begin{tabularx}{\textwidth}{@{}r>{\raggedright\arraybackslash}Xrrr@{}}
\toprule
\rowcolor{oeaccent} \textbf{\#} & \textbf{Model} & \textbf{Domain} & \multicolumn{2}{c}{\textbf{Individual metrics} $\uparrow$} \\
\cmidrule(lr){4-5}
 & & $\uparrow$ & Prompt & Camera \\
\midrule
1 & DreamX-\allowbreak World & \LBbest{61.57} & 27.57 & \LBbest{95.57} \\
\rowcolor{tabalt}2 & Echo-\allowbreak WM & \LBsecond{61.10} & 27.66 & \LBsecond{94.53} \\
3 & SANA-\allowbreak WM & 60.42 & 28.17 & 92.68 \\
\rowcolor{tabalt}4 & Alaya-\allowbreak EVOKE-\allowbreak Turbo & 60.06 & 28.08 & 92.03 \\
5 & Alaya-\allowbreak EVOKE & 59.81 & \LBbest{28.46} & 91.16 \\
\rowcolor{tabalt}6 & Matrix-Game 3.0 & 58.80 & 26.13 & 91.46 \\
7 & FlashWorld & 58.64 & 27.23 & 90.05 \\
\rowcolor{tabalt}8 & Lyra 2.0 & 58.12 & 27.85 & 88.38 \\
9 & LingBot-\allowbreak World 2.0 & 57.52 & 27.52 & 87.53 \\
\rowcolor{tabalt}10 & Stable Virtual Camera & 57.48 & 27.19 & 87.76 \\
11 & Matrix-Game 2.0 & 57.22 & 26.82 & 87.62 \\
\rowcolor{tabalt}12 & SolarWM & 56.99 & 27.63 & 86.35 \\
13 & ABot-\allowbreak World & 56.65 & 26.89 & 86.40 \\
\rowcolor{tabalt}14 & Zing-\allowbreak 0.5 & 56.38 & 27.83 & 84.93 \\
15 & AlayaWorld 1.1 DMD & 55.30 & 27.51 & 83.09 \\
\rowcolor{tabalt}16 & GEN3C & 54.68 & 27.49 & 81.87 \\
17 & SolarWM-\allowbreak H3 & 52.99 & 27.23 & 78.74 \\
\rowcolor{tabalt}18 & MiniMax-\allowbreak H3-\allowbreak FL2VA & 52.00 & 27.86 & 76.14 \\
19 & Infinite-\allowbreak World & 51.50 & 27.39 & 75.60 \\
\rowcolor{tabalt}20 & Warp-\allowbreak as-\allowbreak History & 51.34 & 27.66 & 75.01 \\
21 & Matrix-Game 3.5 & 51.22 & 27.72 & 74.72 \\
\rowcolor{tabalt}22 & LingBot-\allowbreak World & 51.05 & 27.58 & 74.51 \\
23 & AC3D & 46.89 & 27.82 & 65.95 \\
\rowcolor{tabalt}24 & Matrix-Game 1.0 & 46.04 & 26.70 & 65.38 \\
25 & AlayaWorld & 45.18 & 27.63 & 62.73 \\
\rowcolor{tabalt}26 & Astra & 44.33 & 26.99 & 61.66 \\
27 & LingBot-\allowbreak Video-\allowbreak MoE-\allowbreak 30B & 43.38 & 27.66 & 59.09 \\
\rowcolor{tabalt}28 & Cosmos3-\allowbreak Nano & 43.26 & 27.47 & 59.05 \\
29 & YUME & 43.23 & 28.11 & 58.34 \\
\rowcolor{tabalt}30 & LTX 2.5 & 43.11 & \LBsecond{28.20} & 58.01 \\
31 & Astronex-\allowbreak World & 42.77 & 27.98 & 57.55 \\
\rowcolor{tabalt}32 & LongCat-\allowbreak Video & 41.54 & 27.58 & 55.49 \\
33 & HY-\allowbreak WorldPlay AR-\allowbreak RL & 41.40 & 27.41 & 55.40 \\
\rowcolor{tabalt}34 & LTX 2.3 & 41.35 & 27.97 & 54.74 \\
35 & LucidDreamer & 40.26 & 28.18 & 52.35 \\
\rowcolor{tabalt}36 & Wan 2.2 TI2V-\allowbreak 5B & 40.09 & 27.48 & 52.70 \\
37 & HY-\allowbreak WorldPlay AR Distilled & 40.04 & 27.39 & 52.70 \\
\rowcolor{tabalt}38 & LingBot-\allowbreak Video-\allowbreak Dense-\allowbreak 1.3B & 39.73 & 26.89 & 52.58 \\
39 & HY-\allowbreak WorldPlay AR & 39.72 & 27.03 & 52.41 \\
\rowcolor{tabalt}40 & Helios-\allowbreak Distilled & 39.21 & 27.78 & 50.63 \\
41 & CogVideo-\allowbreak X1.5 5B & 37.02 & 27.51 & 46.52 \\
\bottomrule
\end{tabularx}
\endgroup
\vspace{3pt}
\begin{minipage}{\textwidth}
\fontsize{7.4}{9.2}\selectfont\color{oemuted}
\LBlegend\ \textbf{Metrics:} Prompt, prompt alignment; Camera, camera-control score (direction-confidence measure; see Section~\ref{sec:control}).
\end{minipage}
\end{table}

%% file: tables/leaderboard_new/image_dynamic_quality.tex
\begin{table}[!htbp]
\centering
\caption{\textbf{Image Dynamic: Generative quality.} 33 models ranked by the mean of the 9 published metrics.}
\label{tab:leaderboard-image-dynamic-quality}
\begingroup
\fontsize{8.3}{9.9}\selectfont
\setlength{\tabcolsep}{3pt}
\renewcommand{\arraystretch}{1.05}
\arrayrulecolor{oeline}
\begin{tabularx}{\textwidth}{@{}r>{\raggedright\arraybackslash}Xrrrrrrrrrr@{}}
\toprule
\rowcolor{oeaccent} \textbf{\#} & \textbf{Model} & \textbf{Domain} & \multicolumn{9}{c}{\textbf{Individual metrics} $\uparrow$} \\
\cmidrule(lr){4-12}
 & & $\uparrow$ & IQ & PQ & HPS & Style & Sharp & Bright & Temp & Flicker & JEDi \\
\midrule
1 & Cosmos3-\allowbreak Nano & \LBbest{85.51} & 72.14 & 59.15 & \LBbest{58.01} & \LBsecond{97.86} & 90.85 & 98.40 & 98.19 & 96.00 & 98.96 \\
\rowcolor{tabalt}2 & SolarWM-\allowbreak H3 & \LBsecond{84.70} & 72.74 & 57.34 & 43.08 & 95.97 & \LBbest{97.82} & 99.46 & \LBsecond{99.67} & 96.97 & 99.27 \\
3 & LingBot-\allowbreak World & 84.51 & 71.65 & \LBsecond{61.44} & 51.36 & 91.75 & 94.73 & 98.00 & 98.04 & 94.32 & 99.33 \\
\rowcolor{tabalt}4 & Wan 2.2 TI2V-5B & 84.29 & 72.33 & 60.26 & 54.57 & 91.51 & 92.55 & 97.79 & 97.37 & 92.86 & 99.40 \\
5 & AlayaWorld 1.1 DMD & 83.90 & 72.62 & 59.34 & 37.83 & 97.28 & 94.00 & \LBbest{99.76} & \LBbest{99.73} & 97.98 & 96.57 \\
\rowcolor{tabalt}6 & RealCam-\allowbreak I2V & 83.74 & 71.48 & 56.18 & 38.71 & 92.60 & \LBsecond{97.20} & \LBsecond{99.51} & 99.56 & \LBbest{99.58} & 98.80 \\
7 & Zing-\allowbreak 0.5 & 83.00 & 71.54 & 57.08 & 36.62 & 95.92 & 91.46 & 99.36 & 99.44 & 96.69 & 98.92 \\
\rowcolor{tabalt}8 & Matrix-Game 2.0 & 82.88 & 70.59 & 56.68 & 35.27 & 97.06 & 95.03 & 98.97 & 97.16 & 98.16 & 96.98 \\
9 & AC3D & 82.66 & 69.85 & 59.01 & 42.88 & 96.17 & 86.81 & 98.75 & 93.93 & 97.38 & 99.14 \\
\rowcolor{tabalt}10 & Echo-\allowbreak WM & 82.63 & 72.41 & 54.21 & 35.90 & 95.91 & 92.31 & 99.16 & 99.16 & 95.18 & 99.44 \\
11 & Helios-\allowbreak Distilled & 82.60 & 69.80 & 56.78 & 34.11 & 93.96 & 95.70 & 98.53 & 98.54 & 96.78 & 99.21 \\
\rowcolor{tabalt}12 & Infinite-\allowbreak World & 82.41 & 72.17 & \LBbest{61.48} & 50.84 & 87.84 & 88.63 & 93.64 & 94.39 & 93.75 & 98.92 \\
13 & LTX 2.5 & 82.30 & 71.15 & 56.72 & 38.11 & 91.68 & 91.35 & 98.97 & 99.11 & 94.11 & 99.55 \\
\rowcolor{tabalt}14 & MiniMax-\allowbreak H3-\allowbreak FL2VA & 82.27 & \LBsecond{73.05} & 55.42 & 40.10 & 92.42 & 88.06 & 98.67 & 98.93 & 94.32 & 99.46 \\
15 & LingBot-\allowbreak World 2.0 & 82.25 & 71.20 & 59.56 & 44.09 & 90.98 & 93.84 & 95.85 & 92.14 & 93.28 & 99.32 \\
\rowcolor{tabalt}16 & SANA-\allowbreak WM & 81.94 & 72.46 & 54.48 & 42.63 & 90.02 & 88.92 & 97.88 & 98.02 & 93.64 & 99.40 \\
17 & SolarWM & 81.92 & 72.23 & 58.17 & 35.17 & 90.45 & 90.95 & 97.74 & 97.50 & 96.13 & 98.97 \\
\rowcolor{tabalt}18 & Alaya-\allowbreak EVOKE-\allowbreak Turbo & 81.91 & 69.88 & 61.25 & 34.64 & 93.47 & 93.13 & 96.85 & 94.19 & 94.76 & 98.98 \\
19 & AlayaWorld & 81.87 & 71.24 & 53.69 & 34.03 & \LBbest{97.95} & 86.78 & 98.54 & 99.17 & 98.16 & 97.29 \\
\rowcolor{tabalt}20 & LongCat-\allowbreak Video & 81.81 & 72.25 & 54.02 & \LBsecond{55.80} & 94.58 & 69.38 & 97.67 & 98.14 & 95.21 & 99.20 \\
21 & LTX 2.3 & 81.40 & 71.85 & 57.16 & 39.11 & 89.99 & 86.28 & 97.98 & 98.24 & 92.38 & \LBbest{99.63} \\
\rowcolor{tabalt}22 & Matrix-Game 3.0 & 80.89 & \LBbest{73.21} & 55.91 & 44.73 & 76.87 & 89.87 & 95.04 & 96.62 & \LBsecond{98.37} & 97.36 \\
23 & Matrix-Game 3.5 & 80.41 & 71.79 & 52.57 & 34.13 & 96.06 & 83.10 & 96.79 & 92.41 & 98.00 & 98.83 \\
\rowcolor{tabalt}24 & Astronex-\allowbreak World & 80.05 & 67.76 & 57.29 & 35.40 & 86.49 & 85.32 & 97.43 & 97.20 & 94.09 & 99.44 \\
25 & Alaya-\allowbreak EVOKE & 79.47 & 70.18 & 60.43 & 37.51 & 92.52 & 83.62 & 92.05 & 86.58 & 93.36 & 98.94 \\
\rowcolor{tabalt}26 & Stable Virtual Camera & 78.13 & 67.37 & 56.68 & 32.09 & 89.80 & 79.64 & 95.52 & 95.93 & 92.67 & 93.50 \\
27 & ABot-\allowbreak World & 77.09 & 71.88 & 55.78 & 41.65 & 84.86 & 57.58 & 94.02 & 92.56 & 97.12 & 98.36 \\
\rowcolor{tabalt}28 & LingBot-\allowbreak Video-\allowbreak MoE-\allowbreak 30B & 76.98 & 69.93 & 52.70 & 31.55 & 85.09 & 83.08 & 92.80 & 91.99 & 86.40 & 99.30 \\
29 & CogVideo-\allowbreak X1.5 5B & 75.27 & 72.03 & 54.98 & 43.85 & 73.00 & 54.62 & 93.28 & 93.49 & 92.63 & \LBsecond{99.55} \\
\rowcolor{tabalt}30 & YUME & 74.27 & 70.81 & 54.36 & 36.07 & 79.65 & 55.38 & 88.20 & 92.72 & 92.60 & 98.66 \\
31 & Astra & 73.70 & 67.05 & 52.38 & 27.33 & 86.82 & 65.46 & 87.68 & 88.34 & 89.68 & 98.58 \\
\rowcolor{tabalt}32 & DreamX-\allowbreak World & 73.49 & 69.91 & 53.48 & 32.25 & 77.09 & 64.83 & 84.44 & 92.13 & 89.62 & 97.63 \\
33 & LingBot-\allowbreak Video-\allowbreak Dense-\allowbreak 1.3B & 70.46 & 67.48 & 50.43 & 29.19 & 77.80 & 60.90 & 75.37 & 84.68 & 88.80 & 99.45 \\
\bottomrule
\end{tabularx}
\endgroup
\vspace{3pt}
\begin{minipage}{\textwidth}
\fontsize{7.2}{8.8}\selectfont\color{oemuted}
\LBlegend\ \textbf{Metrics:} IQ, image quality; PQ, perceptual quality; HPS, normalized HPSv3; Style, style consistency; Sharp, sharpness retention; Bright, brightness distribution consistency; Temp, color temperature consistency; Flicker, temporal flickering score; JEDi, JEDi score.
\end{minipage}
\end{table}

%% file: tables/leaderboard_new/image_dynamic_spatiotemporal_consistency.tex
\begin{table}[!htbp]
\centering
\caption{\textbf{Image Dynamic: Spatiotemporal consistency.} 30 models ranked by the mean of the 3 published metrics.}
\label{tab:leaderboard-image-dynamic-spatiotemporal-consistency}
\begingroup
\fontsize{8.8}{10.4}\selectfont
\setlength{\tabcolsep}{3pt}
\renewcommand{\arraystretch}{1.05}
\arrayrulecolor{oeline}
\begin{tabularx}{\textwidth}{@{}r>{\raggedright\arraybackslash}Xrrrr@{}}
\toprule
\rowcolor{oeaccent} \textbf{\#} & \textbf{Model} & \textbf{Domain} & \multicolumn{3}{c}{\textbf{Individual metrics} $\uparrow$} \\
\cmidrule(lr){4-6}
 & & $\uparrow$ & Flow & Smooth & TRAJAN \\
\midrule
1 & AlayaWorld & \LBbest{94.40} & \LBbest{98.18} & \LBbest{89.03} & \LBbest{95.99} \\
\rowcolor{tabalt}2 & Zing-\allowbreak 0.5 & \LBsecond{90.10} & 96.19 & \LBsecond{83.06} & 91.05 \\
3 & Cosmos3-\allowbreak Nano & 88.96 & 93.61 & 81.05 & 92.21 \\
\rowcolor{tabalt}4 & Matrix-Game 3.5 & 88.34 & 91.34 & 80.12 & \LBsecond{93.55} \\
5 & RealCam-\allowbreak I2V & 85.79 & 92.44 & 74.89 & 90.05 \\
\rowcolor{tabalt}6 & Helios-\allowbreak Distilled & 85.22 & 91.93 & 73.31 & 90.43 \\
7 & ABot-\allowbreak World & 84.55 & 92.51 & 70.48 & 90.66 \\
\rowcolor{tabalt}8 & Infinite-\allowbreak World & 84.21 & \LBsecond{96.46} & 65.71 & 90.47 \\
9 & SolarWM-\allowbreak H3 & 81.19 & 89.97 & 60.74 & 92.86 \\
\rowcolor{tabalt}10 & SolarWM & 79.14 & 87.76 & 59.81 & 89.86 \\
11 & LTX 2.5 & 77.34 & 85.71 & 67.14 & 79.18 \\
\rowcolor{tabalt}12 & AC3D & 76.49 & 79.02 & 62.06 & 88.39 \\
13 & MiniMax-\allowbreak H3-\allowbreak FL2VA & 75.19 & 82.87 & 60.71 & 81.99 \\
\rowcolor{tabalt}14 & Alaya-\allowbreak EVOKE & 75.18 & 90.41 & 56.22 & 78.91 \\
15 & Alaya-\allowbreak EVOKE-\allowbreak Turbo & 73.53 & 86.66 & 53.20 & 80.73 \\
\rowcolor{tabalt}16 & LTX 2.3 & 69.62 & 85.27 & 43.31 & 80.29 \\
17 & Echo-\allowbreak WM & 67.57 & 76.78 & 43.44 & 82.48 \\
\rowcolor{tabalt}18 & LongCat-\allowbreak Video & 66.33 & 73.33 & 40.23 & 85.42 \\
19 & Astronex-\allowbreak World & 66.08 & 82.50 & 43.17 & 72.56 \\
\rowcolor{tabalt}20 & Stable Virtual Camera & 65.72 & 93.10 & 16.08 & 87.99 \\
21 & Wan 2.2 TI2V-\allowbreak 5B & 65.15 & 78.97 & 36.33 & 80.16 \\
\rowcolor{tabalt}22 & LingBot-\allowbreak World & 64.48 & 72.26 & 37.75 & 83.42 \\
23 & CogVideo-\allowbreak X1.5 5B & 60.37 & 63.54 & 37.30 & 80.27 \\
\rowcolor{tabalt}24 & SANA-\allowbreak WM & 59.52 & 61.01 & 38.67 & 78.89 \\
25 & LingBot-\allowbreak World 2.0 & 53.80 & 57.52 & 24.13 & 79.75 \\
\rowcolor{tabalt}26 & Astra & 49.83 & 71.78 & 11.90 & 65.82 \\
27 & DreamX-\allowbreak World & 48.53 & 60.78 & 19.68 & 65.12 \\
\rowcolor{tabalt}28 & LingBot-\allowbreak Video-\allowbreak Dense-\allowbreak 1.3B & 46.83 & 62.88 & 16.92 & 60.68 \\
29 & YUME & 43.98 & 48.22 & 15.09 & 68.63 \\
\rowcolor{tabalt}30 & LingBot-\allowbreak Video-\allowbreak MoE-\allowbreak 30B & 38.82 & 53.10 & 8.19 & 55.18 \\
\bottomrule
\end{tabularx}
\endgroup
\vspace{3pt}
\begin{minipage}{\textwidth}
\fontsize{7.2}{8.8}\selectfont\color{oemuted}
\LBlegend\ \textbf{Metrics:} Flow, optical-flow consistency; Smooth, motion smoothness; TRAJAN, trajectory reconstructability. The three models excluded from this domain have no published consistency scores; see the unranked entries in Table~\ref{tab:leaderboard-image-dynamic}.
\end{minipage}
\end{table}

%% file: tables/leaderboard_new/image_dynamic_physical_plausibility.tex
\begin{table}[!htbp]
\centering
\caption{\textbf{Image Dynamic: Physical plausibility.} 33 models ranked by the mean of the 6 published metrics.}
\label{tab:leaderboard-image-dynamic-physical-plausibility}
\begingroup
\fontsize{8.3}{9.9}\selectfont
\setlength{\tabcolsep}{3pt}
\renewcommand{\arraystretch}{1.05}
\arrayrulecolor{oeline}
\begin{tabularx}{\textwidth}{@{}r>{\raggedright\arraybackslash}Xrrrrrrr@{}}
\toprule
\rowcolor{oeaccent} \textbf{\#} & \textbf{Model} & \textbf{Domain} & \multicolumn{6}{c}{\textbf{Individual metrics} $\uparrow$} \\
\cmidrule(lr){4-9}
 & & $\uparrow$ & Motion & M.Acc. & FPS Abs. & FPS Rel. & FPS Stab. & FVMD \\
\midrule
1 & Wan 2.2 TI2V-5B & \LBbest{60.55} & 29.74 & 55.60 & 62.33 & 55.30 & 89.69 & 70.65 \\
\rowcolor{tabalt}2 & CogVideo-\allowbreak X1.5 5B & \LBsecond{60.38} & 29.02 & 55.37 & \LBbest{70.15} & 54.93 & 91.32 & 61.46 \\
3 & MiniMax-\allowbreak H3-\allowbreak FL2VA & 57.70 & 30.59 & 59.35 & 50.13 & 43.29 & 91.89 & 70.96 \\
\rowcolor{tabalt}4 & LingBot-\allowbreak World & 56.44 & 26.34 & \LBsecond{62.15} & 61.11 & 45.85 & 92.54 & 50.65 \\
5 & LingBot-\allowbreak World 2.0 & 55.83 & 27.53 & \LBbest{66.89} & 61.12 & 46.33 & 91.64 & 41.47 \\
\rowcolor{tabalt}6 & LTX 2.3 & 55.16 & 28.03 & 58.24 & 40.77 & 33.99 & 90.02 & \LBbest{79.88} \\
7 & LTX 2.5 & 53.56 & 27.68 & 60.23 & 34.19 & 28.00 & 92.54 & \LBsecond{78.70} \\
\rowcolor{tabalt}8 & LongCat-\allowbreak Video & 53.40 & 32.15 & 58.11 & 48.56 & 30.85 & 90.14 & 60.57 \\
9 & Echo-\allowbreak WM & 52.79 & 26.58 & 56.84 & 55.56 & 48.85 & 92.14 & 36.80 \\
\rowcolor{tabalt}10 & SANA-\allowbreak WM & 51.46 & 26.11 & 51.57 & 59.11 & 41.25 & 89.06 & 41.68 \\
11 & Astronex-\allowbreak World & 51.21 & 28.52 & 51.87 & 42.73 & 34.79 & 86.46 & 62.92 \\
\rowcolor{tabalt}12 & LingBot-\allowbreak Video-\allowbreak MoE-\allowbreak 30B & 51.02 & 37.01 & 42.89 & \LBsecond{66.37} & \LBbest{60.07} & 89.02 & 10.76 \\
13 & Infinite-\allowbreak World & 50.58 & 25.34 & 54.02 & 55.90 & \LBsecond{55.90} & 81.67 & 30.65 \\
\rowcolor{tabalt}14 & Alaya-\allowbreak EVOKE & 47.73 & 24.89 & 55.62 & 46.10 & 38.67 & 85.62 & 35.49 \\
15 & SolarWM-\allowbreak H3 & 46.73 & 24.85 & 59.81 & 55.16 & 47.53 & 90.84 & 2.17 \\
\rowcolor{tabalt}16 & DreamX-\allowbreak World & 46.57 & 34.89 & 49.35 & 56.75 & 49.88 & 88.37 & 0.18 \\
17 & LingBot-\allowbreak Video-\allowbreak Dense-\allowbreak 1.3B & 45.94 & \LBsecond{39.35} & 49.77 & 53.56 & 46.63 & 85.69 & 0.66 \\
\rowcolor{tabalt}18 & Alaya-\allowbreak EVOKE-\allowbreak Turbo & 45.47 & 24.81 & 54.54 & 42.82 & 35.11 & 89.05 & 26.51 \\
19 & YUME & 44.09 & 34.37 & 45.56 & 56.84 & 35.15 & 91.33 & 1.30 \\
\rowcolor{tabalt}20 & Helios-\allowbreak Distilled & 42.22 & 24.62 & 57.47 & 37.95 & 29.95 & 91.23 & 12.11 \\
21 & SolarWM & 40.66 & 25.12 & 57.03 & 28.52 & 15.31 & 91.36 & 26.63 \\
\rowcolor{tabalt}22 & Cosmos3-\allowbreak Nano & 40.17 & 24.92 & 53.99 & 36.66 & 29.59 & 89.46 & 6.38 \\
23 & RealCam-\allowbreak I2V & 38.00 & 24.44 & 57.27 & 29.77 & 16.17 & \LBbest{99.00} & 1.35 \\
\rowcolor{tabalt}24 & Zing-\allowbreak 0.5 & 37.88 & 24.41 & 55.75 & 30.60 & 22.78 & 92.35 & 1.38 \\
25 & AC3D & 37.84 & 24.70 & 62.08 & 38.81 & 5.36 & 95.24 & 0.82 \\
\rowcolor{tabalt}26 & Astra & 36.44 & \LBbest{47.79} & 39.96 & 26.69 & 16.01 & 88.15 & 0.04 \\
27 & Matrix-Game 3.5 & 35.76 & 24.28 & 51.81 & 28.16 & 17.68 & 92.14 & 0.52 \\
\rowcolor{tabalt}28 & AlayaWorld 1.1 DMD & 35.31 & 24.07 & 55.13 & 23.01 & 14.25 & 94.93 & 0.45 \\
29 & AlayaWorld & 32.93 & 24.03 & 52.43 & 18.43 & 10.89 & 91.42 & 0.36 \\
\rowcolor{tabalt}30 & ABot-\allowbreak World & 32.62 & 24.98 & 53.48 & 16.48 & 3.08 & 92.79 & 4.89 \\
31 & Stable Virtual Camera & 31.23 & 27.33 & 46.75 & 18.01 & 2.55 & 92.57 & 0.16 \\
\rowcolor{tabalt}32 & Matrix-Game 3.0 & 30.65 & 24.12 & 51.69 & 10.60 & 5.78 & 91.25 & 0.44 \\
33 & Matrix-Game 2.0 & 29.05 & 24.03 & 51.82 & 0.47 & 0.08 & \LBsecond{97.56} & 0.34 \\
\bottomrule
\end{tabularx}
\endgroup
\vspace{3pt}
\begin{minipage}{\textwidth}
\fontsize{7.2}{8.8}\selectfont\color{oemuted}
\LBlegend\ \textbf{Metrics:} Motion, motion magnitude score; M.Acc., motion accuracy; FPS Abs., Physical FPS absolute agreement; FPS Rel., Physical FPS relative agreement; FPS Stab., Physical FPS intra-video stability; FVMD, normalized FVMD.
\end{minipage}
\end{table}